\documentclass{article}
\usepackage{iclr2027_conference,times}

\usepackage{booktabs}
\usepackage[utf8]{inputenc}
\usepackage[T1]{fontenc}
\usepackage{microtype}
\usepackage{amsmath}
\usepackage{amssymb}
\usepackage{amsthm}
\usepackage{multirow}
\usepackage{array}
\usepackage{graphicx}
\usepackage{xcolor}
\usepackage{float}
\usepackage{makecell}
\usepackage{enumitem}
\usepackage{pifont}
\usepackage{url}
\usepackage{hyperref}

\hypersetup{colorlinks=false,pdfborder={0 0 0}}

\newtheorem{proposition}{Proposition}

\newcommand{\tself}{\theta_{\mathrm{self}}}
\newcommand{\trho}{\theta_{\rho}}
\newcommand{\Fone}{\mathrm{F}_1}

\title{Sample Frequencies Are Not Probabilities:\\
Label-Free Thresholds for Set-Valued Self-Consistency}

\author{Varun Kotte \\
Adobe Inc., San Jose, CA, USA \\
\texttt{vkotte@adobe.com}}

\iclrfinalcopy

\begin{document}

\maketitle
\lhead{Preprint}

\begin{abstract}
Drawing several samples and combining them is standard test-time practice.
When outputs are sets (entity mentions, relation triples, labels, keyphrases), combining means keeping the candidates that appear in more than a fraction $\theta$ of samples, and practice defaults to $\theta = 1/2$. Across 246 model--dataset cells from 29 checkpoints of the main grid and five kinds of set-valued output, the $\Fone$-optimal threshold lies below one half in 192. The reason is that a sample frequency is not a probability of correctness: every task family we measure is overconfident. Sampling sharpness accounts for the extra miscalibration of instruction-tuned models wherever tuned and base samplers can be matched: temperature and instruction tuning are two routes to sharpness, and matching tuned and base checkpoints on sharpness removes the apparent tuning gap (on the same points, from +0.099 to +0.001 across 17 base/instruct pairs). We show that if precision is proportional to frequency, the unknown scale of the overconfidence cancels from the optimal threshold, which becomes a fixed point that needs only the number of gold items. Estimating that number from the samples gives $\tself$, a rule with zero labels and zero parameters; on our grid it beats a grid search on ten labeled examples (+0.013 $\Fone$, interval above zero). It falls short when models over-produce, as on several real-world tasks; correcting the gold count from ten inputs removes most of that loss: the resulting $\trho$ beats grid search on our grid (+0.017) and on six real-world tasks in biomedical, e-commerce, legal, privacy, job-posting and content-moderation text (+0.009; intervals above zero), with no item-level labels. On these tasks, what aggregation buys over a greedy decode is precision: it rises in all 89 cells.
\end{abstract}

\section{Introduction}

Drawing $k$ samples and combining them is the usual way to spend extra compute at test time \citep{wang2023selfconsistency,snell2025scaling,brown2024monkeys}. When a task has a single answer, combining means taking a vote, and the analysis is old: if each sample is right with probability $p$, the vote is right with probability $\Pr[\mathrm{Binom}(k, p) > k/2]$ \citep{condorcet1785essai,kuncheva2004combining}.

Many tasks do not have a single answer. Ask a model for the named entities in a sentence and it returns a set. Combining samples now means something different: each candidate $m$ appears in some fraction $f_m$ of the $k$ samples, and you keep it if $f_m$ is large enough. This is what people do; \citet{xie2023zeroshot} keep a mention that ``appeared in more than half of the responses.'' The same rule applies to any output that is a set: extracted entities and relations, multi-label moderation tags, keyphrases, the fields of a structured record, or a list of retrieved items. But ``large enough'' is a number, and one half came from the single-answer case, where it was never a choice. Once the output is a set, the knob exists and somebody has to set it. The knob is specific to set-valued outputs (Appendix~R). We ask where the threshold belongs, why the default is wrong, and how to set it without labels.

\textbf{Where the threshold belongs.}\ Suppose at threshold $\theta$ you emit $P$ items, $\mathrm{TP}$ of them correct, out of $G$ correct items in total, so $\Fone = 2\mathrm{TP}/(P + G)$. Loosen the threshold slightly so $\mathrm{d}N$ more
\begin{figure}[t]
\centering
\includegraphics[width=348.5bp]{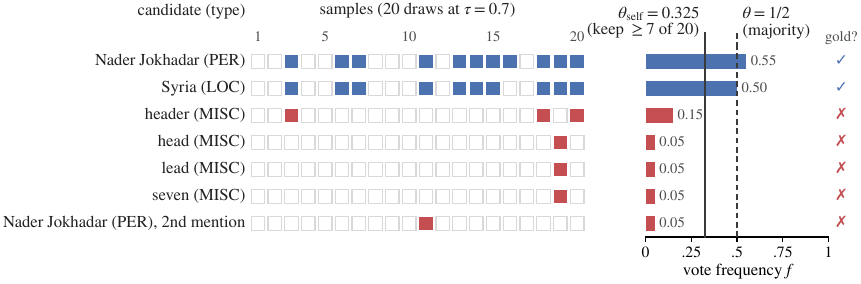}\par
\caption{\textbf{A running example.} One CoNLL-2003 sentence, OLMo-2-7B base, 20 samples at $\tau = 0.7$. Each row is a candidate the model produced in at least one sample; filled squares mark the samples that contain it, and $f$ is the fraction that do ($\checkmark$ correct, $\times$ wrong). Majority voting keeps candidates with $f > 1/2$ (dashed line): one of the two gold mentions. $\tself$ (\S5), computed from this cell's unlabeled samples alone, is 0.325, so it keeps candidates seen in at least 7 of 20 samples (solid line) and also keeps Syria, which appears in 10 of 20 and is correct. Both cuts drop the five wrong candidates, each seen at most 3 times. We chose this sentence to show the mechanism; the cell-level numbers are the fair summary: over the cell's 500 sentences $\theta^* = 0.225$, and $\Fone$ is 0.444 at $\theta = 1/2$, 0.471 at $\tself$ and 0.491 at $\theta^*$ ($\trho$ for this cell: Appendix~Q.2).}
\end{figure}
\begin{figure}[t]
\centering
\includegraphics[width=324.7bp]{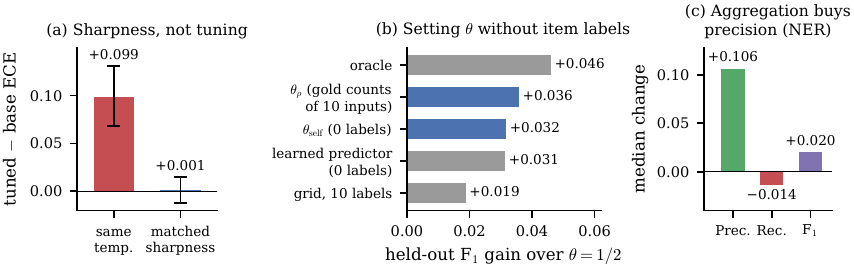}\par
\caption{\textbf{The paper at a glance.} (a) On the same 320 sweep points (17 base/instruct pairs), instruction-tuned models look worse calibrated than their base checkpoints at the same temperature (+0.099), but the gap vanishes once the two are matched on sharpness (+0.001; \S4). (b) On our grid, $\tself$ (no labels) and $\trho$ (gold counts of ten inputs) beat a grid search that uses ten labels (\S5; ten-label protocol of Table~2). (c) Across the 174 NER cells, aggregation raises precision and leaves recall flat (\S6).}
\end{figure}
candidates are emitted, a fraction $q$ of them correct. Then
\[
\mathrm{dF}_1 \;=\; \frac{2\,\mathrm{d}N\,\big[\,q(P+G) - \mathrm{TP}\,\big]}{(P+G)^2},
\]
which is zero exactly when
\begin{equation}
q(\theta^*) \;=\; \Fone^*/2. \tag{1}
\end{equation}
Keep loosening the threshold as long as the candidates you let in are right at least half as often as your current score. A system at $\Fone = 0.6$ should accept anything with better than a $0.3$ chance of being right; demanding a majority is appropriate only for a perfect system. On a calibrated score this is the standard F-measure thresholding result \citep{zhao2013fano,lipton2014optimal}, and we take it as given.

\textbf{What does not carry over.}\ Those results threshold a calibrated probability. A sample frequency is not one. So the plug-in rule they license, cutting raw frequencies at the true $\Fone^*/2$, fails, and it fails worst where miscalibration is largest; applied self-consistently instead, with sample frequencies taken as probabilities throughout ($\tself$, \S5), a proportional miscalibration cancels. This paper measures that miscalibration across set-valued tasks, identifies what explains it, and shows that its scale cancels from the optimal threshold, which can then be set without item labels.

\paragraph{Contributions.}
\begin{enumerate}
\item \textbf{A measurement.} Over 246 model--dataset cells, sample frequencies are systematically overconfident, and the $\Fone$-optimal threshold lies below one half in 192 (\S3).
\item \textbf{A mechanism.} Sampling sharpness explains the miscalibration across our interventions. Temperature and instruction tuning are two routes to it; matched on sharpness, the tuning effect vanishes (\S4).
\item \textbf{A scale-free optimum and two rules.} If precision is proportional to frequency, the scale cancels and $\theta^*$ depends only on the gold count. Estimated from the samples, this gives $\tself$, which needs no labels and on our grid beats a ten-label grid search; when models over-produce, as on several real-world tasks, it falls short, and correcting the gold count from ten inputs removes most of that loss: $\trho$ beats grid search on our grid and on six real-world tasks; a disagreement statistic says when moving $\theta$ pays (\S5, \S7).
\item \textbf{What aggregation buys.} Precision, not recall: majority voting over 20 samples raises precision in 170 of the 174 NER cells while recall is flat (\S6); on six real-world tasks it raises precision over a greedy decode in all 89 cells (\S7).
\end{enumerate}

\textbf{Roadmap.}\ Figure~1 follows one sentence through the procedure. Section~2 gives the setup, and Box~1 the units every count refers to; Section~3 measures where the $\Fone$-optimal threshold lies; Section~4 separates sampling sharpness from instruction tuning by matching the two; Section~5 shows that the overconfidence scale cancels from the optimal threshold and derives $\tself$ and $\trho$; Section~6 measures what aggregation buys; Section~7 applies the rules to six real-world tasks, an industrial extractor, and newer and hosted models. Appendix~A maps each appendix to the claim it supports.

\section{Experimental Setup}

\textbf{Models.}\ 31 checkpoints from 7 families: Qwen2.5 \citep{yang2024qwen25} at 0.5B--14B, OLMo-2 at 7B and 13B \citep{olmo2025olmo2}, Mistral-7B \citep{jiang2023mistral}, Falcon3 at 3B and 7B, Granite-3.1 at 2B and 8B, SmolLM2 at 360M and 1.7B, each in base and instruction-tuned form, plus Phi-3.5-mini-instruct \citep{abdin2024phi3}. The base/instruct pairs separate instruction tuning from family and scale. Qwen3-8B and Qwen3-32B are held out from all fitting and used for transfer tests (\S4, Appendix~Q.2).

\textbf{Tasks.}\ Nine evaluation sets over five kinds of set-valued output: flat NER (CoNLL-2003, \citealp{tjongkimsang2003conll}; WikiANN in German, Spanish, Chinese and Arabic, \citealp{pan2017crosslingual}), fine-grained NER (Few-NERD, 66 types; \citealp{ding2021fewnerd}), relation triples (CoNLL04; \citealp{roth2004conll04}), multi-label classification (GoEmotions; \citealp{demszky2020goemotions}) and keyphrases (Inspec; \citealp{hulth2003keyword}). Sources, splits, prompts and metrics are in Appendix~B.3.

\textbf{Protocol.}\ Every cell generates one greedy continuation and 20 samples at $\tau = 0.7$; every $k \in \{1, 2, 3, 5, 10, 20\}$ is a prefix of that single list, so $k$ varies alone. Few-shot exemplars come from the training split and are filtered so no exemplar's text appears in the evaluation set. The resampling unit is the example; intervals are 2,000-replicate percentile bootstraps, paired across $k$ and across methods. Appendix~I sizes three measurement practices this protocol avoids; Box~1 defines the units and the label-free statistics.

\section{The Optimal Threshold Is Usually Below One Half}

Fix a model, dataset and $k$. Let $S$ be the candidates produced in at least one sample. Under the rule of Box~1, majority voting ($\theta = 1/2$), the union of all samples ($\theta \to 0$) and unanimity ($\theta \to 1$) are three points on one curve. Raising $\theta$ only removes candidates, so recall falls as $\theta$ rises and can never exceed the share of gold items in $S$.

For each cell we sweep $\theta$ over achievable values to find $\theta^*$ and $\Fone^*$, and report the 246 cells with an interior optimum (cell accounting in Appendix~B.7). The optimum lies below one half in 192 of them; in Figure~1's cell it is $\theta^* = 0.225$. The measured precision $q$ of candidates near the cut tracks $\Fone^*/2$ closely (correlation 0.91, MAE 0.03; Figure~3a). We do not treat this agreement as evidence:
\begin{figure}[t]
\centering
\includegraphics[width=370.8bp]{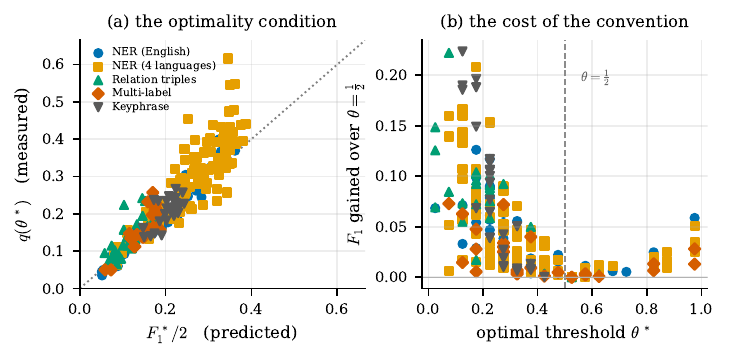}\par
\caption{(a) Measured precision at the optimal cut against $\Fone^*/2$, one point per cell, five task families; dotted line $y = x$, nothing fitted. Agreement is partly mechanical (Appendix~D.8). (b) $\Fone$ lost by using $\theta = 1/2$ grows as the optimum moves below one half.}
\vspace{2ex}
\fbox{\parbox{0.97\linewidth}{\small
\textbf{Box~1: Units and statistics.}
\begin{itemize}[leftmargin=*,topsep=1pt,itemsep=0pt,parsep=0pt,partopsep=0pt]
\item \emph{Candidate} $m$: an item (an entity mention with its type, a relation triple, a label, a keyphrase) produced for one example in at least one of the $k$ samples. Its \emph{frequency} $f_m$ is the fraction of the $k$ samples that contain it; with $k = 20$, $f_m \in \{0.05, \dots, 1\}$.
\item \emph{Threshold rule}: keep $\{m : f_m > \theta\}$. Majority voting is $\theta = 1/2$; $\theta^*$ is a cell's $\Fone$-optimal threshold and $\Fone^*$ its $\Fone$.
\item $q$: the fraction correct among the 400 candidates straddling the cut (Appendix~D.9); Equation~1 says $q(\theta^*) = \Fone^*/2$.
\item \emph{Cell}: one checkpoint on one dataset, 20 samples per example at $\tau = 0.7$, micro-averaged $\Fone$ over the cell's examples. Thresholds, statistics and gains are per cell. The main analysis has 246 cells (accounting in Appendix~B.7); \S6 uses the 174 NER cells; the out-of-sample test of \S4 uses 6 Qwen3 cells, and \S7 108 newer-model cells.
\item \emph{Checkpoint}: 31 in the main study, 29 in the main grid plus the held-out Qwen3-8B and Qwen3-32B; \S4 and \S7 add newer ones. \emph{Checkpoint pair}: the base and instruction-tuned checkpoints of one model (14 in the main grid; 17 in the extended analysis of \S4).
\item \emph{Sweep point}: one checkpoint on one dataset at one temperature $\tau \in \{0.3, 0.5, 0.7, 1.0, 1.3\}$ (\S4, Appendix~O).
\item \emph{Task family}: NER (English), NER (4 languages), relation triples, multi-label, keyphrase. When a family is held out (Appendix~Q.2) the two NER families count as one, giving four.
\item \emph{Sharpness} (no labels): the mean and median candidate frequency and the \emph{mass at} $f = 1$, the share of candidates emitted in every sample, all as fractions. Higher values mean a sharper, more concentrated sampler.
\item \emph{Disagreement} (no labels): the share of distinct candidates (unweighted) with $f \leq 1/2$, i.e.\ appearing in at most half the samples.
\item $\rho$ (needs gold counts): $\sum_m f_m/G$, the mean sampled-set size over the gold-set size, where $G$ counts the cell's gold items, including those no sample produced. $\tself$ and $\trho$ (\S5) solve Equation~2 with $\hat{G} = \sum_m f_m$ and $\hat{G} = \sum_m f_m/\hat{\rho}$.
\item \emph{Gain}: $\Fone$ at the chosen $\theta$ minus $\Fone$ at $\theta = 1/2$ in the same cell.
\end{itemize}}}
\end{figure}
the cut is an argmax located on the same curve, and a mechanical null in which only the ranking is informative fits at least as closely (Appendix~D.8). The evidence is held-out: a threshold chosen on one half of the examples beats one half on the other half in 189 of 246 cells (\S5). Cells whose optimum lies furthest below one half lose the most by using it (Figure~3b).

Note that Equation~1 constrains the precision at the cut, not $\theta$ itself: substituting one for the other (the naive plug-in $\theta^* = \Fone^*/2$) is $5.0\times$ less accurate (band width: Appendix~D.9). Some appendix analyses use a slightly different set of 259 scored cells; Appendix~B.7 gives the exclusion rules and every cell count.

\begin{table}[t]
\caption{\textbf{Sharpness, not tuning.} Tuned-minus-base calibration error (ECE). Top: main-grid rows use (checkpoint pair, dataset) cells at $\tau = 0.7$; sweep rows use tuned (checkpoint, dataset, temperature) points, each matched to its own base checkpoint at equal sharpness (mean candidate frequency within 0.05). At a common nominal temperature tuning looks harmful; matched on sharpness, the gap disappears. Bottom: the matched comparison in tuned sweep points, with the base sampled colder (nine temperatures: 0.1, 0.15, 0.2, 0.25, 0.3, 0.5, 0.7, 1.0, 1.3; from 0.05 for the three added pairs, from 0.01 for Gemma-4-31B); the first row is the submitted range. Intervals are 95\% bootstraps over pairs; per-pair rows are in Appendix~O.2.}
\centering
\small
\setlength{\tabcolsep}{4pt}
\begin{tabular}{llcc}
\toprule
Comparison & Unit ($n$) & Tuned $-$ base ECE & Tuned worse in \\
\midrule
Matched family/size/dataset, $\tau$=0.7 & cell pairs (124) & +0.091 & 113/124 \\
Checkpoint level, $\tau$=0.7 & ckpt. pairs (14) & -- & 14/14 ($p$=0.0001) \\
Common nominal $\tau$ (sweep) & sweep cell pairs (57) & +0.104 & 54/57 \\
Matched on sharpness & sweep points (147) & +0.007 [$-0.006$, +0.022] & 76/147 \\
\midrule
Mass at $f = 1$ (base $\to$ tuned) & grid cells (126/133) & \multicolumn{2}{c}{0.041 $\to$ 0.163} \\
\bottomrule
\end{tabular}

\vspace{1ex}
\setlength{\tabcolsep}{2.5pt}
\resizebox{\textwidth}{!}{\begin{tabular}{lccccc}
\toprule
Pairs (base $\tau$) & Matched & Unmatch. & Nominal, $\tau$=0.7 & Same points, equal $\tau$ & Matched gap [95\% CI] \\
\midrule
14, $\tau \geq 0.3$ (submitted) & 147 & 114 & +0.104 & +0.060 [+0.037, +0.082] & +0.007 [$-0.006$, +0.022] \\
14, $\tau \geq 0.1$ (9 temp.) & 235 & 30 & +0.104 & +0.077 [+0.050, +0.103] & +0.001 [$-0.014$, +0.018] \\
All 17 pairs & 320 & 35 & +0.134 & +0.099 [+0.068, +0.131] & +0.001 [$-0.012$, +0.015] \\
\bottomrule
\end{tabular}}
\end{table}

\section{Sampling Sharpness Explains the Miscalibration}

\textbf{Frequencies are overconfident.}\ Binning candidates by frequency and asking how often each bin is right, calibration error runs 0.056--0.169 across the five task families. The miscalibration is worst exactly where practice cuts: candidates emitted in nearly every sample are right far less than always (top-bin gap $-0.279$ to $-0.597$; Appendix~D.3). That sample frequencies are miscalibrated is not itself new \citep{kuleshov2015calibrated,jagannatha2020calibrating,lyu2025calibrating,huang2024calibrating}, and what we add is a controlled test, for sample frequencies, of the temperature account that \citet[\S3.3]{kadavath2022know} gave for token probabilities (\S8).

\textbf{Instruction tuning looks like the cause.}\ Instruction-tuned checkpoints are $2.4\times$ worse calibrated. On the 124 main-grid cells where both checkpoints of a pair were scored on the same dataset ($\tau = 0.7$), the tuned model is worse in 113 (mean $\Delta$ECE +0.091); at the checkpoint level it is worse in 14 of 14 (exact sign-flip $p = 0.0001$). Controlling for $\Fone$ leaves the gap intact, so sharpness is not a stand-in for how accurate a model is. The clue is where the mass goes: tuning raises the share of candidates emitted in every sample from 0.041 to 0.163. All of them carry $f = 1$, so no threshold can separate them, and they are wrong often enough to matter.

\textbf{But the cause is sharpness.}\ Concentrating the sampling distribution is exactly what lowering the temperature does. Sweeping $\tau \in \{0.3, 0.5, 0.7, 1.0, 1.3\}$ for 14 base/instruct pairs across 6 families, temperature moves calibration error \emph{within} a checkpoint more than tuning moves it \emph{between} checkpoints, and drags $\theta^*$ with it in the same direction in 14 of 14 pairs. We then match each tuned sweep point (checkpoint, dataset, temperature) to its own base checkpoint on the same dataset at the temperature that equalizes sharpness (mean candidate frequency within 0.05). On the 147 matchable points the gap is +0.060 [+0.037, +0.082] at equal $\tau$ (+0.104 over all 57 sweep cells) and +0.007 [$-0.006$, +0.022] once matched (Table~1). Sampled cold enough, the base model matches its tuned sibling's sharpness for 320 of 355 scorable tuned points across the 17 pairs of Table~1, and the gap is within its interval of zero in each added pair (Gemma-4 matched mostly against a near-greedy base): on the 320 points it is +0.099 [+0.068, +0.131] at equal nominal temperature and +0.001 [$-0.012$, +0.015] once matched, tuned worse in 6 of 17 pairs (Figure~2a; Appendix~O.2). The colder base runs were added in stages under an unchanged matching rule (base $\tau \geq 0.1$, then nine base temperatures, then down to $\tau = 0.01$ for Gemma-4-31B); the matched gap was +0.007 on the submitted range and +0.001 at every later stage. Because frequencies are overconfident in nearly every bin (Appendix~D.3), the matched null says that equally sharp tuned and base samplers are equally precise; they are also equally discriminative: the tuned $-$ base AUROC of $f$ for correctness is $-0.010$ [$-0.033$, +0.010] once matched, against $-0.066$ [$-0.098$, $-0.037$] at equal temperature.

\textbf{The unmatched points.}\ The unit of the matched comparison is a sweep point, not a cell of the main grid: the 124 of Table~1 are main-grid cells, while the 147 matched and 114 unmatched points of the submitted range are disjoint subsets of the 285 tuned sweep points; the other 24 are excluded before matching (Appendix~B.7; full accounting in Appendix~O.2). With nine base temperatures from 0.1 to 1.3, 30 of 265 remain unmatched, 14 of them sharper than the base even at $\tau = 0.1$ (Appendix~O.2). We therefore state the result for what it covers: wherever tuned and base samplers can be made equally sharp, tuning adds no measurable miscalibration. Beyond that range, tuning reaches a sharpness that temperature alone cannot, and there the two cannot be separated with our data. This is the one place where sharpness is a floor on what tuning does rather than a full substitute for it (Appendix~O.2).

\textbf{Added pairs.}\ Two newer pairs (Gemma-4-31B, Qwen3-8B) and a larger one (Qwen2.5-72B, served in fp8) show a larger nominal gap, +0.20 to +0.27 at $\tau = 0.7$; matched on sharpness the gap is within its interval of zero for each (Appendix~O.2). Gemma-4-31B-it is so sharp that its base must be sampled near-greedily: with base runs down to $\tau = 0.01$, 26 of its 30 tuned points are matched (gap +0.000 [$-0.026$, +0.034], against +0.258 at equal $\tau$), but 19 of the 26 matches use a near-greedy base, $\tau \leq 0.03$. Without Gemma-4-31B the matched gap is +0.0007 [$-0.0131$, +0.0163].

\textbf{An out-of-sample prediction.}\ The mechanism predicts that a very sharp model should place its threshold \emph{above} one half. Qwen3-8B and Qwen3-32B, the sharpest models of the original study (mass at $f = 1$ of 0.46), test that prediction. Their optimal thresholds lie above one half on 4 of 6 cells, and the few multi-label cells whose optimum sits high are the ones with the most mass at $f = 1$. ``$\theta^* < 1/2$'' is a property of diffuse samplers, not a law; Figure~1's cell is one (mass at $f = 1$ of 0.024); isotonic recalibration is in Appendix~P.

\section{Setting the Threshold Without Labels}

Equation~1 needs two quantities that unlabeled samples do not provide: the precision $q$ of candidates at the cut, which \S4 showed is miscalibrated, and the number $G$ of gold items. We show that, under a simple model, the miscalibration cancels and only $G$ is left to estimate.

\textbf{The scale-free optimum.}\ Let $v_1 > v_2 > \cdots$ be a cell's distinct frequencies, and let cut $j$ emit the $P_j$ candidates with $f \geq v_j$, whose frequencies sum to $S_j$.

\begin{proposition}[Scale-free optimum]
If a candidate with frequency $f$ is correct with probability $c\,f$, for an unknown $c \in (0, 1]$, then cut $j$ scores $\Fone = 2c\,S_j/(P_j + G)$, so the optimal cut does not depend on $c$. $\Fone$ rises and then falls along the cuts, and up to the gap between adjacent achievable frequencies $\theta^*$ is the fixed point
\begin{equation}
\theta \;=\; S(\theta)\,/\,\big(P(\theta) + G\big), \tag{2}
\end{equation}
which does not increase with $G$.
\end{proposition}

Solving Equation~2 with $\hat{G} = \sum_m f_m$ is therefore exact if and only if the gold count equals the frequency mass, $\rho = \sum_m f_m/G = 1$, and the optimum lies above that solution exactly when $\rho > 1$, i.e.\ when the model over-produces (for a continuous frequency density; proof in Appendix~Q.1). On the 246 grid cells the assumption holds on average: an affine fit of precision on frequency has intercept near zero (median +0.018; +0.071 on the 117 held-out cells, Appendix~Q.1), and $\theta^*$ rises with $\rho$ (Spearman 0.64). It fails just below the cut in cells whose optimum lies above one half, where precision falls faster than proportionally (Appendix~Q.1).

\textbf{$\tself$: zero labels.}\ Equation~2 with $\hat{G} = \sum_m f_m$, equivalently Equation~1 with $q = f$ and the same $\hat{G}$, uses only the cell's own samples and has no parameter: it is the cut of \citet{zhao2013fano} and \citet{lipton2014optimal} applied to the model's own frequencies (the classical ratio-of-expectations plug-in for expected $\Fone$; \citealp{jansche2007meu,ye2012optimizing}), and we call it $\tself$. On our grid it gains +0.032 $\Fone$ over majority voting (Table~2) and beats a grid search on ten labeled examples by +0.013 (checkpoint-clustered interval [+0.009, +0.016]), in 205 of 246 cells. Because it is recomputed from each cell's samples, it follows changes to the sampling setup that leave a fixed constant stale: at $\tau = 1.3$ it gains +0.149, against +0.097 for $\theta = 0.25$ and +0.132 for a constant indexed by temperature and fit with labels, and with $k = 3$ samples it gains +0.002 where $\theta = 0.25$, now the union rule, loses 0.011 (Appendix~Q.6). It works although frequencies are overconfident because overconfidence inflates both sides of Equation~1 alike (at its cut, the estimated precision by a median $1.61\times$ and
\begin{table}[t]
\caption{$\Fone$ gain over majority voting ($\theta = 1/2$), mean over the 246 grid cells, by how the threshold is chosen, under two protocols. \emph{Ten-label}: ten examples per cell are drawn 20 times and every rule is scored on the remaining examples; ``below maj.'' counts cells significantly below majority. \emph{Half-set}: thresholds chosen on one half of the examples are scored on the other half (five splits); the half-set grid improves 189 of 246 cells. A rule that needs labelled examples appears in the protocol that provides them; the predictor and $\theta = 0.25$ use no label from the scored cell. Intervals in this section are clustered by checkpoint.}
\centering
\small
\setlength{\tabcolsep}{4pt}
\begin{tabular}{llccc}
\toprule
Threshold chosen by & Labels needed & Ten-label & Below maj. & Half-set \\
\midrule
Oracle (test-set optimum) & all & +0.046 & -- & +0.049 \\
Grid search on half the examples & half the set & -- & -- & +0.040 \\
$\trho$: Eq.~2, $\hat{G}$ from gold counts & gold counts of 10 & \textbf{+0.036} & \textbf{6} & -- \\
Grid on 10, shrunk to predictor (App.~P) & 10 + predictor & +0.033 & 11 & -- \\
$\tself$: Eq.~2, $\hat{G} = \sum f$ & \textbf{0} & \textbf{+0.032} & 11 & +0.032 \\
Learned predictor (App.~Q.2) & 0 (fit on other cells) & +0.031 & 14 & +0.032 \\
Constant $\theta = 0.25$ & 0 (chosen on other cells) & +0.028 & 29 & +0.028 \\
Grid search on 10 examples & 10 & +0.019 & 72 & -- \\
\end{tabular}
\end{table}
the estimated $\Fone$ by $1.70\times$), and because $\sum_m f_m \approx G$ (median ratio 0.955; Appendix~Q.1). Every candidate with $f > 1/2$ passes Equation~1, so $\tself \leq 1/2$, and it cannot follow an optimum above one half.

\textbf{$\trho$: gold counts from ten inputs.}\ When a few inputs can be annotated, the one quantity $\tself$ estimates from the samples can be corrected. Count the gold items of ten labelled inputs, estimate $\hat{\rho}$ as their frequency mass over their gold count, and solve Equation~2 on the whole cell with $\hat{G} = \sum_m f_m/\hat{\rho}$. This needs gold counts, not item-level judgments, and can exceed one half when the model over-produces. On the grid $\trho$ gains +0.036, ahead of the ten-label grid search by +0.017 [+0.014, +0.020] and of $\tself$ by +0.004 [+0.002, +0.007], and is significantly below majority in 6 cells, against 11 for $\tself$ and 72 for the grid (Table~2). On the 117 held-out cells of \S7 (the 108 newer-family cells plus Qwen2.5-72B) it also beats the ten-label grid (+0.0064 [+0.0036, +0.0095] on these 117) and $\tself$ (+0.0019 [+0.0003, +0.0046]; Appendix~Q.4). $\trho$, which needs only counts, is also ahead of a ten-label grid shrunk toward the learned predictor (+0.0026 [+0.0006, +0.0045]; on the six real tasks +0.0045 [+0.0022, +0.0068]). Against $\theta = 0.25$ the paired differences are +0.0034 [+0.0011, +0.0056] for $\tself$ and +0.0075 [+0.0047, +0.0103] for $\trho$ on the grid, +0.0154 [+0.0114, +0.0196] for $\trho$ on the six real tasks, and +0.0111 [+0.0059, +0.0164] and +0.0523 [+0.0354, +0.0695] for $\tself$ at $\tau = 1.0$ and 1.3 (temperature sweep, 14 pairs, full cells). We recommend $\tself$ when there are no labels and $\trho$ when even a few gold counts are available, especially when the model over-produces. A learned variant, a linear predictor of $\theta^*$ from three sharpness statistics fit on other cells, performs similarly (Table~2; Appendix~Q.2).

\textbf{When moving the threshold pays.}\ Disagreement tracks extraction quality tightly (correlation $-0.72$ with $\Fone$), and the gain from choosing $\theta$ concentrates on weak extractors (Appendix~F.2). A large gain is therefore a diagnostic as much as an improvement: it can mean a genuinely hard case or a broken pipeline (Appendix~E.5). Figure~4 turns this into a three-step recipe. Figure~1's cell has disagreement 0.879, above the median of 0.817, so the recipe sets $\theta$ there, and $\tself$ gains +0.027 $\Fone$.

\section{What Aggregation Buys: Precision, Not Recall}

Everything a threshold emits came from the model. Lowering $\theta$ keeps more of what was produced and raising it keeps less, but nothing can add a mention the model never produced, so recall has a ceiling no threshold can lift. The direction follows from how thresholds work and has long been known for combining taggers \citep{marquez1998voting,florian2003ner}; what had not been measured is its size. It is the largest and most uniform effect we measure (Appendix~K): across the 174 NER cells (29 checkpoints $\times$ six NER datasets), aggregation raises precision in 170, significantly in 150 after correction (median +0.106), with only 2 moving significantly the other way, while recall is flat or slightly down (median $-0.014$). The $\Fone$ change is a much smaller +0.020, so reporting only $\Fone$ hides which of the two a deployment is getting, which matters whenever a false positive costs something different from a miss. The single-sample baseline is one sampled draw at $\tau = 0.7$, the
\begin{figure}[t]
\centering
\fbox{\parbox{0.95\linewidth}{\small\setlength{\parskip}{1.9pt}
\textbf{Recipe: choosing $\theta$ from samples already drawn} (gains over majority; ten-label protocol, $n = 10$).

\textbf{1. Disagreement at or below 0.817}, the median over our 246 cells (a working extractor): with no labels, keep majority voting ($\tself$: grid +0.0065, real tasks $-0.0021$); with the gold counts of ten inputs, $\trho$ still gains (grid +0.0082, real tasks +0.0085; step 3). For a sharp model (Claude Haiku, the industrial extractor) a single output is as good.

\textbf{2. Otherwise}, check the pipeline first (Appendix~E.5), then set $\theta$ with $\tself$ (grid +0.0569, $\theta = 0.25$ +0.0532; real tasks $\tself$ +0.012 [$-0.007$, +0.029], $\trho$ +0.026 [+0.010, +0.041]).

\textbf{3. When the gold items of about ten inputs can be counted}, use $\trho$, the only rule of this protocol that gains on both sides of the cut in both pools (grid +0.0634 above, +0.0082 below; real tasks +0.0260 and +0.0085).}}\par
\caption{The triage recipe. Disagreement (the share of candidates with $f \leq 1/2$) decides whether to move $\theta$; Equation~2 decides where to cut (intervals: Appendix~Q.4).}
\end{figure}
distribution the votes come from; against a greedy decode (165 of the 174 cells), majority voting still raises precision (median +0.077) while recall falls (median $-0.046$), so $\Fone$ barely moves (median +0.005); two practical corollaries are in Appendix~K.

\section{Real-World Applications}

\textbf{Six real-world tasks.}\ We applied $\tself$, $\trho$ and the recipe unchanged to six public tasks outside our grid: chemical and disease mentions in PubMed abstracts (BC5CDR; \citealp{li2016biocreative}), attribute values in product titles (OA-Mine; \citealp{zhang2022oamine}), clause categories in contract excerpts (CUAD; \citealp{hendrycks2021cuad})\footnote{CUAD gold counts clause spans that overlap the excerpt, as the prompt asks (Appendix~Q.8).}, typed PII in synthetic financial documents with machine-made labels, about 37\% of whose false positives at $f > 1/2$ look like missed PII (\citealp{gretel2024pii}; Appendix~Q.8), skills in job postings (SkillSpan; \citealp{zhang2022skillspan}) and toxicity attributes of online comments (Civil Comments; \citealp{borkan2019nuanced}). Each task has 14 open checkpoints and the hosted Claude Haiku 4.5 at $k = 20$, $\tau = 0.7$ (89 cells; one CUAD cell is below the $\Fone$ floor), scored with the ten-label protocol of Table~2 (Table~3; Appendix~Q.8). Pooled over the 89 cells, $\trho$ gains +0.0144 over majority (checkpoint-clustered interval [+0.0078, +0.0224]), beats the ten-label grid by +0.0087 [+0.0047, +0.0126] and $\tself$ by +0.0116, and is significantly below majority in 7 cells, against 27 for the grid and 28 for $\tself$. On these tasks $\tself$ is close to $\trho$ when output volume matches the gold; when the model over-produces, $\tself$ falls below majority and $\trho$ rarely does (split at $\rho = 1.2$, chosen after seeing the data, with $\rho$ from full labels: on the 49 cells above it $\tself$ gains $-0.0112$ and is significantly below majority in 26, $\trho$ +0.0077 and 6; on the 40 at or below, +0.0199 and +0.0226). Against a greedy decode, the usual single-output baseline, majority voting raises precision in all 89 cells (+0.099 [+0.066, +0.134]) at a recall cost of 0.053, and $\Fone$ in 77 (+0.026 [+0.017, +0.036]); $\trho$ beats greedy in all 89 (+0.040 [+0.030, +0.051]) and $\tself$ in 84 (+0.029 [+0.020, +0.037]). On all six tasks Haiku's disagreement is low (0.15--0.37, against the cut of 0.817), flagging a sharp, low-disagreement model: the recipe keeps majority voting without moving $\theta$; majority beats greedy by only +0.003 $\Fone$, so one call per input suffices, and no threshold moves its $\Fone$ by more than 0.024.

\textbf{An industrial extractor.}\ We also applied the recipe to an extractor developed for a production query-understanding system (34 filter types). Its samples are sharper than any grid cell, and the recipe flags every held-out cell, at $\tau \in \{0.7, 1.0, 1.3\}$, as low-disagreement (0.07--0.24), so its first step applies: on synthetic held-out queries majority voting without moving $\theta$ comes within 0.0007 of the oracle threshold, one greedy output ties it (within 0.0010 of the oracle), and $\tself$ ties majority too (Appendix~Q.9).

\textbf{Deployment cost.}\ With prefix caching, a 7B instruction model on one H100 costs about twice a greedy decode at $k = 5$ (1.7--2.2$\times$ over three tasks) and 4.8--8.5$\times$ at $k = 20$, about \$0.02--0.04 per 1,000 inputs at an assumed \$2.50 per GPU-hour (Appendix~Q.7).

\textbf{Newer and hosted models.}\ On 108 held-out cells from 12 newer checkpoints in six families (Qwen3, Qwen3.5, Gemma-4, Mistral-Small 3, OLMo-3.1, and the hosted Claude Haiku 4.5 and Sonnet 5), the result is one of robustness: these samplers are sharp, so there is little to gain (oracle +0.0175 over majority), and the recipe puts 104 of the 108 cells on the low-disagreement
\begin{table}[t]
\caption{Six real-world tasks, $k = 20$, $\tau = 0.7$: $\Fone$ gain over majority voting under the ten-label protocol of Table~2, 14 open checkpoints per task (one CUAD cell is below the $\Fone$ floor) and Claude Haiku 4.5. $\rho$: median over cells, from full labels. Maj. $-$ greedy: mean $\Fone$ of majority voting minus a greedy decode (full cells); majority has higher precision than greedy in every cell. The last row pools all 89 cells, Haiku included.}
\centering
\small
\setlength{\tabcolsep}{2.5pt}
\resizebox{\textwidth}{!}{\begin{tabular}{lcccccccccc}
\toprule
 & \multicolumn{7}{c}{Open checkpoints} & \multicolumn{3}{c}{Claude Haiku 4.5} \\
\cmidrule(lr){2-8}\cmidrule(lr){9-11}
Task & $\theta^* < \frac{1}{2}$ & $\rho$ & $\tself$ & $\trho(10)$ & Grid (10) & Oracle & Maj. $-$ greedy & $\tself$ & $\trho(10)$ & Oracle \\
\midrule
BC5CDR & 12/14 & 0.89 & +.0239 & +.0273 & +.0204 & +.0313 & +.0111 & +.0003 & +.0001 & +.0004 \\
OA-Mine & 13/14 & 0.86 & +.0143 & +.0165 & +.0083 & +.0183 & +.0073 & $-$.0008 & $-$.0007 & +.0018 \\
CUAD & 4/13 & 2.38 & $-$.0295 & $-$.0007 & $-$.0177 & +.0230 & +.0619 & $-$.0032 & +.0074 & +.0208 \\
PII & 7/14 & 1.49 & $-$.0050 & +.0084 & +.0059 & +.0269 & +.0666 & $-$.0011 & +.0039 & +.0237 \\
SkillSpan & 13/14 & 1.27 & +.0311 & +.0316 & +.0155 & +.0393 & $-$.0022 & $-$.0006 & +.0002 & +.0073 \\
Civil Comments & 0/14 & 5.78 & $-$.0187 & +.0076 & +.0018 & +.0308 & +.0236 & +.0003 & $-$.0013 & +.0049 \\
\midrule
All 89 cells & 51/89 & 1.28 & +.0028 & +.0144 & +.0057 & +.0271 & +.0260 & & & \\
\bottomrule
\end{tabular}}
\end{table}
side. On these 108 cells $\tself$ gains +0.0064 and is significantly below majority in 4, against 17 for $\theta = 0.25$; without Mistral-Small, about a quarter of whose samples are empty because the paper's stop string cuts its preamble, the gains on 99 cells are +0.0016 [$-0.0001$, +0.0037] for $\tself$ and +0.0023 [+0.0005, +0.0047] for $\trho$, and the below-majority counts are unchanged. $\trho$ on these cells plus Qwen2.5-72B: \S5 and Appendix~Q.10.

\section{Related Work}

\textbf{Voting and sampling.}\ The classical theory describes a vote between alternatives, where one half is the definition of majority \citep{condorcet1785essai,lam1997majority,kuncheva2004combining,zhou2012ensemble}. Self-consistency \citep{wang2023selfconsistency} and its scaling studies \citep{snell2025scaling,brown2024monkeys,liu2025rethinking,feng2026optimal} concern a single answer. None picks a set-valued threshold.

\textbf{Thresholding for F-measure.}\ \citet{lewis1995evaluating} and \citet{yang2001thresholding} set F-optimal thresholds for text classification; \citet{zhao2013fano} and \citet{lipton2014optimal} give the optimal cut on a calibrated score, which is Equation~1. Consistent plug-in estimators, Bayes-optimal F-maximizers and threshold tuning, including for multi-label and set-valued output, follow \citep{ye2012optimizing,dembczynski2011exact,koyejo2014consistent,narasimhan2014plugin,parambath2014fmeasure,pillai2013threshold,waegeman2014bayes,delcoz2009nondeterministic,mortier2021setvalued}. All assume a calibrated score; our subject is what happens when the score is a sample frequency.

\textbf{Consistency-based calibration and filtering.}\ \citet{lyu2025calibrating} derive confidence from sample consistency and report that instruction tuning makes it harder to calibrate; this and related work (Appendix~R) target one confidence score per answer. Closest to our setting, conformal factuality \citep{mohri2024conformal} drops the sub-claims of a response whose frequency across resamples falls below a threshold calibrated on annotated data, and \citet{cherian2024conformal} make that threshold a linear function of prompt features that include the mean and spread of the claims' frequency scores. These methods threshold a sample frequency over a set, as we do, but to guarantee that every kept claim is correct, using labels from the target task; we target the $\Fone$-optimal threshold, explain where it lies, and set it with no target labels. Our object is a per-candidate threshold for a set, the sharpness mechanism that moves it, and zero-label rules for it.

\textbf{Where the miscalibration comes from.}\ Post-training is known to degrade calibration \citep{kadavath2022know,openai2023gpt4,zhu2023calibration,xie2024adaptive,leng2025taming} and to reduce output diversity \citep{kirk2024rlhf,murthy2025fish,west2025base,yue2025rl}. \citet[\S3.3]{kadavath2022know} found that a single temperature largely restores an RLHF policy's calibration, and \citet{huang2025sharpening} formalise post-training as sharpening a policy toward high-likelihood outputs. \S4 tests this temperature account under control, matching instruction-tuned and base checkpoints of the same model on sharpness, for the score self-consistency actually uses. It holds wherever matching is possible and is untestable beyond that range (see also Appendix~R).

\textbf{Combining set-valued outputs.}\ \citet{xie2023zeroshot} aggregate repeated NER outputs with exactly the majority rule; \citet{khalighinejad2024polymer} keep extracted records found in at least $\alpha$ of the samples, with $\alpha$ tuned on validation data; \citet{nair2024midgard} argue plain voting fits structured outputs poorly and aggregate graphs with an MDL objective whose node and edge frequency cut-offs are cross-validated on the few-shot examples; \citet{thirukovalluru2024atomic} threshold atomic units with a validation-tuned threshold. None connects the threshold to the F-measure literature or to calibration, or sets it without labels; where it is tuned, it is tuned on labelled examples, which is the few-label grid search of Table~2 (whole-sample selectors and label-free estimation: Appendices~H and R).

\section{Discussion}

\textbf{What is new, and what is not.}\ The optimality condition is classical and we use it as such, and $\tself$ is the classical cut applied to sample frequencies. Our contributions concern the score self-consistency actually thresholds, a sample frequency, which the F-measure thresholding literature does not study: how it is miscalibrated across set-valued tasks and model families, what explains the miscalibration, and the result that its scale cancels from the optimal threshold, so that, where precision is proportional at the cut, a gold count replaces a calibration map. The condition says why one half is wrong, which way to move, and when there is nothing to gain (Appendix~R: why sample frequency, not likelihood; which rule to use).

\section{Limitations}

The newer-model test covers 108 held-out cells from 12 newer checkpoints (six families, two hosted), plus Qwen2.5-72B; these samplers are sharp, so the gains there are small (open-weight choice: Appendix~M). Our models range from 360M to 72B parameters, plus two hosted models; the sharpest of them (Qwen3, Gemma-4) have flat $\Fone$ curves near the optimum, which for Qwen3 already lies above one half, and we expect the practical gain from tuning $\theta$ to keep shrinking as samplers sharpen, while the diagnostic value of disagreement remains. The Proposition assumes precision proportional to frequency; this holds on average but not just below the cut in cells whose optimum lies above one half, where $\tself$, capped at one half, falls short and $\trho$ narrows the gap without closing it (CUAD: $-0.0007$ against an oracle +0.0230). The real-world evidence covers six tasks. The threshold result matters when the model is fixed by cost, latency, licensing or privacy; otherwise a bigger model at $k = 1$ usually wins. We use micro-averaged $\Fone$ with one global threshold per cell; instance-wise averaging has a different optimum, and per-example adaptive thresholds did not beat a single swept $\theta$ in our tests. Solved on item-level labels, neither Equation~1 nor recalibration beats a grid search on the same labels; Equation~2 with gold counts ($\trho$) does beat a ten-label grid search. The sharpness result spans 17 matched base/instruct pairs; the residual tuning effect after matching is indistinguishable from zero, and we claim no size for it. Several corpora repeat sentences between splits (up to 19.0\% on WikiANN-ar); this affects every model and threshold equally but means absolute scores are not contamination-free.

\section{Conclusion}

When the output is a set, self-consistency faces a question the scalar theory of voting does not contain: where to threshold the frequencies. Practice uses one half, inherited from a setting where it was never a choice. The optimal cut is known for calibrated scores \citep{zhao2013fano,lipton2014optimal}, but a sample frequency is not calibrated, so the optimum lies below one half in 192 of 246 cells, and a threshold chosen on held-out examples beats one half in 189. The miscalibration is explained by sampling sharpness, to which temperature and instruction tuning are two routes, and to first order the scale of the miscalibration cancels from the optimal threshold. So a good threshold can be set from samples already drawn, plus ten gold counts when the model over-produces: on our grid $\tself$, which needs no labels, beats a ten-label grid search; $\trho$ adds the gold counts of ten inputs and beats grid search on six real-world tasks; and the recipe of Figure~4 says when moving the threshold is worth it. Two findings run against the usual advice: the gain is largest where extraction is failing, which makes it a diagnostic rather than free accuracy, and what aggregation buys is precision, not recall. On a working extractor voting buys little, and knowing that without labels is the point.

\section*{Reproducibility Statement}

Raw generations for every cell, the scoring and analysis code, and scripts that regenerate every table and figure are in the supplementary material (the main-grid generations, which exceed the upload limit, at an anonymous link given in its README), so all numbers recompute without a GPU, with two exceptions: the industrial case study, whose data cannot be released (we release its aggregate results; its thresholds and metrics use the same released analysis functions), and the manual label audits, which are human judgements. Numbers from the original analysis are emitted as macros by the analysis code; numbers added in revision are taken from released scripts. Setup details are in Appendix~B.3.

\section*{AI Use Statement}

AI tools were used only to edit and refine text originally written by the authors. The authors reviewed the edits and take full responsibility for the content.

\bibliography{references}
\bibliographystyle{iclr2027_conference}

\appendix
\section{Appendix}

This appendix has three jobs. Sections B--C explain how the experiments were run and the checks that guard the reported numbers. Sections D--E give the reasoning and the failed attempts behind the main results. Sections F.4--F.11 are the complete tables, provided in the supplementary material (\texttt{supplement.pdf}): the main text shows one slice of each result, and these show every cell. The map below links each appendix to the claim it supports.

\begin{center}
\small
\begin{tabular}{lp{204.1pt}p{113.3pt}}
\toprule
Appendix & Content & Supports \\
\midrule
B & how the experiments were run; cell accounting (B.7) & \S2, Box 1, every count \\
C & checks and safeguards & every number \\
D & the optimal threshold in detail; reliability; nulls; band width & \S3, \S4 \\
E & failure modes and negative results & the diagnostic of \S5 \\
F & complete results (F.4--F.11 in the supplement) & \S\S3--6 \\
G, H & frontier; whole-sample selectors & \S6, \S8 \\
I & measurement corrections & \S6 \\
J, L & rules compared; sensitivity of the fit & \S3 \\
K & what aggregation buys, in full & \S6 \\
M & limitations in full & \S10 \\
N, O & accuracy control; temperature sweep & \S4, Table 1 \\
P & recalibration ladder; label budgets; shrinkage & \S4, \S5 \\
Q & proof of Proposition 1; learned predictor; $\trho$; shift; deployment cost; real tasks; case study; newer models & \S\S4--7 \\
R & further related work; why sample frequency & \S8, \S9 \\
\bottomrule
\end{tabular}
\end{center}

\section{How the Experiments Were Run}

\subsection{Generating the samples}

Every (model, dataset) pair gets one generation run. In that run we produce, for each evaluation example, one greedy continuation and twenty samples at temperature 0.7 with top-$p$ 0.95. Every value of $k$ we report is a prefix of that one list of twenty. This matters more than it sounds. The usual practice is to run $k = 1$ greedily and $k > 1$ with sampling, which changes two things at once, and we found the size of that confound to be as large as the effect people are arguing about (Appendix I).

Sampling stops at the first of \texttt{\textbackslash nText:}, \texttt{\textbackslash nQuestion:}, \texttt{\textbackslash nSchema:}, or the token cap. We added those stop strings after discovering what happens without them; see \S E.

\subsection{Models}

31 checkpoints across 7 model families: Qwen2.5 (0.5B/1.5B/3B/7B/14B), OLMo-2 (7B, 13B), Mistral-7B, Falcon3 (3B, 7B), Granite-3.1 (2B, 8B) and SmolLM2 (360M, 1.7B), each in base and instruction-tuned form, plus Phi-3.5-mini-instruct. Having base and instruction-tuned checkpoints of the same model lets us separate the effect of tuning from the effect of model family, which a comparison across families alone cannot do.

\subsection{Tasks}

Nine evaluation sets, covering five kinds of set-valued output, plus two single-answer controls.

\emph{Flat NER.} CoNLL-2003 \citep{tjongkimsang2003conll}, 4 entity types, English, 500 examples. WikiANN \citep{pan2017crosslingual} in German, Spanish, Chinese and Arabic, 3 entity types (PER/ORG/LOC), 400 examples each, from the \texttt{unimelb-nlp/wikiann} release. WikiANN is silver-standard data projected from Wikipedia links, so its annotation standard differs from CoNLL's; that is why we use it, since a result that only holds under one annotation guideline is not a result about set-valued aggregation.

\emph{Fine-grained NER.} Few-NERD \citep{ding2021fewnerd}, 66 fine types, English, 500 examples. The prompt enumerates all 66 types verbatim.

\emph{Relation triples.} CoNLL04 \citep{roth2004conll04}, 288 examples (the full parsed test split), scored as exact (head, relation, tail) matches over five relation types.

\emph{Multi-label classification.} GoEmotions \citep{demszky2020goemotions}, 400 examples, 27 emotion labels plus \texttt{neutral}, all enumerated in the prompt.

\emph{Keyphrase extraction.} Inspec \citep{hulth2003keyword}, 400 examples, from the \texttt{memray/inspec} release pinned at commit \texttt{ec922df}. An item is a keyphrase string, matched after whitespace normalisation and lowercasing.

\emph{Single-answer controls.} TriviaQA \citep{joshi2017triviaqa} and a synthetic JSON extraction task at 2, 5, 10, 20 and 50 fields. These produce one answer, so there is no candidate set and no threshold to place. They appear in the tables because they were part of the same sweep and because the measurement corrections apply to them, but the threshold result does not concern them.

\subsection{Train/test overlap in these corpora}

Few-shot exemplars come from the training split, and the pipeline asserts they are disjoint from the evaluation ids. That assertion is weaker than it looks: shot ids carry a \texttt{train} prefix and evaluation ids a \texttt{test} one, so the intersection is empty by construction and the check can never fire. It also compares identifiers rather than text. We therefore added a check on the text itself, which drops any exemplar whose sentence also appears in the evaluation set, and measured how much overlap the corpora contain in the first place:

\begin{center}
\begin{tabular}{lr}
\toprule
corpus & test items also in train \\
\midrule
CoNLL-2003 & 3.6\% \\
Few-NERD & 9.6\% \\
WikiANN-ar (worst) & 19.0\% \\
\bottomrule
\end{tabular}
\end{center}

This is a property of the corpora rather than of our sampling. It is identical across models, thresholds and sample budgets, so it cannot generate any of the differences this paper reports. It does mean that absolute scores on these sets are not contamination-free, and we do not present them as such.

\subsection{Sampling the evaluation sets}

Evaluation sets are 500 examples drawn with a seeded random generator (300 for the auxiliary JSON sweep and for the extended-budget runs). We draw randomly rather than taking the first $N$ rows because CoNLL's test split is ordered by document, and its first few hundred sentences are dominated by sports result tables --- a sample that is neither random nor representative.

Few-shot examples come from the training split, and the runner checks before generating that no evaluation example appears among them.

\subsection{Scoring}

Nothing is scored during generation. The raw samples are written to disk, and every number in this paper is computed afterwards from those files. This is why we could revise the parser, the metric and the aggregation rule several times without regenerating anything, and it is why a reader can recompute any of our numbers without a GPU.

For NER we compare multisets of (text, type) pairs, so a mention that appears twice in the gold annotation must be produced twice.

\subsection{Cell accounting}

Every count in the paper is stated in one of the units below. The main grid has $29 \times 9 = 261$ possible set-valued cells. Two rules remove 15 of them before any threshold is fitted: an $\Fone^* < 0.10$ floor (12 cells, including 8 OLMo-2-Instruct cells that refuse to answer) and an input-invariance check (3 SmolLM2 cells on GoEmotions whose outputs do not depend on the input). With all 261 cells put back, the predictor gains +0.033 $\Fone$, the constant $\theta = 0.25$ +0.029 and the oracle +0.051, so the exclusions do not favour the predictor. The predictor of Table 15 is fit on all 246 fitted cells. The submitted version used 239, because seven raw files had failed to load; with all 246 the six-cell gain is +0.0031 instead of +0.0027, and the predictor is strictly above majority on 6 of 6 cells instead of 5 of 6, the sixth by 0.314 against 0.313.

\begin{center}
\small
\begin{tabular}{p{70.8pt}p{159.2pt}rp{93.1pt}}
\toprule
Unit & Definition & $n$ & Used in \\
\midrule
Checkpoint & one released model & 31 & \S2 \\
Checkpoint pair & base and instruction-tuned versions of one model: 14 in the main grid (6 families), 17 with the added pairs of \S4 & 14 / 17 & \S4, Table 1 \\
Cell & one checkpoint on one set-valued dataset, $\tau = 0.7$, 1 greedy + 20 samples & 261 & throughout \\
Fitted cells & $261 - 12$ below the $\Fone^*$ floor $-3$ input-invariant & 246 & \S3, \S5, Table 2 \\
Scored cells & no $\Fone$ floor; at least 50 candidates & 259 & Table 1 rows 1--2 and mass row; App. D.4, P \\
Null-test cells & $261 - 12$ below the $\Fone^*$ floor & 249 & App. D.8, D.9 \\
Precision/recall cells & 29 checkpoints $\times$ 6 NER datasets & 174 & \S6 \\
Label-budget subset & fitted cells on CoNLL, Few-NERD, WikiANN-de (42 at $\Fone \geq 0.4$, 40 below) & 82 & \S5 \\
Base/instruct cell pairs & both arms of a pair scored on the same dataset, $\tau = 0.7$ (of 126) & 124 & Table 1, \S4 \\
Sweep cells & a checkpoint pair on one dataset in the temperature sweep & 57 & Table 1, \S4 \\
Tuned sweep points & a sweep cell's tuned arm at one $\tau$ (14 pairs). Submitted base range: 147 matched, 114 unmatched, 24 excluded; nine base temperatures: 235 matched, 30 unmatched, 20 excluded & 285 & \S4, Table 1 \\
Transfer cells & Qwen3-8B/32B $\times$ CoNLL, Few-NERD, GoEmotions & 6 & \S4, Table 15 \\
Size pairs & a model at $k = 20$ against the next size up at $k = 1$ & 8 & \S6, App. F.1 \\
Greedy-vs-sampled cells & all non-JSON cells of the generation grid, including the single-answer controls (unrelated to the 285 tuned sweep points) & 285 & App. I \\
\bottomrule
\end{tabular}
\end{center}

Of the 285 tuned sweep points, 147 have a base temperature within 0.05 in mean candidate frequency and are matched; 114 have none (100 sharper than the base at every temperature, 8 less sharp at every temperature, 6 between two base temperatures); 24 are excluded before matching (14 below the $\Fone$ floor, 7 without a base arm of comparable candidate count, 3 with too few candidates to score).

\section{Checks and Safeguards}

\subsection{How numbers enter the text}

Numbers from the original analysis are emitted as LaTeX macros by the analysis code and referenced by name, so they cannot drift from the results; numbers added in revision are taken from released scripts.

\subsection{The integrity checker}

The analysis refuses to run unless the store of generated samples passes six checks:

1. every record's own dataset field matches the dataset its filename claims, so no table can quietly mix two datasets; 2. every example has exactly the declared number of samples; 3. few-shot example ids never appear among the evaluation ids; 4. no example id appears twice within a cell; 5. every confidence interval we report, in every results file, contains its own point estimate; 6. evaluation-set sizes agree across the cells of a dataset, and a constrained-decoding cell covers the same examples as its unconstrained counterpart.

Each check exists because we hit the corresponding failure. Check (5) is worth copying: it is two lines of code, and it catches a failure that is otherwise easy to ship: intervals that do not contain their own estimates.

\subsection{The checker is itself tested}

A checker that passes everything is worthless. Ours ships with a self-test that takes the real sample store, splices two hundred Few-NERD records into the middle of a CoNLL cell, truncates another cell's sample lists from twenty to seven, and asserts that both are caught. A checker that inspected only the first rows of each file would pass exactly that sabotage, so the test guards against it.

\section{The Optimal Threshold in Detail}

\subsection{Deriving the condition}

Let $P$ be the number of items emitted at threshold $\theta$ and $G$ the number of gold items, so that $F_1 = 2TP/(P + G)$. Lower $\theta$ slightly, so that $dN$ more candidates are emitted, and suppose a fraction $q$ of them are correct. Then $dTP = qdN$ and $dP = dN$, so
\[
\mathrm{d}F_1 = \frac{2\,\mathrm{d}N\,\bigl[q(P+G) - \mathrm{TP}\bigr]}{(P+G)^2},
\]
which is zero exactly when $q = TP/(P + G) = F_1/2$.

In words: keep admitting candidates for as long as the ones you are admitting are right more than half as often as your current score. A system at $F_1 = 0.6$ should accept a candidate whose chance of being correct is better than $0.3$. Requiring a majority --- better than $0.5$ --- is the right rule only for a system already scoring $F_1 = 1$.

\subsection{What the single-answer case does and does not contain}

For \emph{binary} majority voting under 0--1 loss there is no threshold to choose. If each of $k$ votes is right with probability $p$, the majority is right with probability $Pr[Binom(k, p) > k/2]$ \citep{condorcet1785essai,lam1997majority,kuncheva2004combining,polikar2006ensemble,zhou2012ensemble}, and one half is the definition of majority rather than a setting.

This does not mean scalar voting has no threshold anywhere. Plurality voting over more than two alternatives contains no one half at all. Selective prediction gives scalar voting a real threshold --- emit the plurality answer only when its vote share clears $\theta$, otherwise abstain --- which is the standard risk--coverage knob and is well studied. Weighted voting replaces the single knob with a vector of them. The accurate claim is narrow: the threshold in the \emph{set-valued} case is not inherited from the definition of majority, and its $F_1$-optimal value is not one half.

\subsection{Reliability of the sample frequency}

For every candidate we have a sample frequency and a correctness label, so we can bin by frequency and read off how often candidates in that bin are right. A perfectly calibrated score would put the ``\% correct'' column on top of the ``mean $f$'' column and the gap at zero. Table 4 shows it is negative in essentially every bin of every family: the frequencies are overconfident throughout, and the gap widens as the frequency rises. The practical consequence is the last row of each block --- candidates that appear in nearly every sample, which any conventional threshold admits, are the ones whose frequency overstates them most.

\subsection{One global threshold, chosen once on labelled cells}

Per-cell tuning needs labels for every cell. The cheaper rival is one constant used everywhere. Scored on held-out examples over 259 cells, the best single constant is $\theta = 0.250$, worth +0.029 $F_1$ over the convention and better than it in 176 of 259 cells. That is 66\% of what per-cell grid search buys and 54\% of what a per-cell oracle buys, with no labels from the cell it is applied to. The curve is flat: every constant in $[0.100, 0.475]$ beats one half on average.

We report this because it is the natural baseline for our own practical recommendation. At $\tau = 0.7$ and $k = 20$ a constant near one quarter captures most of the gain, but it goes stale under temperature shift and is significantly below majority in 38 of 89 real-task cells (Appendices Q.6 and Q.8); the rules of \S5 adapt.

\subsection{The multi-label result is partly an averaging artifact}

Multi-label classification is the family where the best threshold most often sits above one half, and it is tempting to read that as a clean confirmation: the models over-produce labels, so the frequency is miscalibrated upward, and the condition predicts the direction while the naive plug-in rule does not.

That is not the whole story. Everything in this paper optimises \emph{micro}-averaged $F_1$ with a single global threshold. The multi-label literature has long observed that micro, macro and instance-wise averaging have different optima \citep{dembczynski2011exact,ye2012optimizing}. We therefore recomputed the GoEmotions optimum under instance-wise averaging --- $F_1$ computed per example and then averaged --- on exactly the same candidates (all 29 scored GoEmotions cells, before the exclusions of Table 7):

\begin{center}
\begin{tabular}{lrr}
\toprule
 & micro & instance-wise \\
\midrule
cells with $\theta^* > 1/2$ & 7 of 29 & 1 of 29 \\
\bottomrule
\end{tabular}
\end{center}

Under instance-wise averaging the effect largely disappears. So the accurate statement is that the above-half optimum on multi-label is specific to micro-averaging, and is at least as much a property of the averaging choice as of the model's calibration. We therefore do not treat this family as a clean confirmation of the condition. It is a reminder that ``the'' optimal threshold is defined only once you have said which $F_1$ you mean.

\subsection{The condition is necessary, not sufficient}

Equation (1) characterises a stationary point. It does not by itself identify the global optimum, because $F_1$ along a candidate ranking is not concave: $q(\theta){-}F_1(\theta)/2$ can change sign several times, and the condition holds at every crossing. We counted the crossings. Only 114 of 246 cells (single-crossing cells) have a single one; the worst has 43. Our solving rule --- walk down the ranking and stop at the last point where the band precision still exceeds $F_1/2$ --- therefore picks a crossing, not necessarily the best one, and this is one reason it does not beat a grid search. A reader should treat the condition as describing where an optimum must sit, not as an algorithm for finding it.

Two further scope limits we should state plainly. The result is for \emph{micro}-averaged $F_1$ with a single global threshold and a fixed gold count; instance-wise and macro averaging have different optima, a point the multi-label literature makes at length \citep{dembczynski2011exact,ye2012optimizing}. And the perturbation $\mathrm{d}N$ is continuous while frequencies are multiples of $1/k$, so the condition is an approximation at small $k$ in the same way it is for any derivative taken over a discrete grid.

\subsection{Where the condition does not apply}

Equation (1) describes an interior optimum: a point where admitting one more candidate stops paying. Some cells have no such point. If a model already produces exactly the gold set and nothing else, there is no marginal candidate, the best threshold is any value that keeps what it has, and the condition is vacuous rather than wrong.

That is not hypothetical. Our synthetic JSON task is set-valued in the right way --- a candidate is a~(field, value) pair --- but the models solve it: six of its cells sit at $F_1 \geq 0.99$. We list them in Section F.7 of the supplement and exclude them from the fit, because scoring a first-order condition on a corner solution would tell us nothing either way.

\subsection{What the agreement in Figure 3 does and does not show}

This is the most important caveat in the paper and we would rather state it ourselves than have it found for us.

Equation (1) is a first-order condition evaluated at an argmax. We locate $\theta^*$ by sweeping the candidate ranking for the rank that maximises $F_1$, and then measure $q$ as the gold rate in a band centred on that same rank. Moving from rank $i$ to $i + 1$ raises $F_1$ exactly when the candidate at $i + 1$ is correct more often than $F_1(i)/2$, so a band average taken at the maximum is squeezed toward $F_1^*/2$ by the definition of the maximum. Some agreement is therefore guaranteed before any data is collected. The question is how much.

We answer it with three controls, all in the released \texttt{nulls.py}.

\textbf{A mechanical null.} We build synthetic ranked lists whose precision decays smoothly along the rank, $p = b(1 - x)^a$ with $a$, $b$, list length and gold count drawn at random. Nothing is assumed except that the ranking is informative and locally smooth; no claim about $F_1$ is built in. Running our own estimator on these gives MAE 0.020 and correlation 0.914, against 0.033 and 0.915 on the real data (the 249 null-test cells of Appendix B.7). The null fits at least as well as our measurements do.

\textbf{A permutation null.} Shuffling $f_m$ within a cell keeps the frequency distribution and the gold count but destroys any link between how often a candidate is sampled and whether it is correct. Its MAE is 0.063 against our 0.033 --- clearly worse, which is the one thing this family of tests establishes: sample frequency does carry information about correctness.

We must immediately qualify that, because it is the statistic and not the null that is doing the work. On \emph{correlation} the permutation null scores 0.950 against our 0.915 --- that is, destroying the link between frequency and correctness \emph{improves} the correlation that Figure 3 plots. We report both statistics for the null, since reporting only one would be selective. The lesson is the one the rest of this section draws: correlation across cells is driven by between-cell variation in $F_1$ level and carries almost no evidence about the condition. MAE is the only one of the two that discriminates at all, and even it is beaten by the mechanical null.

The same statistic at non-optimal ranks. Reading the band at the 25th, 50th and 75th percentile of the ranking instead of at the argmax gives MAE 0.146, 0.084 and 0.095. So the argmax location does matter; a statistic read at an arbitrary rank is far off.

\textbf{What we conclude.} Figure 3 is not a test of Equation (1). Equation (1) is a theorem; it does not need testing, and it could not have failed. What the figure measures is the size of the discretisation and band-width error in our own estimator --- useful for judging whether the quantity is measurable at this sample size, and nothing more. A reader should take the correlation as a sanity check on our instrumentation, not as evidence for a mechanism.

The estimator is also not the one the prose describes. We speak of the candidates one is ``on the verge of admitting'', which are the ones just below the cut, but $q$ is measured over a symmetric band straddling it. Measured one-sided over the 400 candidates below the cut, the fit is markedly worse: MAE 0.074 and slope 0.422, against 0.033 and 1.143 symmetric. We report the symmetric band because it is what the code has always done, and we flag the discrepancy rather than quietly adopting whichever is more flattering. The one-sided number is the more honest measure of how well a practitioner could estimate $q$ from below the cut alone.

\subsection{The band width is a free parameter}

In the words of \S3: The measurement does not hinge on how wide a band of candidates we average over: MAE stays between 0.027 and 0.046 for bands of 50 to 2,000 candidates (Appendix D.9).

$q$ is the fraction of correct items among the candidates straddling the cut, so it has to be measured over a band of finite width. That width is a free parameter and the fit moves with it. Measured over the 249 null-test cells (Appendix B.7):

\begin{center}
\begin{tabular}{lrrrrr}
\toprule
band & 50 & 100 & 200 & 400 & 2000 \\
\midrule
slope & 0.979 & 0.991 & 1.057 & 1.143 & 1.307 \\
MAE & 0.046 & 0.032 & 0.027 & 0.033 & 0.041 \\
\bottomrule
\end{tabular}
\end{center}

One could read the monotone rise as attenuation from measurement error: noise in a regressor pulls a slope toward zero, so a wider band should move it toward one. We do not use that reading as support for the condition. The mechanical null of Section D.8, in which nothing is true except that the ranking is monotone, produces the same monotone trend for the same reason. The trend is a property of band-averaging, not evidence about Equation (1). We report a band of 400 candidates throughout, chose it before looking at the slope, and note that the slope crosses one between bands of 100 and 200 and keeps rising after; the claim that its interval covers one is therefore a statement about this band width, and we do not lean on it.

\section{Failure Modes and Negative Results}

We report these because they cost us time, and because two of them are mistakes a reader could easily repeat.

\subsection{Generating without a stop sequence}

Our first runs had no stop strings. Base and weakly-tuned models answer the question and then keep going, inventing further ``Text: ... Output: ...'' blocks until they hit the token limit. Our parser's fallback path, which scrapes any JSON-looking object out of the text, then harvested entities from those invented continuations and scored them as mistakes on the current sentence. For Qwen2.5-14B base on CoNLL this affected 353 of 500 examples.

Because the invented content differs between samples, aggregation removed it. The result looked like a large, clean precision gain. It was largely an artifact of the harness. Fixing it cut the largest precision movement by roughly a factor of three and reversed the sign of one number. The lesson is narrow and practical: with a permissive parser, a missing stop sequence looks exactly like a real effect.

\subsection{Ranking samples by structural validity}

An appealing idea is to pick the sample that looks best formed --- parses cleanly, uses only permitted labels, contains no duplicates --- and use it. We implemented it and it does not work: mean $-0.016F_1$ against majority voting, with more significant losses than wins after correction. It is in Section F.6 of the supplement so that nobody else has to try it.

\subsection{Naming a few label types instead of all of them}

Our first Few-NERD prompt named eight of the sixty-six types as examples, in the style of ``a fine-grained type such as person-athlete, location-GPE, ...''. Between a quarter and a half of the types the models produced did not exist in the schema, and most of their predictions clustered on the eight types we happened to mention. We were measuring our prompt. Listing all sixty-six types dropped the invented-type rate from $44.8\%$ to $12.2\%$ on average, and to under $5\%$ for the stronger models.

\subsection{Applying a chat template twice}

This is the most expensive mistake we made, and the one that best illustrates the paper's own thesis, so we give it in full.

We built prompts with the tokeniser's \texttt{apply\_chat\_template} and handed the resulting \emph{string} to the inference engine. The engine tokenised it again, adding a beginning-of-sequence token to a string that already had one. This mattered for Mistral-7B-Instruct and only for it, of the four instruction-tuned families we ran: we checked the others directly by tokenising each template with and without special tokens, and Qwen, OLMo-2 and Phi produce identical sequences either way. OLMo-2's template does emit a leading \texttt{<|endoftext|>}, but its tokeniser does not add a second one, so it escapes the bug for a different reason than Qwen and Phi do. For Mistral, the doubled prefix pushed the model into echoing the control token \texttt{[INST]} before its answer. Our JSON parser takes the first balanced bracket block, found \texttt{[INST]}, failed to parse it, and recorded the example as a total failure. The answers themselves were frequently correct. This affected 336 of 500 CoNLL prompts, 184 of 400 WikiANN-de, and 141 of 500 Few-NERD.

The effect on our own numbers was large, and all in the direction of making our result look better:

\begin{center}
\begin{tabular}{lrrrr}
\toprule
 & \multicolumn{2}{c}{with the bug} & \multicolumn{2}{c}{fixed} \\
\cmidrule(lr){2-3}\cmidrule(lr){4-5}
cell & $F_1$ at $\theta{=}\frac{1}{2}$ & gain & $F_1$ at $\theta{=}\frac{1}{2}$ & gain \\
\midrule
Mistral / CoNLL & 0.188 & $+0.172$ & 0.466 & $+0.030$ \\
Mistral / Few-NERD & 0.000 & $+0.233$ & 0.366 & $+0.004$ \\
Mistral / CoNLL04 & 0.000 & $+0.082$ & 0.263 & $+0.004$ \\
\bottomrule
\end{tabular}
\end{center}

Two of these cells scored exactly zero at the conventional threshold, which made the gain from moving the threshold look enormous; one of them alone contributed almost half a point of $F_1$ to a 24-cell mean. After the fix the cells are ordinary, and the gains are near zero.

We are reporting this rather than quietly regenerating because it is the clearest evidence we have for the paper's practical claim. A large gain from moving the threshold is a signal that the candidate set is full of items the model produces rarely and gets wrong. That is usually a broken pipeline, and here it was ours. A reader who finds a large threshold gain in their own system should look upstream before celebrating.

\subsection{Showing the model escape sequences instead of text}

The third failure of the same family, and the most instructive, because the diagnostic pointed straight at it.

Few-shot demonstrations were built with Python's \texttt{json.dumps}, which defaults to \texttt{ensure\_ascii=True}. Every non-ASCII target was therefore shown to the model as escape sequences rather than as text:

\begin{quote}
\small\texttt{Output: [\{"text": "\textbackslash u062f\textbackslash u0627\textbackslash u064a\textbackslash u0648 ...", "type": "ORG"\}]}
\end{quote}

The instruction says to copy the mention \emph{as it appears}, and the demonstrations show something else, so the models copied the demonstrations. Escape sequences appeared in 63\% of Arabic greedy outputs and 51\% of Chinese ones, against 0\% for English and 6\% for Spanish. Models cannot reliably hand-encode UTF-16, so the answers came out as noise --- which is exactly what we observed and misread as hallucinated spans.

Fixing it (\texttt{ensure\_ascii=False}) and regenerating all 48 WikiANN cells:

\begin{center}
\begin{tabular}{lrrrr}
\toprule
 & \multicolumn{2}{c}{escaped} & \multicolumn{2}{c}{fixed} \\
\cmidrule(lr){2-3}\cmidrule(lr){4-5}
cell & $F_1$ at $\frac{1}{2}$ & gain & $F_1$ at $\frac{1}{2}$ & gain \\
\midrule
Qwen2.5-14B-it / WikiANN-ar & 0.056 & $+0.071$ & 0.583 & $+0.021$ \\
Qwen2.5-7B-it / WikiANN-ar & 0.095 & $+0.110$ & 0.479 & $+0.011$ \\
Phi-3.5-mini / WikiANN-ar & 0.004 & $+0.020$ & 0.512 & $+0.026$ \\
Qwen2.5-14B-it / WikiANN-zh & 0.193 & $+0.044$ & 0.527 & $+0.007$ \\
\bottomrule
\end{tabular}
\end{center}

The signature is identical to the other two bugs: a cell that looks like a weak model with a large threshold gain turns out to be a working model behind a broken harness, and the gain evaporates once the harness is fixed. Arabic was not a capability result. Three for three, the diagnostic pointed at a real problem. This is the practical form of the recommendation in \S5: the diagnostic tells you where to look, not what you will find.

We also checked Arabic, whose scores were low, and got this wrong the first time. We observed that the predictions were spans absent from the input rather than near-misses, and concluded it was genuine model failure. The observation was right and the inference was backwards: the spans were absent from the input because the model was hand-encoding characters it had been shown as escape sequences. This is the third bug of the same family we found in our own harness, and the one our own diagnostic pointed at and we still misread.

\subsection{Joining Chinese characters with spaces}

WikiANN's Chinese portion is tokenised into single characters. We built the input text, and the gold spans, by joining tokens with a space, which is correct for German, Spanish and Arabic and produces nonsense for Chinese: a sentence arrived as \raisebox{-1.5bp}{\includegraphics[width=68.7bp]{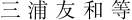}}. Models that read Chinese fluently were asked to tag text no one has ever written, and we recorded the result as a capability measurement. We now join Chinese without a separator and rebuild the gold spans the same way.

\subsection{A threshold placed on a mass point}

Frequencies are multiples of $1/k$ and pile up at $f = 1$: for Phi-3.5-mini, 36\% of all candidates appeared in every single sample. A rule written as $f > \theta$ with $\theta$ set to $1.0$ therefore emits nothing at all, and one of our cells scored a catastrophic $-0.267$ for that reason alone. (These two figures are recorded from the run that had the bug, so unlike every other number in this paper they are not regenerated by the current code, which no longer produces the failure.) We now place $\theta$ strictly between adjacent achievable frequencies.

\section{Complete Results}

The following tables give every cell. Aggregation is majority voting at $\theta = 1/2$ unless stated otherwise, and $k = 20$ where a single $k$ is shown.

\subsection{Aggregation against scale, in detail}

A paper about how to spend compute at test time owes an account of the obvious alternative: spending it on a bigger model. We count FLOPs from measured token lengths as $2P(T_{\mathrm{prompt}} + kT_{\mathrm{out}})$, charging the prompt once per example because the $k$ samples share it, and compare each model at $k = 20$ against the next size up at $k = 1$ (Table 5).

The comparison goes against aggregation. In 7 of 8 pairs the larger model at one sample is both better and cheaper: twenty samples cost a median 1.4 $\times$ the FLOPs of a single sample from the next size up, and usually buy less. The exception is Few-NERD at 7B, where the fine-grained label space leaves enough removable low-frequency output for thresholding to win.

We say this plainly because it bounds everything else here. If a bigger model is available and you can afford to serve it, that is usually the better purchase. The threshold result matters in the common case where you cannot --- the model is fixed by cost, latency, licensing or privacy --- and the only remaining choice is what to do with samples you are already drawing. There the threshold is free, and the conventional one is leaving +0.040 $F_1$ on the table (Table 2).

\subsection{Choosing \texorpdfstring{$\theta$}{theta} from few labels}

We expected the labelled plug-in --- Equation (1) solved on the development half --- to be the more sample-efficient \emph{estimator} of the two, since it needs only a local quantity where a grid search must find the argmax of a whole noisy curve. It is not: it trails grid search at every budget we tried, by 0.006 $F_1$ on average (Table 6). We report this because it is the obvious thing to check and the answer is not the one we guessed. The zero-label rules of \S5, by contrast, need no development labels and beat a small-budget grid outright. Either way, tuning $\theta$ turns out to be nearly free: 10 labelled examples already recover 47\% of all the gain available at any budget we measured, and a single global constant, chosen once on labelled cells with no labels from the cell it is applied to, captures 66\% of what per-cell tuning buys (Appendix D.4). Splitting cells by the $F_1$ they reach at $\theta = 1/2$ (\S5): on the 42 label-budget cells (Appendix B.7) at or above 0.4, a ten-label grid search has median gain $-0.012$ and hurts in 27; on the 40 weaker cells it gains +0.038. Gain and quality correlate at $-0.54$.

\subsection{The condition by task family}

Relation extraction is the weakest fit. Its correlation is low, but so is its range: every model we tested scores between $0.000$ and $0.304F_1$ on CoNLL04, so $F_1^*/2$ varies over a narrow band and a correlation taken across 26 such cells is not a stable statistic. We report it for completeness and do not interpret it. The direction is the same as everywhere else: the best threshold is below one half in 23 of 26 cells, and moving there is worth a median $+0.080F_1$.

\subsection{The full grid}

The complete table for this section is in the supplementary material (Section F.4 of \texttt{supplement.pdf}).

\subsection{Precision and recall, every cell}

The complete table for this section is in the supplementary material (Section F.5 of \texttt{supplement.pdf}).

\subsection{Every aggregator}

The complete table for this section is in the supplementary material (Section F.6 of \texttt{supplement.pdf}).

\subsection{The optimality condition, every cell}

The complete table for this section is in the supplementary material (Section F.7 of \texttt{supplement.pdf}).

\subsection{The whole threshold sweep}

The complete table for this section is in the supplementary material (Section F.8 of \texttt{supplement.pdf}).

\subsection{Compute}

The complete table for this section is in the supplementary material (Section F.9 of \texttt{supplement.pdf}).

\subsection{Greedy against sampled at \texorpdfstring{$k = 1$}{k = 1}}

The complete table for this section is in the supplementary material (Section F.10 of \texttt{supplement.pdf}).

\subsection{Base against instruction-tuned}

The complete table for this section is in the supplementary material (Section F.11 of \texttt{supplement.pdf}).

\subsection{Constrained decoding}

Forcing the output through a JSON schema raises format compliance on the extraction tasks --- though not always to $1.00$, and on the JSON-50 cells it falls, because a 50-field object does not fit the token budget and truncation is scored as a format failure.

The accuracy change should not be read as a bound on how much of the measured error can be blamed on output form, for two reasons. First, the largest deltas we quoted came from Few-NERD cells whose constrained runs predated the prompt fix that enumerates all 66 types, so they were measuring a prompt change rather than the constraint; those cells were regenerated before the numbers reported here. Second, on the cells where format compliance was already $1.00$ unconstrained, forcing the grammar \emph{reduces} accuracy in most cells and significantly so in a substantial minority. The accurate statement is that constrained decoding buys compliance the model was mostly already delivering, and charges accuracy for it. Table 8 gives every cell.

\subsection{Threshold transfer, per cell}

$\theta$ chosen on one half of the evaluation set and applied to the other (Table 9).

\subsection{Threshold stability across sample budgets}

$\theta^*$ re-estimated from truncations of a single 60-sample run, and the deployment test: choose $\theta$ at $k = 10$, apply it at $k = 60$ (Table 10).

\subsection{The shape of the frontier}

Figure 5 shows $F_1$ across vote thresholds for every CoNLL-2003 and Few-NERD cell.

\begin{figure}[h]
\centering
\includegraphics[width=182.2bp]{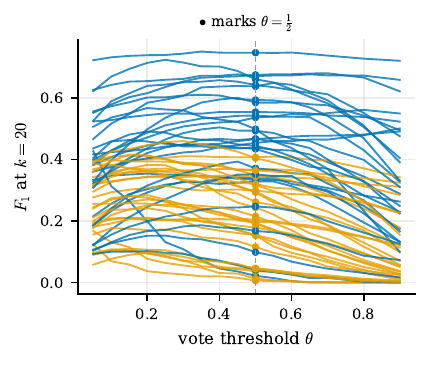}
\caption{$F_1$ across vote thresholds. Blue: CoNLL-2003; orange: Few-NERD. $\bullet$ marks the conventional $\theta = 1/2$. The curve is broad near its maximum for strong models and sharply peaked for weak ones, which is why the cost of the convention varies so much across cells.}
\end{figure}

\section{Choosing a Point on the Frontier}

The threshold family of \S3 is one curve in precision/recall space, and Equation (1) locates its best point for $F_1$. A deployment with a different loss wants a different point on the same curve: an application paying more for a false positive than for a miss should raise $\theta$ above the $F_1$-optimum, and one that cannot afford misses should lower it. The curve is broad near its maximum for strong models (Figure 5), so that choice is cheap to make and cheap to get slightly wrong.

\subsection{What this means for allocating compute}

The mechanism supplies a procedure needing no scaling exponent. Draw a modest number of samples once, measure the precision of the candidates near the prospective cut, and compare it against half the achieved $F_1$: that comparison says which way to move $\theta$, and it is computable from the same samples that produced the output. If the oracle over those samples greatly exceeds the best threshold rule, the information is present but no threshold can reach it, and a whole-sample selector is the right instrument --- consensus selection recovers part of that gap (Appendix H), and constraint scoring does not.

Most importantly, when aggregation does help, $F_1$ understates what changed: a +0.106 median precision movement appears as a +0.020 median $F_1$ movement. A pipeline whose downstream cost is dominated by false positives --- populating a database, filing a claim, raising an alert --- gains more from aggregation than its $F_1$ suggests; one that cannot afford misses gains less. Neither is visible in a single aggregate number.

\section{Selecting Whole Samples}

The pass@$k$ oracle --- which may consult the gold label and select a whole sample --- raises precision and recall together, and exceeds every threshold rule. That gap is not reachable by any choice of $\theta$, because it requires information the frequencies do not contain.

A selector that picks one entire sample is not confined to the frontier. We evaluate two that use only the model's own outputs. Consensus selection, which picks the sample with the highest mean agreement with the others, beats majority voting in 37 of 58 cells (mean +0.023 $F_1$), significantly in 28 after correction against 11 significant losses; it is a form of minimum Bayes risk decoding \citep{bertsch2023mbr}. Constraint scoring, which ranks samples by structural validity alone, does \emph{not} work: mean \mbox{-0.016} $F_1$, with 16 significant losses against 7 significant wins. We report the negative result because structural-validity heuristics are an appealing and frequently proposed remedy, and on this evidence they do not earn their place.

\section{The Measurement Corrections in Full}

Three common practices distort published $k$-curves for these tasks: scoring format failures as reasoning failures, mixing greedy $k = 1$ with sampled $k > 1$ (worth up to 0.110 $F_1$), and pooling label spaces of different sizes. Every fit here stays within one (model, dataset) cell and every $k$ comes from one run at one temperature.

Independently of where the threshold goes, three practices distort published curves for this kind of task. All three appear in work we otherwise follow. We size each; the full tables are in Section F.10 of the supplement.

\textbf{Format failures are not reasoning failures.} A generative extractor can fail two ways: it can emit something that is not a list of typed items at all, or it can emit a perfectly well-formed list containing a label outside the permitted set. Collapsing these into one ``compliance'' number, then scoring non-compliant output as a semantic mistake, makes any decoding change that perturbs surface form look like a change in ability.

Measured apart, they behave differently. Format compliance is saturated for most cells --- median 1.000, with 238 of 285 at or above $0.99$ --- though not uniformly: the weakest is smollm2-360m-it on GoEmotions at 0.380. Schema compliance moves on its own axis, ranging from 0.758 to 1.000 across the CoNLL cells while format compliance stays above 0.380. Constrained decoding is the natural check on this, and we report it with a caveat rather than as support: it raises format compliance, but on tasks where compliance was already saturated it \emph{costs} accuracy (Appendix F.12). Format is not the bottleneck, which is exactly why charging semantic credit against format failures misattributes the loss.

\textbf{Greedy $k = 1$ against sampled $k > 1$ changes two things.} The usual protocol runs $k = 1$ greedily and $k > 1$ at $\tau > 0$, so the first step of the curve mixes the aggregation effect with a temperature change --- and in the direction that flatters the $k = 1$ baseline, since it is drawn from a sharper distribution than everything it is compared against. Evaluating both a greedy and a $\tau = 0.7$ sample at $k = 1$ for every cell, greedy differs from sampled by up to 0.110 $F_1$, and the difference survives a Benjamini--Hochberg correction in 83 of 285 cells. We should be careful about the direction: of those, 71 favour greedy and 12 favour sampling, and the median gap across all cells is only +0.015. So this is a two-sided effect that is small in the typical cell and large in the tail, not a uniform thumb on the scale. What matters is that when it is large it lands on whichever arm happens to be greedy, and in the usual $k = 1$-versus-$k > 1$ comparison that is the baseline. Every $k$ in this paper comes from one generation run at one temperature, so the sweep varies one thing.

\textbf{Pooling label spaces.} CoNLL-2003 has four entity types; Few-NERD has 66. They are different tasks with different error profiles, and a fit that pools them estimates a slope describing neither. Every fit here is within a fixed (model, dataset) cell, and dataset identity is carried through the pipeline to a mechanical check that rejects any table pooling them (Appendix C.2).

\section{Comparing the Rules Directly}

\subsection{Why the condition is about the marginal band, not the threshold}

There is an obvious simpler rule lurking here. If the fraction $f_m$ of samples containing a candidate were the probability that the candidate is correct, then $q(\theta) = \theta$ and Equation (1) would collapse to $\theta^* = F_1^*/2$ --- a threshold you could read straight off your score, with nothing to measure.

Sample frequency is not that probability. A mention the model produces in seventy per cent of samples is usually correct rather less than seventy per cent of the time, and how much less varies by task. Averaged over cells, the candidates at the cut are correct 0.261 less often than their frequency suggests on multi-label classification, and by smaller margins elsewhere (Table 7).

This is worth checking rather than assuming, so we compare the two rules and the convention on identical cells:

\begin{center}
\begin{tabular}{lrr}
\toprule
 & mean abs.\ error & correlation \\
\midrule
$q(\theta^*) = F_1^*/2$ \quad (Eq. (1) rule) & 0.034 & 0.913 \\
$\theta^* = F_1^*/2$ \quad (assumes calibration) & 0.169 & 0.417 \\
$\theta^* = 1/2$ \quad (the convention) & 0.227 & -- \\
\bottomrule
\end{tabular}
\end{center}

The Eq. (1) rule is 5.0~$\times$ more accurate than the calibrated-frequency rule, and widest where the miscalibration is worst. One caveat on how to read that table: the first row predicts a \emph{precision} and the others predict a \emph{threshold}, so the ratio is not a like-for-like accuracy comparison. The like-for-like comparison is downstream $F_1$ under each rule, which is \S5's half-set protocol, and there the theory rule (Equation (1) solved on half the examples, +0.037) and a plain grid search (+0.040) are indistinguishable. What the table does show is that assuming sample frequencies are calibrated is a bad assumption.

The same fact bears on an odd observation: on multi-label the best threshold sits \emph{above} one half in 7 of the 29 scored GoEmotions cells. Part of the explanation is miscalibration --- the models over-produce labels, so the bar has to move up. But only part. Everything here optimises \emph{micro}-averaged $F_1$, and micro, macro and instance-wise averaging have different optima \citep{dembczynski2011exact,ye2012optimizing}. Under instance-wise averaging only 1 of 29 remain above one half (Appendix D.5), so this family is not a clean confirmation of the condition. We report it as a caveat.

\begin{figure}[t]
\centering
\includegraphics[width=198.0bp]{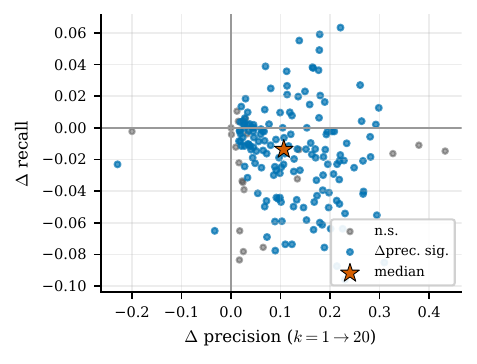}
\caption{Aggregation buys precision, not recall. Each point is one of the 174 NER cells; axes are the change from a single sample ($k = 1$) to majority vote ($k = 20$). Points pile up to the right of the vertical axis (precision up) and hug the horizontal one (recall flat). The star is the median (+0.106 precision, $-0.014$ recall).}
\end{figure}

\section{What Aggregation Buys, in Full}

\emph{From \S6.} Two practical corollaries: a deployment with an asymmetric loss wants a different point on the same curve, and when the model is not fixed, a larger model at $k = 1$ usually beats a smaller one at $k = 20$ (7 of 8 pairs; Appendix F.1, Table 5).

What moving the threshold buys is lopsided in a way a single $F_1$ number hides. Everything a threshold rule emits came from the model: lowering $\theta$ keeps more of what was produced, raising it keeps less, and nothing you do to $\theta$ can add a mention the model never produced. Recall therefore has a ceiling no threshold can lift, while precision improves by dropping candidates that appear rarely. Combining samples buys precision, and how much depends on how much of the error is low-frequency junk.

Table 11 reports precision, recall and $F_1$ at $k = 1$ and $k = 20$ under majority voting, with paired example-bootstrap intervals and Benjamini--Hochberg correction across the 174 cells. Precision rises in 170 of 174 cells (median +0.106, up to 0.432), significantly in 150 after correction, against only 2 that move significantly the other way. Recall is flat or mildly negative (median $-0.014$), significantly negative in 49 cells and significantly positive in 4.

The recall movement is thus much weaker than the precision movement, and we do not describe the effect as a trade: it is a precision gain that is sometimes, not always, paid for in recall. $F_1$ moves by a median of +0.020, positive in 132 of 174 cells --- so $F_1$ does register the effect, but it compresses a +0.106 precision movement into a +0.020 one, which is what makes aggregation look inert when only $F_1$ is reported. Which of the two a deployment is buying matters whenever the cost of a false positive differs from the cost of a miss.

Entity union, the $\theta \to 0$ end of the family, behaves as the monotonicity argument requires: recall up and precision down in every cell. We report it as a sanity check on the frontier rather than as a finding.

\subsection{Where the headroom is}

The pass@$k$ oracle --- which may consult the gold label and pick a whole sample --- raises precision and recall together and exceeds every threshold rule. That gap is not reachable by any $\theta$, because it needs information the frequencies do not contain. Selectors that pick one entire sample are not confined to the frontier: consensus selection beats majority voting in 37 of 58 cells, while ranking samples by structural validity alone does not work at all. Both are reported in Appendix H.

\section{Sensitivity of the Fit}

\textbf{How sensitive is the fit to these choices?} Enough that we would rather state it than be found out. Restricting to better cells steepens the slope monotonically (1.148 on the full set; it rises above 1.5 if we keep only cells scoring above 0.4), and dropping the WikiANN family moves it below one. Combined with the band-width sensitivity of Appendix D.9, the slope ranges roughly 0.9--1.7 across defensible choices. This is the main reason we do not treat the slope as evidence for anything, and report the plug-in comparison of \S4 instead, which is a held-out prediction rather than a fitted line.

\section{Limitations in Full}

\textbf{A bigger model is usually the better buy.} The obvious alternative to spending compute on samples is spending it on a larger model. Counting FLOPs from measured token lengths and comparing each model at $k = 20$ against the next size up at $k = 1$, the larger model at one sample is both better and cheaper in 7 of 8 pairs: twenty samples cost a median 1.4~$\times$ the FLOPs of a single sample from the next size up and usually buy less (Appendix F.1). This bounds everything else here. If a bigger model is available and you can serve it, that is usually the right purchase. The threshold result matters in the common case where the model is fixed --- by cost, latency, licensing or privacy --- and the only remaining choice is what to do with samples you are already drawing.

\textbf{What the derivation is, and what it is not.} Equation (1) is a deterministic identity over realised confusion counts. It makes no probabilistic assumption --- and therefore no probabilistic \emph{claim}. It would be a category error to present ``it does not assume independence'' as an advantage over the binomial analysis of voting: Condorcet's theorem predicts an out-of-sample accuracy and can be wrong, whereas a first-order condition on an observed curve cannot be. What the condition does require is that the band around the cut be estimated well enough to locate the optimum, and Appendix D.8 is candid about how much of the apparent agreement that buys us.

Our claim that the threshold has no scalar analogue is also narrower than it first appeared. It holds for \emph{binary} majority voting under 0--1 loss, where one half is the definition rather than a setting. Plurality voting over more than two alternatives has no one half either, and selective prediction gives scalar voting a genuine threshold in the form of a risk--coverage knob.

\textbf{Open-weight models.} We evaluate open-weight models so that base and instruction-tuned checkpoints of the same model can be compared; the rules need only samples and apply to hosted models unchanged.

\textbf{Scope.} Frequencies are multiples of $1/k$ and pile up at $f = 1$, so $\theta^*$ is identified only up to the gap between adjacent achievable values. Everything here is micro-averaged $F_1$ with one global threshold; instance-wise and macro averaging have different optima, which matters for multi-label (Appendix D.5). We study models from 360M to 32B parameters (29 checkpoints up to 14B in the main grid, plus the held-out Qwen3-8B and Qwen3-32B; Appendix Q.10 adds checkpoints up to 72B and two hosted models), and the closed form is specific to the more-than-half rule --- verifier-based selection \citep{cobbe2021gsm8k,lightman2024verify} and tree search \citep{yao2023tree} are not subject to it and can exceed our curves, with the pass@$k$ column of Section F.6 of the supplement bounding by how much.

\textbf{Metrics and tasks.} NER is scored at the mention level over (text, type) multisets rather than token spans, because generative models do not emit offsets; this is standard for generative NER but is not CoNLL span scoring. CoNLL-2003 test labels carry known annotation errors \citep{wang2019crossweigh}, which bound achievable $F_1$ but affect every $k$ equally. The synthetic JSON task is deliberately easy and anchors the saturated end of the range.

\section{The Calibration Gap Controlled for Accuracy}

Expected calibration error is not invariant to accuracy, so a model that is simply worse at the task can look worse calibrated for reasons unrelated to how its vote share behaves. Controlling for accuracy does not shrink the tuned/base gap. Regressing ECE on the tuned/base indicator with dataset fixed effects gives a coefficient of +0.101; adding $F_1$ at $\theta = 1/2$ as a covariate moves it to +0.102 (s.e.\ 0.007) --- slightly larger, not smaller. Pairing each tuned cell with the base cell closest in $F_1$ on the same dataset gives a mean gap of +0.110 over 47 pairs, with the tuned model worse in 46 of them.

\section{The Temperature Sweep}

14 matched base/instruct checkpoint pairs, six datasets, five sampling temperatures. Each entry averages over the cells in that arm. Calibration error falls monotonically as the sampling distribution is widened, in both arms, and the optimal threshold falls with it --- which is the same movement instruction tuning produces, by the same route (Tables 12 and 13).

\subsection{Modern (2025) models}

Two 2025 instruction-tuned checkpoints on three datasets at $k = 20$, added to probe past the grid's 14B / 2024 ceiling. They are the sharpest models of the original study, and their optimal thresholds are correspondingly high --- the sharpness mechanism of \S4 taken to its limit --- with the $F_1$ curve flat enough near the top that the gain over $\theta = 1/2$ is at most +0.030 $F_1$ on every cell (Table 14). Generated with Qwen3's thinking mode disabled so the extraction fits the token budget.

\subsection{Sweep-point accounting, colder base runs and added pairs}

\emph{From \S4.} Beyond the matchable range, sharpness is a floor on what tuning does rather than a full substitute for it. It does not weaken the practical consequence, because the rules of \S5 read the samples directly and do not need to know whether sharpness came from temperature or tuning.

\textbf{Accounting (submitted range, base $\tau \in [0.3, 1.3]$).} The sweep has 285 tuned points (14 pairs, 57 checkpoint--dataset cells, five temperatures); the unit of the matched comparison is one such point, not a cell of the main grid. 147 points have a base temperature of equal sharpness (mean frequency within 0.05) and enter the comparison; they span 54 of the 57 cells and all 14 pairs. 114 points have none: in 100 the tuned sampler is sharper than its base checkpoint at every temperature in $[0.3, 1.3]$, in 8 (OLMo-2-Instruct, which emits few candidates) it is less sharp at every temperature, and 6 fall between two base temperatures; they come from all four task families. The other 24 are excluded before matching: 14 below the $F_1$ floor, 7 without a base arm of comparable candidate count, and 3 with too few candidates to score (Appendix B.7). Matching favours tuned points sampled hot (48 of 57 matched at $\tau = 1.3$, 6 of 57 at $\tau = 0.3$), but the selection does not produce the null: on the same 147 points, tuned minus base at the same nominal temperature is +0.060 [+0.037, +0.082].

\textbf{Robustness on the submitted range.} Checkpoint-clustered estimates of the matched gap under other designs (submitted range, base $\tau \geq 0.3$). Three checks did not span zero there; the first extension below repeats them.

\begin{center}
\resizebox{\linewidth}{!}{\small
\begin{tabular}{lcc}
\toprule
Design & $n$ & Matched gap [95\% CI] \\
\midrule
Cell mean, one point per cell & 54 & +0.006 [$-0.007$, +0.022] \\
Closest-sharpness point per cell & 54 & +0.001 [$-0.012$, +0.018] \\
Tuned $\tau$ nearest 0.7, one per cell & 54 & +0.003 [$-0.012$, +0.020] \\
One-to-one, no base point reused & 115 & +0.003 [$-0.006$, +0.012] \\
Tuned $\tau = 0.5$ / 0.7 / 1.0 / 1.3 & 18 / 29 / 46 / 48 & +0.018 / +0.004 / $-0.007$ / +0.004 (all span 0) \\
NER / relation / multi-label / keyphrase & 107 / 16 / 11 / 13 & +0.003 / +0.012 / +0.011 / $-0.004$ (all span 0) \\
Tolerance 0.025 & 104 & +0.001 [$-0.013$, +0.018] \\
Mass at $f = 1$ as the sharpness proxy & 149 & +0.011 [$-0.008$, +0.039] \\
No floor or candidate filter & 174 & +0.013 [$-0.007$, +0.045] \\
Leave-one-pair-out & -- & +0.001 to +0.010, no interval excludes 0 \\
\emph{Did not span zero:} tuned $\tau = 0.3$ points & 6 (4 pairs) & +0.057 [+0.017, +0.100] \\
\emph{Did not span zero:} tolerance 0.10 & 180 & +0.016 [+0.000, +0.040] \\
\emph{Did not span zero:} slope on tuned $\tau$ & -- & $-0.022$ [$-0.039$, $-0.002$] \\
\bottomrule
\end{tabular}}
\end{center}

Regressions on all 545 points above the floor, with checkpoint$\times$dataset fixed effects: same-$\tau$ fixed effects without a sharpness control give a tuned coefficient of +0.094 [+0.064, +0.124]; a cubic in mean frequency gives +0.021 [$-0.004$, +0.057] on all points and +0.009 [$-0.006$, +0.032] on the overlap region.

\textbf{First extension: base $\tau \in \{0.1, 0.2\}$ added.} The new base runs use the same example ids, and their repeated $\tau = 0.7$ run reproduces the original base runs ($|\Delta$ mean $f| \leq 0.009$, $|\Delta\mathrm{ECE}| \leq 0.003$ over 57 cells). Of the 114 unmatched points, 69 become matchable, plus 1 point the candidate-count filter had dropped; all 147 original matches stay matched. In total 217 points are matched (55 of 57 cells, all 14 pairs) and 48 remain unmatched. The matched gap is +0.0007 [$-0.0143$, +0.0183], tuned worse in 5 of 14 pairs (sign-flip $p = 0.94$); on the same 217 points at equal nominal $\tau$ it is +0.074 [+0.048, +0.100], tuned worse in 13 of 14 pairs. The 70 newly matched points alone give $-0.010$ [$-0.041$, +0.038] after matching against +0.135 [+0.099, +0.174] at equal $\tau$. Of the 48 still unmatched, 14 are sharper than the base even at $\tau = 0.1$, 24 fall between two base temperatures (median miss 0.051, just over the 0.05 tolerance), and 10 are OLMo-2 points less sharp than the base at every temperature. Leave-one-pair-out estimates range from $-0.006$ to +0.004, none with an interval excluding zero, and the base $\theta^*$ keeps rising as $\tau$ falls (0.469 at $\tau = 0.1$ to 0.131 at $\tau = 1.3$). Checks that differed from zero on the submitted range are within noise on the first extension:

\begin{center}
\small
\begin{tabular}{lcc}
\toprule
Check & submitted (base $\tau \geq 0.3$) & first extension (base $\tau \geq 0.1$) \\
\midrule
Tuned $\tau = 0.3$ points & +0.057 [+0.017, +0.100] ($n = 6$) & $-0.003$ [$-0.032$, +0.024] ($n = 30$) \\
Matching tolerance 0.10 & +0.016 [+0.000, +0.040] & +0.006 [$-0.013$, +0.033] \\
Slope on tuned $\tau$ & $-0.022$ [$-0.039$, $-0.002$] & +0.005 [$-0.017$, +0.025] \\
\bottomrule
\end{tabular}
\end{center}

\textbf{Final run.} The colder base runs were added after review, with the matching rule (mean candidate frequency within 0.05) and the code unchanged; the matched gap is +0.007 on the submitted range, +0.001 after the first extension and +0.001 in the final run. With nine base temperatures from 0.1 to 1.3 for the 14 pairs, and base runs down to $\tau = 0.05$ for the three added pairs, 235 of the 265 scorable tuned points of the 14 pairs are matched and 30 remain unmatched: 14 are sharper than the base even at $\tau = 0.1$, 6 fall between two base temperatures, and 10 are OLMo-2 points less sharp than the base at every temperature. On the 235 points the gap is +0.077 [+0.050, +0.103] at equal nominal $\tau$ and +0.0007 [$-0.0144$, +0.0181] once matched. With Gemma-4-31B's base down to $\tau = 0.05$, 312 of 355 tuned points (88\%) are matched across all 17 pairs; the gap is +0.098 [+0.068, +0.129] at equal $\tau$ and +0.001 [$-0.012$, +0.016] once matched. Gemma-4-31B's 18 matches then use the coldest base temperature (0.05); 12 of its 30 tuned points are sharper than its base can be made. In 15 of its 18 matches the tuned point is still slightly sharper than its base (mean $f$ +0.023 on average, range $-0.030$ to +0.048, within the tolerance), which biases its matched gap toward a positive value. Without Gemma-4-31B (16 pairs, 294 matched points) the matched gap is +0.0007 [$-0.0131$, +0.0163], tuned worse in 6 of 16 pairs, against +0.090 [+0.061, +0.118] at equal $\tau$.

\emph{Gemma-4-31B with base runs down to $\tau = 0.01$ (final).} The new base runs use the original example ids and 20 samples per input; their repeated $\tau = 0.7$ run reproduces the original base runs ($|\Delta$ mean $f| \leq 0.004$, $|\Delta\mathrm{ECE}| \leq 0.014$). 26 of Gemma-4-31B's 30 tuned points are matched and 4 are not (3 fall between base temperatures, 1 is sharper than the base at every temperature). The matched gap is +0.000 [$-0.026$, +0.034] (bootstrap over the 6 datasets; plain mean $-0.0009$), against +0.258 [+0.161, +0.359] on the same points at equal $\tau$. 19 of the 26 matches use a base at $\tau \leq 0.03$ (13 at $\tau = 0.01$), the other 7 at 0.05, so most of these matches compare the tuned model with a near-greedy base: at $\tau \leq 0.03$, on 5 of the 6 datasets 84--97\% of inputs give 20 samples identical to the greedy output (keyphrase about 20\%). The base is not fully degenerate there: 49--96\% of candidates sit at $f = 1$ and at most 7\% at $f \leq 0.05$, with 10--20 distinct frequency values; the ECE estimator drops at most 7\% of candidates, and $F_1^*$ holds steady. The tuned point is sharper than its matched base in 16 of 26, but on average they are balanced (mean $f$ difference +0.004 [$-0.000$, +0.009]); GoEmotions still shows a residual of +0.06 to +0.09 on its 4 matched points. Pooled over all 17 pairs, 320 points are matched and 35 are not; the gap is +0.099 [+0.068, +0.131] at equal $\tau$ and +0.001 [$-0.012$, +0.015] once matched, tuned worse in 6 of 17 pairs ($p = 0.94$), with the nominal gap unchanged at +0.134. These are the last rows of the table below and the 17-pair row of Table 1; the balance table that follows uses the 312 points of the previous stage.

\emph{Balance.} Matching equalizes sharpness: tuned $-$ base differences on the matched points against the same points at equal $\tau$ (pair-clustered bootstrap, 4,000 replicates).

\begin{center}
\resizebox{\linewidth}{!}{\footnotesize
\begin{tabular}{lcccc}
\toprule
Statistic & 17 pairs (312): matched & 17 pairs: equal $\tau$ & 14 pairs (235): matched & 14 pairs: equal $\tau$ \\
\midrule
Mean $f$ & +0.002 [$-0.002$, +0.006] & +0.187 [+0.116, +0.263] & +0.001 [$-0.002$, +0.005] & +0.138 [+0.079, +0.201] \\
Mass at $f = 1$ & +0.007 [+0.000, +0.014] & +0.171 [+0.093, +0.264] & +0.004 [$-0.002$, +0.010] & +0.108 [+0.056, +0.168] \\
$\theta^*$ & $-0.019$ [$-0.082$, +0.038] & +0.068 [$-0.002$, +0.136] & $-0.026$ [$-0.098$, +0.042] & +0.050 [$-0.026$, +0.128] \\
\bottomrule
\end{tabular}}
\end{center}

A small leftover in mass at $f = 1$ remains on the 312 points (its interval just excludes zero). Matching removes any $\theta^*$ difference, but at equal $\tau$ the $\theta^*$ gap does not reliably exclude zero, so the threshold evidence is suggestive rather than conclusive.

\emph{Discrimination.} On the 320 matched points of the final stage (17 checkpoint pairs), the AUROC of $f$ for candidate correctness differs by $-0.0100$ [$-0.0329$, +0.0101] between tuned and matched base points (tuned higher in 7 of 17 pairs), against $-0.0659$ [$-0.0984$, $-0.0367$] at equal temperature (tuned higher in 2 of 17; pair-clustered bootstrap, 4,000 replicates). Without Gemma-4-31B the matched difference is $-0.0106$ [$-0.0338$, +0.0112]. Matched samplers are therefore equally discriminative as well as equally calibrated, so the matched ECE null is not an artefact of equal sharpness alone. On the same pairs the matched gaps in mean $f$ (+0.0009 [$-0.0023$, +0.0039]) and ECE (+0.0006 [$-0.0121$, +0.0153]) reproduce the balance and the headline result.

\emph{Bookkeeping.} The 265 scorable points of the 14 pairs are the 285 tuned points minus 14 below the $F_1$ floor, 3 still dropped by the candidate-count filter and 3 with too few candidates; the submitted 261 is 4 lower because colder base arms emit fewer candidates, so 4 of the 7 points that failed the candidate-count filter now pass (1 matched, 3 unmatchable). Two of them (OLMo-2-13B CoNLL at $\tau = 0.5$, OLMo-2-7B Few-NERD at $\tau = 0.7$) are less sharp than the base at every temperature, which is why the OLMo-2 count rises from 8 to 10. In Table 1, 126 and 133 are the base and tuned cell counts among the 259 scored main-grid cells at $\tau = 0.7$: the 124 pairs, plus 2 OLMo-2-13B WikiANN base cells without a tuned partner and 9 Phi-3.5-mini tuned cells without a base; the 0.041 and 0.163 are plain means over these cells.

\textbf{Added pairs.} Two newer pairs, Gemma-4-31B and Qwen3-8B, and Qwen2.5-72B (a 2024 model; both arms in fp8), on the same six datasets and temperatures. Their nominal gap is positive in 18 of 18 cells. Tuned ECE falls with $\tau$ in all three; $\theta^*$ falls with $\tau$ in both arms of Qwen2.5-72B on 6 of 6 datasets and in the Qwen3-8B base on 6 of 6 (tuned 4 of 6). Gemma-4-31B-it is extremely sharp: its mean $f$ only drops from 0.95 at $\tau = 0.3$ to 0.83 at $\tau = 1.3$, and at $\tau = 1.3$, 65\% of CoNLL inputs still give 20 identical samples; its median gap to its base at $\tau = 0.3$ is +0.35 in mean $f$ (Qwen pairs: +0.17 and +0.18). All gaps below are tuned $-$ base ECE; \dag\ marks intervals from a bootstrap over the pair's datasets.

\begin{center}
\setlength{\tabcolsep}{2pt}
\resizebox{\linewidth}{!}{\scriptsize
\begin{tabular}{lccccc}
\toprule
Pair / set & Matched & Unmatched & Nominal gap, $\tau = 0.7$ & Same points, equal $\tau$ & Matched gap [95\% CI] \\
\midrule
14 pairs, base $\tau \in [0.3, 1.3]$ (submitted) & 147 & 114 & +0.104 & +0.060 [+0.037, +0.082] & +0.007 [$-0.006$, +0.022] \\
\multicolumn{6}{l}{\emph{First run: base $\tau$ down to 0.1 for the 14 pairs, down to 0.3 for the added pairs}} \\
14 pairs, base $\tau \in [0.1, 1.3]$ & 217 & 48 & +0.104 & +0.074 [+0.048, +0.100] & +0.0007 [$-0.0143$, +0.0183] \\
Gemma-4-31B & 0 & 30 & +0.274 [+0.167, +0.383]\dag & -- & needs colder base runs \\
Qwen3-8B & 6 & 21 (+3 by count) & +0.212 [+0.172, +0.255]\dag & +0.167 [+0.117, +0.217]\dag & +0.005 [$-0.030$, +0.032]\dag \\
Qwen2.5-72B (fp8) & 11 & 19 & +0.198 [+0.140, +0.261]\dag & +0.155 [+0.115, +0.212]\dag & +0.009 [$-0.017$, +0.032]\dag \\
3 added pairs pooled & 17 & 70 & +0.228 [+0.183, +0.275]\dag & +0.161 [+0.126, +0.198]\dag & +0.007 [$-0.014$, +0.026]\dag \\
All 17 pairs (extended range) & 234 & 118 & +0.134 & +0.084 [+0.058, +0.111] & +0.002 [$-0.012$, +0.018] \\
\multicolumn{6}{l}{\emph{Final run: nine base temperatures from 0.1 for the 14 pairs, down to 0.05 for the added pairs (0.01 for Gemma-4-31B where marked)}} \\
14 pairs, base $\tau \in [0.1, 1.3]$ & 235 & 30 & +0.104 & +0.077 [+0.050, +0.103] & +0.0007 [$-0.0144$, +0.0181] \\
Gemma-4-31B, base $\tau \geq 0.05$ & 18 & 12 & +0.274\dag & +0.274\dag & +0.004 [$-0.029$, +0.047]\dag \\
Gemma-4-31B, base $\tau \geq 0.01$ & 26 & 4 & +0.274\dag & +0.258 [+0.161, +0.359]\dag & +0.000 [$-0.026$, +0.034]\dag \\
Qwen3-8B & 30 & 0 & +0.212\dag & +0.187\dag & $-0.011$ [$-0.046$, +0.016]\dag \\
Qwen2.5-72B (fp8) & 29 & 1 & +0.198\dag & +0.176\dag & +0.013 [$-0.011$, +0.038]\dag \\
All 17 pairs, Gemma-4 base $\tau \geq 0.05$ & 312 & 43 & +0.134 & +0.098 [+0.068, +0.129] & +0.001 [$-0.012$, +0.016] \\
All 17 pairs, Gemma-4 base $\tau \geq 0.01$ & 320 & 35 & +0.134 & +0.099 [+0.068, +0.131] & +0.001 [$-0.012$, +0.015] \\
\bottomrule
\end{tabular}}
\end{center}

\textbf{fp8 control.} Qwen2.5-14B-Instruct on CoNLL at $\tau = 0.7$, bf16 against fp8: mean $f$ changes by $-0.0006$, median $f$ by 0 (1.0 in both), mass at $f = 1$ by $-0.014$, ECE by +0.002, $F_1^*$ by $-0.009$, and $\theta^*$ moves from 0.375 to 0.475 along a flat $F_1$ curve; every paired example-bootstrap interval spans zero (for scale, the bf16 cell's own bootstrap s.d.\ is 0.013 for ECE and 0.107 for $\theta^*$), and using the other run's $\theta^*$ costs 0.004--0.006 $F_1$. The colder base runs ($\tau$ 0.05--0.25) for the three added base models are the final-run rows above and of Table 1.

\section{The Recalibration Ladder}

We first asked whether recalibration beats a grid search when labels are scarce, on the theory that a monotone isotonic fit generalises better than the argmax of a noisy $F_1$ curve. It does not: at a ten-example budget the grid search gains +0.018 $F_1$ against recalibration's \mbox{-0.014}, and grid search stays ahead at every budget up to 200 (where it is +0.039). At small samples the isotonic fit and its fixed-point solver are themselves noisy. Recalibration is an explanation of what the sweep finds, not a cheaper substitute for it.

\textbf{The zero-label predictor is worth ten to twenty-five labels, and used as a prior it beats a grid search outright.} The right comparison is not recalibration but our zero-label predictor (Appendix Q.2), which spends no labels at all. On a common held-out split --- the same test half scores every estimator, gain measured against $\theta = 1/2$, 20 random dev/test draws per cell --- the zero-label predictor gains +0.031 $F_1$ regardless of budget, while a grid search must climb: at a ten-label budget the grid gains only +0.018, so the predictor beats it by +0.013 ($95\%$ bootstrap CI $[+0.011, +0.016]$, excluding zero), and the two draw even at about twenty-five labels (+0.003). These numbers use the original analysis's random split, with cell-level intervals (unrounded: +0.0135 [+0.0109, +0.0160], grid +0.0179). On the CRC32-seeded split of Table 2 and Appendix Q.4, which we treat as primary, the ten-label grid gains +0.019 and the predictor's lead is +0.0125 (checkpoint-clustered interval [+0.0091, +0.0156]). A practitioner with fewer than roughly two dozen labelled sentences is better off ignoring them and reading the threshold off the unlabelled sampling distribution.

Better still, the labels need not be discarded once they arrive. Treating the predictor as a prior mean and the grid estimate as data, the shrinkage rule $\hat\theta = w\theta_{grid} + (1-w)\theta_{pred}$ with $w = b/(b+\kappa)$ --- where for each cell $\kappa$ is set to the value ($\kappa = 25$ for every cell here) that is best on all other cells, a genuine leave-one-cell-out choice, and the result is insensitive to it across $\kappa \in [10, 100]$ --- beats the grid search at the budgets where labels are scarcest and ties it once they are not. It gains +0.015 $F_1$ over grid at ten labels (CI $[+0.013, +0.017]$), stays significantly ahead through fifty labels (+0.006 at twenty-five), and converges to the grid at a hundred or more, where the prior washes out and the difference is indistinguishable from zero in either direction. It is thus never appreciably worse than the baseline a practitioner would otherwise use, and materially better when labels are few. The splits of this analysis were seeded with Python's per-process randomised \texttt{hash()}, so they cannot be reproduced exactly; with the seeding fixed for reproducibility, on the splits of Table 2, the shrinkage rule's gain over the ten-label grid is +0.0144 [+0.0115, +0.0169] (checkpoint-clustered), unchanged within its interval. The effect is small in absolute $F_1$, as it must be when many cells have a strong extractor and little to gain, and concentrates on the weaker cells where tuning matters. This turns the negative result above into a usable one: the label-free prediction is not merely a fallback for the no-label case but makes label-based tuning itself more sample-efficient.

\textbf{The predictor transfers to task families it has never seen.} The concern with any fitted predictor is that it has learned the particular families in our grid. We test this directly by refitting it leave-one-family-out: to predict $\theta$ for a keyphrase cell the linear map is trained only on the NER, relation and multilabel cells, and likewise for each of the 4 families, so the predictor is always evaluated on a task type absent from its training set. The result barely moves. Overall the zero-label predictor still beats a ten-label grid ($+0.012$, CI $[+0.009, +0.015]$) and the shrinkage rule still dominates it ($+0.015$, CI $[+0.013, +0.017]$), and the shrinkage win holds separately in every one of the 4 held-out families, each with a bootstrap CI excluding zero (from $+0.003 F_1$ on keyphrases to $+0.017$ on multilabel). The mapping from unlabeled sampling sharpness to the right threshold is therefore a property of the sampling distribution, not of the task: it is learned on entity recognition and relation extraction and applies, untouched, to multilabel classification and keyphrase extraction.

\textbf{Is a single threshold enough, or should it adapt per example?} A reader might expect that choosing $\theta$ per example from that example's own vote distribution would beat one global cut. It does not, and the ceiling is informative: even a greedy per-example oracle --- which, for each of the 246 evaluated cells' examples, is handed the gold labels and picks the grid threshold that maximises that example's own $F_1$ --- scores 0.021 $F_1$ below the single best global $\theta$, and the global cut wins on 63\% of cells. Locally optimal thresholds do not compose under micro-pooling: a cut that is right for one example's counts moves the pooled precision/recall balance the wrong way for the rest. This oracle maximizes each example's own $F_1$, not pooled $F_1$, so it bounds per-example thresholds only; a per-cell rule such as $\tself$ is not covered. The object worth selecting is a single global $\theta$, which is exactly what the rest of the paper does.

\emph{From \S4.} Recalibrating frequencies with isotonic regression on a development half and then applying the textbook plug-in rule closes essentially all of the gap to a held-out grid search (Appendix P), which confirms that miscalibration is what breaks the plug-in rule.

\textbf{Does fixing the calibration fix the rule?} This is the test that makes the diagnosis worth making. We fit isotonic regression \citep{zadrozny2002transforming} of correctness on frequency using the dev half of the examples, apply the textbook plug-in rule to the recalibrated score --- emit iff $r(f) > F_1/2$, solved as a fixed point --- and score it on the held-out half, against the same rule applied to the raw frequency, our marginal-band rule, and a per-cell grid search:

\begin{center}
\begin{tabular}{lr}
\toprule
rule (all held out, 259 cells) & gain over $\theta = 1/2$ \\
\midrule
plug-in on the raw frequency, $\theta = F_1^*/2$ & +0.028 \\
marginal band, Equation (1) & +0.041 \\
plug-in on the recalibrated score & +0.044 \\
per-cell grid search & +0.044 \\
\bottomrule
\end{tabular}
\end{center}

Recalibrating the score closes essentially all of the gap between the raw plug-in rule and a grid search: the two become statistically indistinguishable (the mean difference is a fraction of an $F_1$ point and reverses sign across cells). We read that as convergence, not as one rule beating the other, and a practitioner with labels should still simply sweep. What it does show is why the plug-in rule fails and the sweep is necessary --- the score being thresholded is not a calibrated probability --- which is the question the condition was meant to answer. This is a diagnosis, not a better estimator, and we do not claim otherwise.

\section{Robustness and Extensions}

Unless stated otherwise, intervals in this appendix are 95\% bootstraps clustered by checkpoint, which we treat as the primary intervals; cell-level intervals, used elsewhere in the paper, are narrower because the cells of one checkpoint are not independent.

\subsection{Proof of Proposition 1, and what one cell identifies}

\emph{Setting.} Let a cell's observed frequencies be $v_1 > \cdots > v_m$ on the grid $\{1/k, \ldots, 1\}$, and let block $j$ hold the $N_j$ candidates with frequency $v_j$, a share $q_j$ of them correct. The rule $f > \theta$ can only produce the sets $A_j = \{f \geq v_j\}$; the paper places $\theta$ midway between adjacent values. Write $P_j = \sum_{i \leq j} N_i$, $S_j = \sum_{i \leq j} v_i N_i$ and $\mathrm{TP}_j = \sum_{i \leq j} q_i N_i$; $G$ counts all gold items, including those never sampled, and $F_j = 2\mathrm{TP}_j/(P_j + G)$.

\emph{Lemma (Equation }(1)\emph{, exact for blocks).} $F_{j+1}$ is the mediant of $F_j$ and $2q_{j+1}$, so $F_{j+1} > F_j$ if and only if $q_{j+1} > F_j/2$. At the optimum, $q_{j^*+1} \leq F^*/2 < q_{j^*}$. No approximation is needed.

\emph{Proof of Proposition 1.} With $q_j = c\,v_j$, $\mathrm{TP}_j = c\,S_j$, so $F_j = 2c\,S_j/(P_j + G)$ and the best cut does not depend on $c$. By the Lemma, block $j{+}1$ is added if and only if $v_{j+1} > h_j := S_j/(P_j{+}G)$. Since $h_{j+1}$ is the mediant of $h_j$ and $v_{j+1}$, it lies between them: once $v_{j+1} \leq h_j$, also $h_{j+1} \geq v_{j+1} > v_{j+2}$, so the inequality keeps failing and $F_j$ has a single peak. The optimal cut $j^*$ is the unique index with $v_{j^*+1} \leq S_{j^*}/(P_{j^*} + G) < v_{j^*}$, so $\theta^*$ and the fixed point of Equation (2) lie between the same two adjacent achievable values. Rearranging the two inequalities, cut $j$ is optimal if and only if $G \in (S_{j-1}/v_j - P_{j-1},\ S_j/v_{j+1} - P_j]$; these intervals move to deeper cuts as $G$ grows, so $\theta^*$ does not increase with $G$. $\square$

\emph{Corollaries.} Let $\rho = \sum_m f_m/G$, the mean sampled-set size over the gold-set size. (1) $\tself$ maximizes $S_j/(P_j + \sum_m f_m)$: it is the Proposition's optimum with $G$ replaced by $\sum_m f_m$. It is exact if and only if $G$ lies in the interval of its own cut, which contains $G = \sum_m f_m$; for a continuous frequency density it is exact if and only if $\rho = 1$, and $\operatorname{sign}(\theta^* - \tself) = \operatorname{sign} \log \rho$. (2) $\tself$ keeps every candidate with $f > 1/2$, so $\tself \leq 1/2$. Under the assumption, reading $\theta^*$ as the fixed point with $S^*$ and $P^*$ at the optimum, $\theta^* > 1/2$ requires $G \leq 2S^* - P^* \leq S^* \leq \sum_m f_m$, i.e.\ over-production. (3) Without the assumption, let $\kappa = (\mathrm{TP}^*/S^*)/(q_{j^*+1}/v_{j^*+1})$, the ratio of the kept set's precision scale to the margin's. The Lemma gives exactly $v_{j^*+1} \leq \kappa S^*/(P^* + G)$, so $\theta^* > 1/2$ requires $G \leq 2\kappa S^* - P^*$. With a continuous density, $\theta^* - \tself \approx \theta\, \frac{G}{P+G} \log \rho$, and the resulting $F_1$ regret is second order, $\approx \frac{c\, n(\theta)}{P+G}\, \Delta\theta^2$, with $n(\theta)$ the density of candidates at the cut.

\emph{Validation.} Intercept: an affine fit of precision on frequency per cell (median, and the share of cells with $|a| \leq 0.05$). The last column is the share of variance in $\tself$'s regret explained by $|\log \rho|$.

\begin{center}
\setlength{\tabcolsep}{2pt}
\resizebox{\linewidth}{!}{\tiny
\begin{tabular}{lccccc}
\toprule
Pool (cells) & Intercept: median; $|a| \leq 0.05$ & $\rho$: median [IQR] & Spearman($\theta^*, \rho$) & $P(\theta^* > \frac{1}{2})$: $\rho > 1$ vs $\rho \leq 1$ & $R^2$ of regret on $|\log \rho|$ \\
\midrule
Grid (246) & +0.018; 0.77 & 0.955 [0.81, 1.13] & 0.64 & 0.44 vs 0.07 & 0.42 \\
Held-out models (117: 108 newer-family cells + Qwen2.5-72B) & +0.071; 0.39 & 0.973 [0.92, 1.06] & 0.56 & 0.72 vs 0.33 & 0.39 \\
BC5CDR, OA-Mine, CUAD, PII (55) & $-0.001$; 0.84 & 1.035 [0.87, 1.61] & 0.73 & 0.61 vs 0.07 & 0.72 \\
Industrial case study (15) & $-0.003$; 1.00 (slope 0.98) & 1.009 [1.00, 1.01] & 0.62 & 0.64 vs 0 & 0.29 (regret only 0.0008) \\
\bottomrule
\end{tabular}}
\end{center}

The share of $\tself$'s regret due to $\rho \neq 1$ is 33\% on the grid, 17\% on newer models, 53\% on the four real tasks and about 0\% on the case study. \emph{Why $\sum_m f_m \approx G$} (\S5): the frequency mass over-counts the gold items that are sampled, while about a third of gold is never sampled. \emph{Where the assumption fails.} Among cells with $\theta^* > 1/2$, the over-production condition $G \leq S^*$ holds in only 8 of 54 grid, 12 of 57 newer-model and 4 of 19 real-task cells, and proportional precision with the true $G$ moves the threshold above one half in only 9, 15 and 6 of them. Precision at the margin is lower than proportional in all 130 such cells ($\kappa > 1$; median 2.25, against 1.00 elsewhere), and their mean threshold goes from 0.43 ($\tself$) to 0.47 (true $G$) to 0.74 ($\theta^*$). Proportional precision thus holds on average but not at the margin of these cells: what places their optimum above one half is mainly a drop in precision just below the cut, not over-production.

\textbf{The samples alone: an Observation.}

\textbf{Observation 1} (Non-identifiability)\textbf{.} \emph{Within one cell, the unlabeled samples do not identify $\theta^*$: their distribution is fixed by the model and is the same under every assignment of gold sets, while $\theta^*$ depends on how often each candidate is correct and on how many gold items no sample produced. The only threshold the samples alone determine is Equation 1 solved with frequencies taken as probabilities ($q = f$, gold count $\hat G = \sum_m f_m$), which we call $\tself$: the cut of \citet{zhao2013fano} and \citet{lipton2014optimal} on the model's own frequencies, so $\tself \leq 1/2$.}

To exceed $\tself$ on sharp samplers, a label-free rule must borrow calibration from other cells; \S4 shows empirically that sharpness carries it (the learned predictor, Appendix Q.2); $\trho$ uses gold counts instead. On our grid $\tself$ matches the predictor (Table 2). Its cap at one half is where it falls short, on sharp samplers: it is below majority on 2 of the 6 Qwen3 cells (none significantly), the predictor on none. Latent-class models fitted by EM on one cell's votes, and gradient boosting on the same three features, do not improve on the linear predictor (Appendix Q.3).

\emph{Argument for Observation 1. Non-identifiability.} Fix a cell with at least two distinct counts. The joint law of the samples (their counts and the greedy output) is fixed by the model and does not depend on which candidates are gold. Take gold set A = every produced candidate: then $\theta^*$ lies below the lowest frequency (the union has $F_1 = 1$). Take gold set B = only the candidates with the top count: then $\theta^*$ lies in the top gap. Any rule that sees only the samples returns one value for both, so for one of them it is off by at least half that spread. Adding gold items that no sample produced also moves $\theta^*$ without changing the samples.

\emph{What one cell identifies.} If frequencies are taken as calibrated probabilities, $\hat q(c) = c/k$ for a candidate seen in $c$ of $k$ samples, and the gold count is estimated by $\hat G = \sum_m f_m$, every quantity in Equation (1) is computable from the samples. Emitting every candidate with count at least $t$ gives $\hat P(t) = \sum_{c \geq t} N_c$, $\widehat{\mathrm{TP}}(t) = \sum_{c \geq t} N_c\, c/k$ and $\hat F_1(t) = 2\widehat{\mathrm{TP}}(t)/(\hat P(t) + \hat G)$. For any $\hat q$ that rises with $c$, $\hat F_1$ has a single peak, at the unique solution of $\hat q(\theta) = \hat F_1(\theta)/2$; this is $\tself$. To first order it is the threshold that best reproduces a fresh sample from the same model.

\emph{The cap.} $\widehat{\mathrm{TP}} \leq \hat P$ and $\widehat{\mathrm{TP}} \leq \hat G$, so $\hat F_1 \leq 1$. Admitting a group of candidates with $\hat q = f > 1/2 \geq \hat F_1/2$ therefore always raises $\hat F_1$, so every such group is admitted and $\tself \leq 1/2$. Over all 252 cells its maximum is 0.475.

\emph{Why single-cell latent-class models do not escape this.} Two-class mixtures (Dawid--Skene with the 20 samples as exchangeable annotators) assume one emission rate per correctness class, so a candidate emitted in 20 of 20 samples gets posterior precision $\approx 1$. They cannot represent errors the model makes consistently: the measured precision of unanimous candidates is 0.649.

\subsection{The learned sharpness predictor}

The learned variant of \S5 is $\hat{\theta} = b_0 + b_1\,(\text{mean } f) + b_2\,(\text{median } f) + b_3\,(\text{mass at } f{=}1)$, fit by least squares to $\theta^*$ of the other cells (leave-one-cell-out) and clipped to $[0.02, 0.98]$. Unlike $\tself$ it borrows calibration from labelled cells, so it can exceed one half. The paragraphs below describe it in full; its results on newer models, real tasks and the case study are in Appendices Q.10, Q.8 and Q.9. In Figure 1's cell it sets $\hat{\theta} = 0.274$, with $F_1$ 0.487. The cell's sampled volume matches its gold count ($\rho = 1.00$), so $\trho$ with all gold counts equals $\tself$; from the gold counts of ten inputs it is 0.325 in 11 of 20 draws.

\textbf{A sharpness predictor.} A linear predictor of $\theta^*$ from three sharpness statistics (mean frequency, median frequency, mass at $f = 1$; Box 1), fit leave-one-cell-out, sets a threshold for each cell with zero labels and gains +0.031 $\Fone$ of the +0.046 an oracle could reach (full cells, 176 of 246 improved; Table 2 gives it under both protocols). The simplest label-free rule, a constant $\theta = 0.25$, comes within 0.003 $\Fone$ of it on average but, unlike the predictor, falls below majority voting on the Qwen3 cells (Table 15). It beats a grid search on ten labeled examples (+0.0125, checkpoint-clustered interval [+0.0091, +0.0156], on the split of Table 2; +0.0135, cell interval [+0.0109, +0.0160], on the original analysis's split, Appendix P) and ties one on twenty-five. Used as a prior in a shrinkage rule, it is never significantly worse than grid search at any label budget. Refit leave-one-task-family-out, it stays ahead of the ten-label search in all four held-out families in point estimate, so the sharpness-to-threshold map carries across the task families of our grid. Together with the transfer test below, the predictor is evaluated held out at three levels: by cell, by task family, and by model generation.

\textbf{When the sampling setup changes.} Both rules are fitted once, at $\tau = 0.7$ and $k = 20$, and applied without labels. On the temperature sweep the best constant drifts from 0.30 at $\tau = 0.3$ to 0.10 at $\tau = 1.3$; the predictor follows it cell by cell and beats $\theta = 0.25$ by +0.008 [+0.004, +0.012] at $\tau = 1.0$ and +0.019 [+0.013, +0.026] at $\tau = 1.3$ (checkpoint-clustered). On 11 checkpoints outside our grid (9 released after it, plus Qwen2.5-72B base and instruct) its lead at $\tau = 1.3$ is +0.010 [+0.002, +0.020] (pooled with the original sweep, +0.006 [+0.004, +0.009] at $\tau = 1.0$ and +0.016 [+0.011, +0.021] at $\tau = 1.3$), largest for base models; their instruct models stay sharp at high temperature, so their optimum moves little. With $k = 3$ samples, $\theta = 0.25$ becomes the union rule and falls below majority in 156 of 246 cells; the predictor is +0.010 [+0.002, +0.017] ahead of it. For a precision-weighted $F_{0.5}$ the best constant is one half itself: the predictor refit to $F_{0.5}$ optima beats it by +0.0156 [+0.0124, +0.0189], $\theta = 0.25$ loses 0.024, and on Qwen3 the predictor gains +0.029 and is never below majority. Fewer samples also suffice: with the predictor (refit on the other cells at $k = 5$), five samples beat twenty with majority voting by +0.017 [+0.012, +0.022] $\Fone$ and match or beat them in 216 of 246 cells, at 4$\times$ fewer samples, whereas at $\theta = 1/2$ extra samples buy no $\Fone$. Against $\theta = 0.25$ the predictor is ahead at $\tau \geq 1.0$, at $k = 3$ and for a precision-weighted loss; $\tself$ matches or beats it under every temperature and sample-count shift (Appendix Q.6).

\textbf{Transfer to a newer model generation.} We fit the predictor on all 246 cells of the main grid ($\leq$14B, $\leq$2024), withhold the whole Qwen3 family, and apply it unchanged (Table 15). It scores above majority voting on all six held-out cells and correctly raises the threshold above one half on the four high-$\theta^*$ cells, where the fixed $\theta = 0.25$ shortcut falls below majority voting on three of the four. It misses Few-NERD's unusually low optima. Across the six cells it gains +0.0031 $\Fone$ (example-bootstrap interval $[-0.0006, +0.0062]$) against +0.0130 for the oracle and $-0.0003$ for the fixed $\theta = 0.25$: transfer is directional rather than fully calibrated. These sharper models have flat $\Fone$ curves near their optima, so threshold errors are cheap.

\setcounter{table}{14}
\begin{table}[H]
\caption{Frozen-predictor transfer to 2025 models never seen during development. $\hat{\theta}$: predicted threshold (predictor fit on all 246 main-grid cells). $\Fone$ at $\theta = 0.5, 0.25, \hat{\theta}$ and the oracle.}
\centering
\small
\begin{tabular}{llcccccc}
\toprule
Model & Dataset & $\theta^*$ & $\hat{\theta}$ & $\Fone^{0.5}$ & $\Fone^{0.25}$ & $\Fone^{\hat{\theta}}$ & oracle \\
\midrule
Qwen3-8B & CoNLL & 0.775 & 0.752 & 0.716 & 0.708 & 0.722 & 0.722 \\
Qwen3-8B & Few-NERD & 0.075 & 0.552 & 0.313 & 0.334 & 0.314 & 0.343 \\
Qwen3-8B & GoEmotions & 0.875 & 0.582 & 0.343 & 0.350 & 0.347 & 0.357 \\
Qwen3-32B & CoNLL & 0.975 & 0.737 & 0.723 & 0.716 & 0.727 & 0.732 \\
Qwen3-32B & Few-NERD & 0.175 & 0.556 & 0.516 & 0.523 & 0.518 & 0.526 \\
Qwen3-32B & GoEmotions & 0.925 & 0.558 & 0.331 & 0.309 & 0.332 & 0.340 \\
\bottomrule
\end{tabular}
\end{table}

\subsection{Label-free estimators compared}

All rows on the 246 cells, held-out halves (seeds 0--4) and paired cell-level bootstrap intervals; meta-trained models use the paper's $\theta^*$ targets and are fit leave-one-cell-out (LOCO) or leave-one-family-out (LOFO).

\begin{table}[H]
\centering
\footnotesize
\resizebox{\textwidth}{!}{\begin{tabular}{lcc}
\toprule
Method & Gain over $\theta = 1/2$ & Versus the linear predictor [CI] \\
\midrule
Oracle (test half) & +0.0488 & \\
Grid on the dev half & +0.0395 & \\
Linear predictor, 3 features, LOCO (the paper's) & +0.0316 & -- \\
$\tself$ (Equation (1) with $q = f$; no labels, 0 parameters) & +0.0319 & +0.0003 [$-$0.0010, +0.0017] \\
Constant $\theta = 0.25$ & +0.0282 & $-$0.0034 [$-$0.0050, $-$0.0018] \\
EM latent class (Dawid--Skene), one cell, no labels & +0.0305 & $-$0.0011 [$-$0.0028, +0.0006] \\
Latent class with the greedy decode as an extra view & +0.0305 & $-$0.0011 [$-$0.0028, +0.0007] \\
Beta-binomial mixture & $-$0.0282 & $-$0.0597 \\
Gradient boosting, 3 features, LOCO & +0.0323 & +0.0007 [$-$0.0005, +0.0019] \\
Gradient boosting, 38 label-free features, LOCO & +0.0359 & +0.0043 [+0.0022, +0.0067] \\
Gradient boosting, 38 label-free features, LOFO & +0.0311 & $-$0.0005 [$-$0.0029, +0.0019] \\
\bottomrule
\end{tabular}}
\end{table}

Equation (1) solved on the dev half (the labelled plug-in) gains +0.037 and improves 188 of 246 cells. Nonlinear capacity on the same three features adds nothing. The richer features help only in distribution: refit leave-one-family-out they are +0.0005 [$-$0.0020, +0.0031] over the linear predictor refit the same way. On the six Qwen3 cells (full-cell $F_1$) $\tself$ sits at 0.42--0.47, against optima of 0.78--0.97 on CoNLL and GoEmotions. There the linear predictor gains +0.0031 with no cell below majority; $\tself$ +0.0027 (2 cells below), binomial EM +0.0035 (2), gradient boosting on 38 features +0.0027 (2). With the true precision profile and an EM-estimated gold count, Equation (1) would reach +0.0439 (90\% of the oracle); with the EM-estimated profile it reaches +0.0313. These two diagnostic rows use labels and are not deployable.

\subsection{$\trho$ in full}

\emph{Protocol} (the ten-label protocol of Table 2). For each cell, $n$ examples are drawn at random 20 times (seeded by the cell), and every rule is scored on the remaining examples; gains are averaged over draws, then over cells. $\trho(n)$ estimates $\hat{\rho}$ as the frequency mass of the $n$ drawn examples over their gold count (a ratio of sums) and solves Equation (2) on the whole cell's unlabeled votes with $\hat{G} = \sum_m f_m/\hat{\rho}$; the grid search uses the same $n$ examples. A draw is skipped for every rule if its $n$ examples hold no gold item or fewer than 5 candidates, or the remainder holds no gold. Brackets are checkpoint-clustered for the grid and newer-model pools and cell-level otherwise; the case-study rows are descriptive. The 117 held-out cells are the 108 newer-family cells plus Qwen2.5-72B. ``Below majority'' counts cells significantly below majority (paired example bootstrap within the cell, 1,000 replicates), in the order $\trho$ / $\tself$ / predictor / grid / $\theta = 0.25$.

\begin{table}[H]
\centering
\resizebox{\textwidth}{!}{\begin{tabular}{lcccccc}
\toprule
Pool (cells), $n$ & $\trho$ & $\trho-$ grid$_n$ & $\trho-\tself$ & $\trho-$ predictor & $\tself-$ grid$_n$ & Below majority \\
\midrule
Grid (246), 5 & +0.0353 & +0.0253 [+0.0210, +0.0295] & +0.0035 [+0.0014, +0.0060] & +0.0039 [+0.0013, +0.0066] & +0.0218 [+0.0170, +0.0262] & 6 / 10 / 15 / 93 / 29 \\
Grid (246), 10 & +0.0358 & +0.0169 [+0.0138, +0.0197] & +0.0041 [+0.0019, +0.0066] & +0.0044 [+0.0017, +0.0072] & +0.0129 [+0.0090, +0.0164] & 6 / 11 / 14 / 72 / 29 \\
Grid (246), 25 & +0.0362 & +0.0077 [+0.0051, +0.0099] & +0.0045 [+0.0023, +0.0070] & +0.0048 [+0.0021, +0.0076] & +0.0032 [$-$0.0001, +0.0062] & 6 / 11 / 15 / 48 / 29 \\
Held-out (117), 5 & +0.0073 & +0.0092 [+0.0052, +0.0136] & +0.0015 [+0.0002, +0.0037] & +0.0009 [$-$0.0014, +0.0039] & +0.0077 [+0.0043, +0.0116] & 2 / 5 / 2 / 38 / 20 \\
Held-out (117), 10 & +0.0077 & +0.0064 [+0.0036, +0.0095] & +0.0019 [+0.0003, +0.0046] & +0.0014 [$-$0.0013, +0.0048] & +0.0045 [+0.0007, +0.0081] & 4 / 5 / 2 / 28 / 20 \\
Held-out (117), 25 & +0.0077 & +0.0030 [+0.0004, +0.0056] & +0.0019 [+0.0003, +0.0045] & +0.0014 [$-$0.0014, +0.0048] & +0.0011 [$-$0.0035, +0.0046] & 4 / 5 / 2 / 22 / 21 \\
BC5CDR, OA-Mine, CUAD, PII (55), 5 & +0.0120 & +0.0143 [+0.0107, +0.0179] & +0.0105 [+0.0069, +0.0144] & +0.0113 [+0.0067, +0.0165] & +0.0038 [$-$0.0016, +0.0088] & 7 / 16 / 15 / 28 / 21 \\
BC5CDR, OA-Mine, CUAD, PII (55), 10 & +0.0131 & +0.0085 [+0.0043, +0.0129] & +0.0117 [+0.0077, +0.0160] & +0.0125 [+0.0074, +0.0180] & $-$0.0031 [$-$0.0087, +0.0018] & 6 / 16 / 15 / 16 / 21 \\
BC5CDR, OA-Mine, CUAD, PII (55), 25 & +0.0138 & +0.0032 [$-$0.0005, +0.0069] & +0.0123 [+0.0081, +0.0169] & +0.0131 [+0.0078, +0.0188] & $-$0.0090 [$-$0.0148, $-$0.0040] & 7 / 16 / 15 / 13 / 21 \\
Case study, development (9), 10 & +0.0003 & +0.0058 & +0.0000 & +0.0079 & +0.0058 & 0 / 0 / 8 / 9 / 6 \\
Case study, held-out (6), 10 & $-$0.0001 & +0.0031 & +0.0001 & +0.0083 & +0.0031 & 1 / 1 / 6 / 6 / 6 \\
\bottomrule
\end{tabular}}
\end{table}

On the grid at $n = 10$, $\trho$ is significantly ahead of the grid search in 187 cells and behind in 6; its mean threshold is 0.337 against 0.386 for the grid, and it exceeds one half in 6\% of draws on the grid and 21\% on the newer models. It is never significantly behind any rival in any pool. It ties the predictor on the newer models and on BC5CDR, the 25-label grid on the four real tasks (point estimate $-0.0041$ on PII), and $\tself$ and majority on the case study, where $\rho \approx 1.01$. A shrinkage variant ($\hat{\rho}$ shrunk toward the grid's median $\rho$ with weight 10) does slightly worse than plain $\trho$: $-0.0018$ $[-0.0032, -0.0007]$ on the grid and $-0.0036$ on the four real tasks at $n = 10$. On all six real tasks at $n = 10$, see Appendix Q.8.

\emph{Split by disagreement (the recipe of Figure 4).} Cells are split at the grid's median disagreement, 0.817 (share of candidates with $f \leq 1/2$); gains over majority under the ten-label protocol ($n = 10$), checkpoint-clustered intervals; ``maj.\ $-$ greedy'' is the $F_1$ of majority voting minus a greedy decode (real tasks, full cells). The ten-label grid is negative on low-disagreement grid cells, and $\tself$, the predictor and $\theta = 0.25$ on low-disagreement real cells; only $\trho$ gains in all four groups.

\begin{table}[H]
\centering
\scriptsize
\resizebox{\textwidth}{!}{\begin{tabular}{lccccccc}
\toprule
Pool, side (cells) & $\tself$ & $\trho(10)$ & Predictor & $\theta = 0.25$ & Grid (10) & Oracle & Maj.\ $-$ greedy \\
\midrule
Grid, low (123) & +0.0065 [+0.0029, +0.0110] & +0.0082 [+0.0048, +0.0124] & +0.0066 & +0.0034 & $-$0.0049 & +0.0195 & -- \\
Grid, high (123) & +0.0569 [+0.0500, +0.0637] & +0.0634 [+0.0553, +0.0716] & +0.0562 & +0.0532 & +0.0426 & +0.0725 & -- \\
Real tasks, low (59) & $-$0.0021 [$-$0.0046, +0.0011] & +0.0085 [+0.0058, +0.0125] & $-$0.0004 & $-$0.0097 & +0.0055 & -- & +0.0178 [+0.0126, +0.0227] \\
Real tasks, high (30) & +0.0124 [$-$0.0069, +0.0293] & +0.0260 [+0.0096, +0.0406] & +0.0091 & +0.0160 & +0.0062 & -- & +0.0421 [+0.0206, +0.0687] \\
\bottomrule
\end{tabular}}
\end{table}

On the low-disagreement real cells majority beats greedy in 55 of 59, so the recipe keeps majority voting there; for a sharp model such as Claude Haiku (majority $-$ greedy +0.0028 over its six cells) or the industrial extractor, a single output is as good.

\subsection{Stricter hold-outs and clustered intervals}

The predictor refit with whole groups held out, scored on full cells (CRC32-seeded splits of Table 2 for the label-budget comparisons; checkpoint-clustered intervals):

\begin{table}[H]
\centering
\footnotesize
\resizebox{\textwidth}{!}{\begin{tabular}{lccccc}
\toprule
Held out by & Training cells & Gain over $\theta = 1/2$ & Share of oracle & Predictor $-$ 10-label grid & Predictor $-$ $\theta = 0.25$ \\
\midrule
cell (the paper's) & 245 & +0.0314 & 68.3\% & +0.0125 [+0.0091, +0.0156] & +0.0031 [+0.0007, +0.0055] \\
checkpoint & 237 & +0.0308 & 67.1\% & +0.0120 [+0.0080, +0.0154] & +0.0025 [+0.0001, +0.0048] \\
base/instruct pair & 229 & +0.0306 & 66.6\% & +0.0117 [+0.0078, +0.0151] & +0.0023 [$-$0.0002, +0.0047] \\
model family & 195 & +0.0298 & 64.9\% & +0.0110 [+0.0065, +0.0148] & +0.0015 [$-$0.0016, +0.0042] \\
dataset & 219 & +0.0311 & 67.8\% & +0.0123 [+0.0089, +0.0153] & +0.0028 [+0.0006, +0.0051] \\
task family & 126 & +0.0301 & 65.6\% & +0.0113 [+0.0073, +0.0144] & +0.0018 [$-$0.0020, +0.0056] \\
checkpoint and dataset & 211 & +0.0306 & 66.6\% & +0.0117 [+0.0079, +0.0151] & +0.0023 [$-$0.0002, +0.0046] \\
\bottomrule
\end{tabular}}
\end{table}

The lead over the ten-label grid holds under every hold-out with a checkpoint-clustered interval above zero; the lead over $\theta = 0.25$ is small and its interval includes zero once whole pairs, families or task families are held out. With no exclusions (all 261 cells; Appendix B.7) the predictor gains +0.0329, the constant +0.0291 and the oracle +0.0508.

\subsection{Temperature, sample budget, tails, $F_{0.5}$ and compute}

Both rules fitted once on labelled cells at $\tau = 0.7$, $k = 20$, with no labels from the test cell; gain over majority; checkpoint-clustered intervals. On the sweep the evaluated (model, dataset) pair is left out of fitting at every $\tau$; there are 104--111 cells per $\tau$.

\begin{table}[H]
\centering
\scriptsize
\resizebox{\textwidth}{!}{\begin{tabular}{lccccc}
\toprule
Setting & Cells & $\theta = 0.25$ & Predictor & Predictor $-$ 0.25 [CI] & Below majority, 0.25 / pred. \\
\midrule
In distribution, LOCO & 246 & +0.0283 & +0.0314 & +0.0031 [+0.0004, +0.0055] & 79 / 60 \\
Task family held out (constant refit too) & 246 & +0.0265 & +0.0301 & +0.0036 [$-$0.0009, +0.0078] & 90 / 72 \\
Model family held out & 246 & +0.0283 & +0.0298 & +0.0015 [$-$0.0017, +0.0043] & 79 / 66 \\
$\tau = 0.3$ & 104 & +0.0022 & +0.0027 & +0.0004 [$-$0.0039, +0.0045] & 50 / 42 \\
$\tau = 0.5$ & 107 & +0.0119 & +0.0129 & +0.0010 [$-$0.0027, +0.0045] & 41 / 34 \\
$\tau = 0.7$ (sweep runs) & 107 & +0.0259 & +0.0271 & +0.0012 [$-$0.0024, +0.0046] & 33 / 30 \\
$\tau = 1.0$ & 111 & +0.0639 & +0.0720 & +0.0080 [+0.0041, +0.0117] & 19 / 16 \\
$\tau = 1.3$ & 107 & +0.0969 & +0.1161 & +0.0192 [+0.0130, +0.0256] & 12 / 12 \\
$k = 3$ & 246 & $-$0.0108 & $-$0.0008 & +0.0100 [+0.0018, +0.0171] & 156 / 26 \\
$k = 5$ & 246 & +0.0144 & +0.0133 & $-$0.0012 [$-$0.0050, +0.0024] & 92 / 37 \\
$k = 10$ & 246 & +0.0283 & +0.0298 & +0.0015 [$-$0.0030, +0.0053] & 79 / 42 \\
Sharpest 20\%, fitted on the rest & 49 & $-$0.0063 & $-$0.0015 & +0.0048 [$-$0.0012, +0.0102] & 33 / 27 \\
\bottomrule
\end{tabular}}
\end{table}

The best constant chosen with labels at each temperature moves from 0.30 at $\tau = 0.3$ to 0.10 at $\tau = 1.3$, and the predictor's correlation with the optimum rises from 0.20 to 0.63; at $\tau = 1.3$ a constant re-tuned with labels at that temperature (0.10) gains +0.132 against the predictor's +0.116. Chosen leave-one-cell-out, the best constant is 0.25 for every cell. \emph{Tails, in distribution:} significantly below majority in 14 cells for the predictor against 29 for $\theta = 0.25$; worst-decile regret 0.059 against 0.068; in the sharpest fifth of cells 2 against 15. This tail advantage is not present when the predictor is refit leave-one-task-family-out. Elsewhere the two rules do not differ: at $k = 5$ ($-0.0012$), at $k = 10$ (+0.0015) and at $\tau \leq 0.7$ the differences are within noise.

$\tself$ \emph{and settings-indexed constants under shift.} The table adds $\tself$ and two constants indexed by the sampling setup and fit with labels on the 14 original pairs: one per temperature ($\tau$-table: 0.30, 0.25, 0.25, 0.20, 0.10 for $\tau = 0.3, 0.5, 0.7, 1.0, 1.3$) and one per temperature and checkpoint type ($\tau\times$type: instruct 0.35, 0.25, 0.30, 0.20, 0.15; base as the $\tau$-table except 0.25 at $\tau = 0.3$). On the original sweep both tables and the predictor leave out the whole evaluated checkpoint pair (stricter than above; the predictor changes by at most 0.002). Claude Sonnet 5 uses the $\tau = 1.0$ entries, assuming its provider default is 1.0 (the 0.7 entries move the predictor's lead over the $\tau$-table from +0.0020 to +0.0018). Full-cell gain over majority, with cells significantly below majority in parentheses; ``new'' is the 11 checkpoints outside the grid, ``held-out'' the cells of Appendix Q.10.

\begin{table}[H]
\centering
\scriptsize
\resizebox{\textwidth}{!}{\begin{tabular}{lcccccccc}
\toprule
Setting & Cells / ckpts & Maj.\ $F_1$ & $\theta = 0.25$ & $\tself$ & $\tau$-table & $\tau\times$type & Predictor & Oracle \\
\midrule
Original sweep, all $\tau$ & 536 / 28 & 0.346 & +.0406 (71) & +.0540 (25) & +.0483 (75) & +.0483 (72) & +.0465 (42) & +.0712 \\
Original, $\tau = 0.7$ & 107 / 27 & 0.378 & +.0259 (17) & +.0277 (3) & +.0259 (17) & +.0251 (16) & +.0265 (11) & +.0428 \\
Original, $\tau = 1.0$ & 111 / 28 & 0.329 & +.0639 (9) & +.0751 (3) & +.0698 (10) & +.0698 (10) & +.0713 (6) & +.0915 \\
Original, $\tau = 1.3$ & 107 / 27 & 0.251 & +.0969 (6) & +.1493 (2) & +.1317 (14) & +.1344 (10) & +.1183 (3) & +.1694 \\
\quad base & 54 / 14 & 0.167 & +.1396 (0) & +.2234 (0) & +.2059 (0) & +.2059 (0) & +.1718 (0) & +.2367 \\
\quad instruct & 53 / 13 & 0.336 & +.0534 (6) & +.0737 (2) & +.0561 (14) & +.0616 (10) & +.0636 (3) & +.1009 \\
New, all $\tau$ & 327 / 11 & 0.481 & +.0255 (33) & +.0309 (11) & +.0279 (49) & +.0283 (40) & +.0278 (11) & +.0424 \\
\quad base & 90 / 3 & 0.455 & +.0544 (7) & +.0723 (1) & +.0651 (9) & +.0649 (10) & +.0621 (2) & +.0803 \\
\quad instruct & 237 / 8 & 0.491 & +.0146 (26) & +.0151 (10) & +.0138 (40) & +.0144 (30) & +.0147 (9) & +.0279 \\
New, $\tau = 1.3$ & 66 / 11 & 0.426 & +.0582 (7) & +.0841 (2) & +.0692 (19) & +.0730 (12) & +.0683 (3) & +.0954 \\
\quad base & 18 / 3 & 0.268 & +.1436 (0) & +.2279 (0) & +.1941 (2) & +.1941 (2) & +.1736 (0) & +.2336 \\
\quad instruct & 48 / 8 & 0.484 & +.0261 (7) & +.0301 (2) & +.0223 (17) & +.0276 (10) & +.0288 (3) & +.0436 \\
\quad instruct without Mistral-Small & 42 / 7 & 0.510 & +.0068 (7) & +.0078 (2) & $-$.0045 (17) & +.0023 (10) & +.0074 (3) & +.0178 \\
Held-out new families & 108 / 12 & 0.549 & +.0054 (17) & +.0064 (4) & +.0052 (18) & +.0054 (12) & +.0068 (2) & +.0175 \\
Held-out Qwen2.5-72B-it & 9 / 1 & 0.573 & $-$.0058 (3) & $-$.0011 (0) & $-$.0058 (3) & $-$.0033 (3) & +.0003 (0) & +.0049 \\
Held-out, all & 117 / 13 & 0.551 & +.0045 (20) & +.0058 (4) & +.0044 (21) & +.0047 (15) & +.0063 (2) & +.0166 \\
$k = 3$ & 246 / 29 & 0.367 & $-$.0108 (97) & +.0020 (14) & $-$.0108 (97) & $-$.0108 (97) & $-$.0008 (12) & +.0126 \\
$k = 5$ & 246 / 29 & 0.371 & +.0144 (32) & +.0165 (13) & +.0144 (32) & +.0144 (32) & +.0133 (15) & +.0240 \\
$k = 10$ & 246 / 29 & 0.365 & +.0283 (38) & +.0309 (18) & +.0283 (38) & +.0265 (32) & +.0298 (17) & +.0434 \\
$k = 20$ & 246 / 29 & 0.370 & +.0283 (31) & +.0317 (11) & +.0283 (31) & +.0272 (27) & +.0314 (15) & +.0460 \\
\bottomrule
\end{tabular}}
\end{table}

Pairwise differences (checkpoint-clustered two-level bootstrap; $^*$ the interval excludes 0; \dag\ one checkpoint, example-level interval):

\begin{table}[H]
\centering
\scriptsize
\resizebox{\textwidth}{!}{\begin{tabular}{lcccc}
\toprule
Setting & Predictor $-$ $\tself$ & Predictor $-$ $\tau$-table & Predictor $-$ $\tau\times$type & Predictor $-$ 0.25 \\
\midrule
Original sweep, all $\tau$ & $-$.0075 [$-$.0104, $-$.0047]$^*$ & $-$.0018 [$-$.0069, +.0029] & $-$.0018 [$-$.0059, +.0021] & +.0060 [+.0026, +.0089]$^*$ \\
Original, $\tau = 0.7$ & $-$.0013 [$-$.0042, +.0013] & +.0005 [$-$.0034, +.0040] & +.0014 [$-$.0024, +.0046] & +.0005 [$-$.0034, +.0040] \\
Original, $\tau = 1.0$ & $-$.0038 [$-$.0073, $-$.0005]$^*$ & +.0015 [$-$.0028, +.0053] & +.0015 [$-$.0028, +.0053] & +.0073 [+.0032, +.0112]$^*$ \\
Original, $\tau = 1.3$ & $-$.0310 [$-$.0436, $-$.0192]$^*$ & $-$.0135 [$-$.0297, +.0027] & $-$.0162 [$-$.0288, $-$.0042]$^*$ & +.0213 [+.0147, +.0280]$^*$ \\
\quad base & $-$.0515 [$-$.0639, $-$.0402]$^*$ & $-$.0341 [$-$.0489, $-$.0206]$^*$ & $-$.0341 [$-$.0489, $-$.0206]$^*$ & +.0322 [+.0275, +.0378]$^*$ \\
\quad instruct & $-$.0101 [$-$.0212, $-$.0012]$^*$ & +.0075 [$-$.0182, +.0277] & +.0020 [$-$.0126, +.0141] & +.0102 [+.0026, +.0190]$^*$ \\
New, all $\tau$ & $-$.0031 [$-$.0065, +.0001] & $-$.0002 [$-$.0049, +.0045] & $-$.0005 [$-$.0043, +.0032] & +.0022 [$-$.0012, +.0053] \\
\quad base & $-$.0102 [$-$.0142, $-$.0057]$^*$ & $-$.0029 [$-$.0097, +.0026] & $-$.0028 [$-$.0094, +.0026] & +.0077 [+.0049, +.0104]$^*$ \\
\quad instruct & $-$.0004 [$-$.0027, +.0018] & +.0009 [$-$.0049, +.0067] & +.0003 [$-$.0041, +.0049] & +.0001 [$-$.0031, +.0036] \\
New, $\tau = 1.3$ & $-$.0158 [$-$.0314, $-$.0020]$^*$ & $-$.0009 [$-$.0146, +.0132] & $-$.0047 [$-$.0158, +.0058] & +.0102 [+.0015, +.0197]$^*$ \\
\quad base & $-$.0544 [$-$.0699, $-$.0356]$^*$ & $-$.0206 [$-$.0410, $-$.0013]$^*$ & $-$.0206 [$-$.0410, $-$.0013]$^*$ & +.0300 [+.0180, +.0460]$^*$ \\
\quad instruct & $-$.0013 [$-$.0047, +.0017] & +.0065 [$-$.0083, +.0203] & +.0013 [$-$.0093, +.0112] & +.0027 [$-$.0028, +.0089] \\
\quad instruct without Mistral-Small & $-$.0004 [$-$.0035, +.0024] & +.0119 [+.0004, +.0254]$^*$ & +.0050 [$-$.0034, +.0143] & +.0006 [$-$.0043, +.0058] \\
Held-out new families & +.0005 [$-$.0019, +.0027] & +.0016 [$-$.0029, +.0061] & +.0014 [$-$.0024, +.0051] & +.0014 [$-$.0030, +.0059] \\
Held-out Qwen2.5-72B-it & +.0014 [$-$.0016, +.0043]\dag & +.0061 [+.0016, +.0102]$^*$\dag & +.0037 [$-$.0006, +.0074]\dag & +.0061 [+.0016, +.0102]$^*$\dag \\
Held-out, all & +.0005 [$-$.0015, +.0025] & +.0020 [$-$.0021, +.0059] & +.0016 [$-$.0020, +.0049] & +.0018 [$-$.0022, +.0058] \\
$k = 3$ & $-$.0028 [$-$.0061, +.0008] & +.0100 [+.0023, +.0175]$^*$ & +.0100 [+.0023, +.0175]$^*$ & +.0100 [+.0023, +.0175]$^*$ \\
$k = 5$ & $-$.0032 [$-$.0062, $-$.0004]$^*$ & $-$.0012 [$-$.0051, +.0026] & $-$.0012 [$-$.0051, +.0026] & $-$.0012 [$-$.0051, +.0026] \\
$k = 10$ & $-$.0012 [$-$.0029, +.0003] & +.0015 [$-$.0030, +.0056] & +.0033 [+.0001, +.0065]$^*$ & +.0015 [$-$.0030, +.0056] \\
$k = 20$ & $-$.0003 [$-$.0023, +.0015] & +.0031 [+.0004, +.0056]$^*$ & +.0042 [+.0017, +.0066]$^*$ & +.0031 [+.0004, +.0056]$^*$ \\
\bottomrule
\end{tabular}}
\end{table}

$F_\beta$ on the 246 grid cells (the predictor and the best constant refit for $F_\beta$, the constant chosen leave-one-cell-out; $\tself$ solves $q = F_\beta/(1 + \beta^2)$ with $q = f$); gains over majority, with cells significantly below majority in parentheses, then the predictor's differences:

\begin{table}[H]
\centering
\small
\setlength{\tabcolsep}{4pt}
\begin{tabular}{lcccccc}
\toprule
$\beta$ & Maj.\ $F_\beta$ & $\theta = 0.25$ & Best constant (value) & $\tself$ & Predictor & Oracle \\
\midrule
0.5 & 0.417 & $-$.0243 (144) & $-$.0008 (5) [0.50/0.55] & +.0130 (13) & +.0148 (17) & +.0331 \\
1.0 & 0.370 & +.0283 (29) & +.0283 (29) [0.25] & +.0317 (10) & +.0314 (15) & +.0460 \\
2.0 & 0.342 & +.0699 (0) & +.1043 (8) [0.05] & +.1018 (1) & +.1025 (1) & +.1142 \\
0.5, base & 0.436 & $-$.0298 (66) & $-$.0009 (3) & +.0111 (8) & +.0088 (12) & +.0275 \\
0.5, instruct & 0.399 & $-$.0187 (78) & $-$.0006 (2) & +.0149 (5) & +.0208 (5) & +.0388 \\
2.0, base & 0.332 & +.0900 (0) & +.1271 (5) & +.1287 (0) & +.1283 (0) & +.1385 \\
2.0, instruct & 0.352 & +.0498 (0) & +.0814 (3) & +.0750 (1) & +.0766 (1) & +.0900 \\
\bottomrule
\end{tabular}
\end{table}

\begin{table}[H]
\centering
\small
\begin{tabular}{lccc}
\toprule
$\beta$ & Predictor $-$ $\tself$ & Predictor $-$ best constant & Predictor $-$ 0.25 \\
\midrule
0.5 & +.0018 [$-$.0017, +.0050] & +.0156 [+.0110, +.0201]$^*$ & +.0391 [+.0281, +.0493]$^*$ \\
1.0 & $-$.0003 [$-$.0022, +.0014] & +.0031 [+.0005, +.0056]$^*$ & +.0031 [+.0005, +.0056]$^*$ \\
2.0 & +.0006 [$-$.0010, +.0022] & $-$.0018 [$-$.0045, +.0006] & +.0326 [+.0255, +.0399]$^*$ \\
0.5, base & $-$.0023 [$-$.0068, +.0013] & +.0097 [+.0055, +.0143]$^*$ & +.0386 [+.0261, +.0514]$^*$ \\
0.5, instruct & +.0059 [+.0019, +.0097]$^*$ & +.0215 [+.0142, +.0281]$^*$ & +.0395 [+.0226, +.0561]$^*$ \\
2.0, base & $-$.0004 [$-$.0030, +.0018] & +.0012 [$-$.0019, +.0040] & +.0383 [+.0303, +.0468]$^*$ \\
2.0, instruct & +.0017 [$-$.0005, +.0040] & $-$.0047 [$-$.0086, $-$.0014]$^*$ & +.0269 [+.0168, +.0378]$^*$ \\
\bottomrule
\end{tabular}
\end{table}

$\tself$ matches or beats the predictor in mean $F_1$ under every temperature and sample-count shift: it is significantly ahead on the original sweep at $\tau = 1.0$ and 1.3, on the new sweep at $\tau = 1.3$ and on its base models, and at $k = 5$, and within noise elsewhere; the predictor is ahead of it only for $F_{0.5}$ on instruct models. The settings-indexed tables tie the predictor in mean $F_1$ on modern models but fall significantly below majority in far more cells (49 and 40 on the new sweeps, against 11 for the predictor and for $\tself$). At $\tau = 1.3$ the new instruct models have mean $\theta^*$ 0.396 while the $\tau$-table says 0.10; few candidates have $f$ between 0.10 and 0.40, so the table's mean loss is small but 17 of 48 of these cells fall significantly below majority, against 3 for the predictor. Mean thresholds at $\tau = 1.3$ ($\theta^*$ / predictor / $\tself$ / $\tau$-table / $\tau\times$type): original base 0.134 / 0.216 / 0.167 / 0.100 / 0.100; original instruct 0.283 / 0.303 / 0.303 / 0.100 / 0.150; new base 0.186 / 0.230 / 0.206 / 0.100 / 0.100; new instruct 0.396 / 0.516 / 0.405 / 0.100 / 0.150. $\tself$ re-derived by brute force agrees in all 2,672 checks, and permuting the gold labels changes neither $\tself$ nor the predictor's features; the predictor extrapolates at high temperature (23\% of the original $\tau = 1.3$ cells have mean $f$ below the minimum of its training cells).

\emph{Cost-sensitive $F_\beta$} (predictor refit to each objective's optima; condition $q(\theta^*) = F_\beta^*/(1 + \beta^2)$):

\begin{table}[H]
\centering
\scriptsize
\setlength{\tabcolsep}{4pt}
\begin{tabular}{lccc}
\toprule
 & $F_{0.5}$ & $F_1$ & $F_2$ \\
\midrule
Cells with $\theta^* < 1/2$ / median $\theta^*$ & 86 / 0.625 & 192 / 0.275 & 243 / 0.075 \\
Refit predictor vs majority & +0.0148 [+0.0117, +0.0180] & +0.0314 [+0.0256, +0.0372] & +0.1025 [+0.0936, +0.1113] \\
Best constant (chosen LOCO) & 0.50--0.55, $-$0.0008 & 0.25, +0.0283 & 0.05, +0.1043 \\
Predictor $-$ best constant & +0.0156 [+0.0124, +0.0189] & +0.0031 [+0.0016, +0.0046] & $-$0.0018 [$-$0.0039, +0.0004] \\
$\theta = 0.25$ vs majority & $-$0.024 & +0.028 & +0.070 \\
Qwen3: predictor / 0.25 / oracle & +0.029 / $-$0.020 / +0.038 & +0.0031 / $-$0.0003 / +0.013 & +0.030 / +0.021 / +0.037 \\
Qwen3 cells below majority (predictor) & 0/6 & 0/6 & 1/6 \\
\bottomrule
\end{tabular}
\end{table}

The $F_\beta$ condition fits as well as the $F_1$ version (MAE 0.030--0.034), but the mechanical null fits as closely at every $\beta$, so it is not independent evidence.

\emph{Compute.} Paired example bootstrap within each cell; the predictor is refit at each $k$.

\begin{table}[H]
\centering
\footnotesize
\resizebox{\textwidth}{!}{\begin{tabular}{lccc}
\toprule
Comparison & Mean $\Delta F_1$ [CI] & Sig.\ better / n.s.\ / sig.\ worse & Match or beat \\
\midrule
$k = 5$ + predictor vs $k = 20$ + majority & +0.0169 [+0.0116, +0.0222] & 94 / 122 / 30 & 216/246 \\
$k = 10$ + predictor vs $k = 20$ + majority & +0.0257 [+0.0203, +0.0312] & 109 / 116 / 21 & 225/246 \\
$k = 3$ + predictor vs $k = 20$ + majority & $-$0.0012 [$-$0.0068, +0.0042] & 39 / 157 / 50 & 196/246 \\
$k = 5$ + predictor from the $k = 20$ fit & +0.0141 [+0.0092, +0.0192] & 83 / 131 / 32 & 214/246 \\
$k = 5$ majority vs $k = 20$ majority & +0.0008 [$-$0.0014, +0.0031] & 29 / 195 / 22 & -- \\
$k = 20$ majority vs greedy & +0.0019 [$-$0.0025, +0.0063] & 64 / 131 / 51 & -- \\
\bottomrule
\end{tabular}}
\end{table}

\emph{Checkpoints outside the grid on the temperature sweep.} Eleven checkpoints outside our grid (9 released after it, plus Qwen2.5-72B base and instruct; 3 base, 8 instruct; 66 sweep files), the frozen 246-cell predictor, checkpoint-clustered intervals. Excluded $\tau$-cells: Mistral-Small CoNLL04 at $\tau = 0.3$ (refusal) and Gemma-4-31B-it WikiANN-de at $\tau \leq 0.5$ (fewer than 3 distinct frequencies). The original-sweep half reproduces the table above. Below majority: cells significantly below, $\theta = 0.25$ / predictor.

\begin{table}[H]
\centering
\scriptsize
\resizebox{\textwidth}{!}{\begin{tabular}{cccccccc}
\toprule
 & \multicolumn{4}{c}{Checkpoints outside the grid} & \multicolumn{3}{c}{Pooled with the original sweep} \\
\cmidrule(lr){2-5}\cmidrule(lr){6-8}
$\tau$ & Cells & 0.25 / pred.\ / oracle & Pred.\ $-$ 0.25 & Below maj. & Cells & Pred.\ $-$ 0.25 & Below maj. \\
\midrule
0.3 & 64 & +0.005 / +0.004 / +0.016 & $-$0.0016 [$-$0.0055, +0.0023] & 6 / 5 & 168 & $-$0.0003 [$-$0.0034, +0.0028] & 27 / 15 \\
0.5 & 65 & +0.011 / +0.009 / +0.022 & $-$0.0013 [$-$0.0054, +0.0026] & 6 / 1 & 172 & +0.0001 [$-$0.0027, +0.0030] & 24 / 8 \\
0.7 & 66 & +0.016 / +0.017 / +0.028 & +0.0006 [$-$0.0031, +0.0039] & 7 / 1 & 173 & +0.0009 [$-$0.0016, +0.0033] & 24 / 9 \\
1.0 & 66 & +0.037 / +0.040 / +0.049 & +0.0031 [$-$0.0003, +0.0065] & 6 / 1 & 177 & +0.0062 [+0.0036, +0.0092] & 16 / 6 \\
1.3 & 66 & +0.058 / +0.068 / +0.095 & +0.0102 [+0.0015, +0.0199] & 7 / 3 & 173 & +0.0157 [+0.0108, +0.0214] & 13 / 6 \\
\bottomrule
\end{tabular}}
\end{table}

Split by checkpoint type, predictor $-$ 0.25 on these checkpoints is +0.0068 [+0.0028, +0.0115] at $\tau = 1.0$ and +0.0300 [+0.0180, +0.0464] at $\tau = 1.3$ for the 3 base models, and +0.0018 [$-$0.0024, +0.0060] and +0.0027 [$-$0.0032, +0.0096] for the 8 instruct models (no significant difference), whose mean $\theta^*$ is 0.41 at $\tau = 0.7$ and 0.40 at $\tau = 1.3$. On the 108 newer-family cells, five samples with the frozen $k = 5$ predictor against twenty with majority voting give +0.0025 [$-$0.0020, +0.0096] $F_1$ (checkpoint-clustered) and match or beat it in 99 of 108 cells: these sharp models gain little from more samples at $\theta = 1/2$.

\emph{Triage as a compute dial.} Probing 20 inputs with 5 samples and sending low-disagreement cells (below the median probe disagreement of the other cells) to one greedy decode saves 47\% of samples and beats always using $k = 20$ with majority voting by +0.023 [+0.017, +0.029] $F_1$, at 0.008 below always using $k = 20$ with the predictor. \emph{False positives avoided.} At fixed recall, thresholding 20 samples removes a median 33\% of a single sample's false positives, about 270 per 1,000 documents (274 [87, 556]); precision rises in 235 of 246 cells.

\subsection{Deployment cost}

Wall-clock cost of drawing $k$ samples, measured with vLLM on one H100 (bf16, prefix caching on, so the $k$ samples of an input share its prompt) for Qwen2.5-7B-Instruct with the paper's prompts, token limits and sampling settings ($\tau = 0.7$, top-$p$ 0.95; greedy decoding as the baseline), on 500 inputs per dataset (CoNLL04: 288). Dollar figures assume \$2.50 per GPU-hour, a typical on-demand H100 rate; this is an assumption, not a measured price.

\begin{table}[H]
\centering
\small
\begin{tabular}{lccccc}
\toprule
 & Greedy & $k = 1$ & $k = 5$ & $k = 10$ & $k = 20$ \\
\midrule
\multicolumn{6}{l}{\emph{Seconds per 1,000 inputs}} \\
CoNLL-2003 & 4.3 & 4.5 & 8.5 & 14.6 & 28.4 \\
Inspec & 6.7 & 4.4 & 15.0 & 29.2 & 57.1 \\
CoNLL04 & 6.2 & 5.9 & 10.4 & 16.4 & 29.5 \\
\multicolumn{6}{l}{\emph{GPU dollars per 1,000 inputs}} \\
CoNLL-2003 & 0.0030 & 0.0032 & 0.0059 & 0.0102 & 0.0197 \\
Inspec & 0.0047 & 0.0030 & 0.0104 & 0.0203 & 0.0397 \\
CoNLL04 & 0.0043 & 0.0041 & 0.0073 & 0.0114 & 0.0205 \\
\multicolumn{6}{l}{\emph{Output tokens per input}} \\
CoNLL-2003 & 32.5 & 32.2 & 169.6 & 336.8 & 670.7 \\
Inspec & 66.7 & 66.5 & 332.2 & 665.5 & 1329.8 \\
CoNLL04 & 29.2 & 29.9 & 150.0 & 303.7 & 613.4 \\
\bottomrule
\end{tabular}
\end{table}

Five samples cost 1.7--2.2$\times$ a greedy decode, and twenty cost \$0.02--0.04 per 1,000 inputs.

\subsection{Real-world tasks: setup and full results}

Prompts follow the paper's style (an instruction, three training exemplars disjoint from the evaluation rows, the input); items are scored as sets after lower-casing. Fourteen open checkpoints per task: base/instruct pairs of Qwen2.5 1.5B, 7B and 14B, Mistral-7B, Granite-3.1-8B and Falcon3-7B, plus Qwen3-8B and Qwen3-32B; and Claude Haiku 4.5, prompted as in Appendix Q.10. One cell (Qwen2.5-1.5B base on CUAD) is below the $F_1$ floor, leaving 83 open-model cells and 6 Haiku cells.

\begin{table}[H]
\centering
\scriptsize
\setlength{\tabcolsep}{4pt}
\begin{tabular}{llrr}
\toprule
Task & Item & Evaluation rows & Gold items \\
\midrule
BC5CDR & (mention, type), chemicals and diseases & 500 test abstracts & 4,256 \\
CUAD & clause category present in a $\sim$300-word excerpt & 1,000 excerpts, 102 contracts & 444 (start gold: 428) \\
OA-Mine & (attribute, value) & 486 test titles & 2,830 \\
PII & (PII string, type), 29 types & 500 English test documents & 1,599 \\
SkillSpan & (span, Skill or Knowledge) & 500 job-posting excerpts of $\leq$100 words & 2,057 \\
Civil Comments & attribute a majority of raters assign (6 attributes) & 1,500 test comments & 226 \\
\bottomrule
\end{tabular}
\end{table}

All rules are scored with the ten-label protocol of Appendix Q.4: 20 draws of ten labelled inputs per cell, every rule scored on the remaining inputs. Gains are over majority voting; $\Delta$P / $\Delta$R / $\Delta F_1$ are medians over cells of majority voting at $k = 20$ minus the first sample, and ``prec.\ up'' counts cells where that precision difference is positive. Open checkpoints:

\begin{table}[H]
\centering
\scriptsize
\setlength{\tabcolsep}{4pt}
\resizebox{\textwidth}{!}{\begin{tabular}{lccccccccccc}
\toprule
Task & Cells & $\theta^* < \frac{1}{2}$ & $\rho$ (median) & $\tself$ & $\trho(10)$ & Grid (10) & Predictor & $\theta = 0.25$ & Oracle & $\Delta$P / $\Delta$R / $\Delta F_1$ & Prec.\ up \\
\midrule
BC5CDR & 14 & 12 & 0.89 & +.0239 & +.0273 & +.0204 & +.0264 & +.0241 & +.0313 & +.115 / $-$.015 / +.023 & 14/14 \\
OA-Mine & 14 & 13 & 0.86 & +.0143 & +.0165 & +.0083 & +.0145 & +.0160 & +.0183 & +.106 / $-$.010 / +.029 & 14/14 \\
CUAD & 13 & 4 & 2.38 & $-$.0295 & $-$.0007 & $-$.0177 & $-$.0316 & $-$.0326 & +.0230 & +.091 / $-$.023 / +.057 & 13/13 \\
PII & 14 & 7 & 1.49 & $-$.0050 & +.0084 & +.0059 & $-$.0090 & $-$.0158 & +.0269 & +.202 / $-$.004 / +.082 & 14/14 \\
SkillSpan & 14 & 13 & 1.27 & +.0311 & +.0316 & +.0155 & +.0300 & +.0296 & +.0393 & +.087 / $-$.042 / +.010 & 14/14 \\
Civil Comments & 14 & 0 & 5.78 & $-$.0187 & +.0076 & +.0018 & $-$.0165 & $-$.0275 & +.0308 & +.015 / $-$.004 / +.023 & 13/14 \\
\bottomrule
\end{tabular}}
\end{table}

Pooled over all 89 cells (83 open, 6 Haiku): $\theta^* < 1/2$ in 51, median $\rho$ 1.28, $\Delta$P / $\Delta$R / $\Delta F_1$ +.063 / $-$.013 / +.028, precision up in 88 of 89. ``Checkpoints'' clusters the cells by checkpoint (15 clusters: 14 open checkpoints and Haiku).

\begin{table}[H]
\centering
\footnotesize
\resizebox{\textwidth}{!}{\begin{tabular}{lcccc}
\toprule
Rule & Gain over majority & 95\% CI (cells) & 95\% CI (checkpoints) & Significantly below majority \\
\midrule
$\tself$ & +0.0028 & [$-$0.0040, +0.0097] & [$-$0.0039, +0.0107] & 28 \\
$\trho(10)$ & +0.0144 & [+0.0091, +0.0197] & [+0.0078, +0.0224] & 7 \\
Grid (10) & +0.0057 & [$-$0.0004, +0.0120] & [$-$0.0006, +0.0129] & 27 \\
Predictor & +0.0028 & [$-$0.0047, +0.0103] & [$-$0.0049, +0.0115] & 25 \\
$\theta = 0.25$ & $-$0.0010 & [$-$0.0087, +0.0071] & [$-$0.0101, +0.0099] & 38 \\
Oracle & +0.0271 & [+0.0219, +0.0326] & [+0.0209, +0.0344] & -- \\
$\trho-$ grid (10) & +0.0087 & [+0.0056, +0.0118] & [+0.0047, +0.0126] & \\
$\trho-\tself$ & +0.0116 & [+0.0085, +0.0150] & [+0.0087, +0.0145] & \\
\bottomrule
\end{tabular}}
\end{table}

On the 83 open-model cells alone, $\trho$ gains +0.0153, ahead of $\tself$ by +0.0122 [+0.0087, +0.0160] and of the ten-label grid by +0.0093 [+0.0062, +0.0125]. A ten-label grid shrunk toward the frozen predictor (Appendix P) gains +0.0099 on the 89 cells (16 significantly below majority), against +0.0144 (7) for $\trho$, which leads it by +0.0045 [+0.0022, +0.0068].

\emph{Split by $\rho$.} The cut at $\rho = 1.2$ was chosen after seeing the data, and $\rho$ here uses full labels; in use the decision would rest on $\hat{\rho}$ from the same ten gold counts. Cell-level intervals; after each, the number of cells significantly below majority.

\begin{table}[H]
\centering
\scriptsize
\resizebox{\textwidth}{!}{\begin{tabular}{lccccc}
\toprule
Group & Cells & $\theta^* < \frac{1}{2}$ & $\tself-$ majority & $\trho-$ majority & $\trho-\tself$ \\
\midrule
$\rho \leq 1.2$ & 40 & 33 & +0.0199 [+0.0118, +0.0286]; 2 & +0.0226 [+0.0143, +0.0318]; 1 & +0.0027 [+0.0014, +0.0041] \\
$\rho > 1.2$ & 49 & 18 & $-$0.0112 [$-$0.0193, $-$0.0023]; 26 & +0.0077 [+0.0023, +0.0139]; 6 & +0.0189 [+0.0139, +0.0240] \\
$\rho > 1.2$, without Civil Comments & 34 & 17 & $-$0.0084 [$-$0.0194, +0.0032]; 16 & +0.0080 [+0.0009, +0.0164]; 5 & +0.0164 [+0.0105, +0.0226] \\
\bottomrule
\end{tabular}}
\end{table}

$\trho$ stays slightly but significantly ahead of $\tself$ even at $\rho \leq 1.2$ (+0.0027). On CUAD it removes $\tself$'s loss ($-0.0007$ against majority) without reaching the oracle (+0.0230).

\emph{Claude Haiku 4.5.} Disagreement, $\rho$ and $\theta^*$ of each Haiku cell, the gains of every rule over majority, and majority at $k = 20$ minus one sample (the first at $\tau = 0.7$; greedy is compared in the next table):

\begin{table}[H]
\centering
\small
\setlength{\tabcolsep}{4pt}
\resizebox{\textwidth}{!}{\begin{tabular}{lcccccccccc}
\toprule
Task & Disagr. & $\rho$ & $\theta^*$ & $\tself$ & $\trho(10)$ & Grid (10) & Predictor & $\theta = 0.25$ & Oracle & Maj.\ $-$ 1 sample \\
\midrule
BC5CDR & 0.171 & 0.92 & 0.475 & +.0003 & +.0001 & $-$.0028 & $-$.0017 & $-$.0013 & +.0004 & +.0026 \\
OA-Mine & 0.153 & 0.99 & 0.675 & $-$.0008 & $-$.0007 & $-$.0059 & $-$.0010 & $-$.0040 & +.0018 & +.0016 \\
CUAD & 0.211 & 1.44 & 0.925 & $-$.0032 & +.0074 & +.0117 & +.0168 & $-$.0140 & +.0208 & $-$.0014 \\
PII & 0.154 & 1.47 & 0.975 & $-$.0011 & +.0039 & +.0156 & +.0115 & $-$.0106 & +.0237 & +.0039 \\
SkillSpan & 0.369 & 1.24 & 0.725 & $-$.0006 & +.0002 & $-$.0023 & +.0047 & $-$.0051 & +.0073 & +.0063 \\
Civil Comments & 0.205 & 2.56 & 0.325 & +.0003 & $-$.0013 & $-$.0030 & $-$.0021 & $-$.0008 & +.0049 & +.0093 \\
\bottomrule
\end{tabular}}
\end{table}

Haiku is sharp and low-disagreement on every task: its disagreement (0.15--0.37) is far below the triage cut of 0.817, so the recipe keeps majority voting without moving $\theta$; majority beats greedy by only +0.0015 to +0.0055 $F_1$ per task (+0.0028 on average), one sample is within 0.01 $F_1$ of the 20-sample vote on every task, and no threshold moves $F_1$ by more than 0.024 (the oracle's largest gain, on PII). On CUAD and Civil Comments 16 and 12 of the 20 draws are valid (a draw is skipped when its ten inputs hold no gold).

\emph{Against greedy decoding.} Majority voting at $k = 20$, $\tself$ and $\trho(10)$ against one greedy decode (means over cells; $\trho$ under the ten-label protocol, the others on full cells; brackets are checkpoint-clustered intervals). ``$F_1$ up'' counts cells where majority voting has higher $F_1$ than greedy; its precision is higher in every cell.

\begin{table}[H]
\centering
\resizebox{\textwidth}{!}{\begin{tabular}{lccccccc}
\toprule
Task (cells) & Greedy $F_1$ & Maj.\ $-$ greedy $\Delta$P & $\Delta$R & $\Delta F_1$ & $F_1$ up & $\tself-$ greedy & $\trho(10)-$ greedy \\
\midrule
BC5CDR (14) & .4470 & +.1402 & $-$.0465 & +.0111 & 10/14 & +.0350 & +.0384 \\
OA-Mine (14) & .6003 & +.0828 & $-$.0338 & +.0073 & 12/14 & +.0216 & +.0238 \\
CUAD (13) & .2681 & +.1095 & $-$.0575 & +.0619 & 13/13 & +.0323 & +.0612 \\
PII (14) & .4175 & +.1950 & $-$.0532 & +.0666 & 14/14 & +.0617 & +.0750 \\
SkillSpan (14) & .2876 & +.0880 & $-$.0712 & $-$.0022 & 8/14 & +.0290 & +.0295 \\
Civil Comments (14) & .1986 & +.0200 & $-$.0781 & +.0236 & 14/14 & +.0049 & +.0311 \\
Claude Haiku 4.5 (6) & .5710 & +.0057 & $-$.0004 & +.0028 & 6/6 & +.0020 & +.0045 \\
\midrule
Open models (83) & .3711 & +.1059 [+.0728, +.1397] & $-$.0567 [$-$.0814, $-$.0336] & +.0277 [+.0184, +.0384] & 71/83 & +.0307 [+.0226, +.0391] & +.0429 [+.0325, +.0539] \\
All 89 & .3846 & +.0991 [+.0664, +.1344] & $-$.0529 [$-$.0775, $-$.0301] & +.0260 [+.0169, +.0364] & 77/89 & +.0288 [+.0204, +.0374] & +.0404 [+.0296, +.0512] \\
\bottomrule
\end{tabular}}
\end{table}

$\trho$ beats greedy in all 89 cells and $\tself$ in 84. Against one sampled output at $\tau = 0.7$ instead of greedy, majority voting raises precision in 88 of 89 cells (table above).

\emph{Why CUAD, PII and Civil Comments sit high.} These are the tasks where the models over-produce (median $\rho$ 2.38, 1.49 and 5.78). On CUAD, 62\% of the frequency mass falls on the 71\% of excerpts that contain no gold clause; on excerpts that do, $\rho = 0.84$ and the cells with $\theta^* > 1/2$ drop from 9 of 13 to 4 of 13. Correcting $G$ alone moves $\tself$ on CUAD from $-0.0295$ to +0.0009 against majority. CUAD's high optimum is also an averaging effect of those excerpts: cells with $\theta^* > 1/2$ number 9 of 13 under micro-averaged $F_1$, 1 of 13 under per-example $F_1$ with an empty prediction on an empty gold scored 0 (the paper's code), and 13 of 13 with it scored 1 (in 2 of these, emitting nothing is best). On PII, $\rho > 1$ in all 14 cells and $\theta^* > 1/2$ in 7; $G \leq S^*$ holds in only 1 of those 7, and $\kappa \approx 2.2$; per-example averaging leaves 5--6 of 14 cells above one half. Relabelling each of PII's 676 systematic high-frequency false positives as gold at the audited rate (41 of 60, below) removes 65\% of its over-production (54--75\% across that rate's interval), lowers pooled $\rho$ from 1.44 to 1.12 and turns $\tself$'s PII result from $-0.0050$ to +0.0199 against majority; $\theta^* > 1/2$ stays in 6 of 14 cells even then. Over-production is part of the story on these tasks, and a drop in precision just below the cut is the rest (Appendix Q.1).

\emph{The learned predictor on BC5CDR, OA-Mine, CUAD and PII.} These are the learned predictor's results on BC5CDR, OA-Mine, CUAD and PII (frozen predictor, 14 open checkpoints each, full-cell scoring). The entity and attribute extraction tasks, BC5CDR and OA-Mine, have optima below one half in 12 of 14 and 13 of 14 cells; the predictor recovers 84\% and 80\% of the oracle gain there and is never more than 0.005 $F_1$ below majority. CUAD and PII have higher optima (mean $\theta^*$ 0.67 and 0.58; at or above one half in 9 of 13 and 7 of 14 cells); the predictor is below majority on CUAD ($-0.032$ $[-0.048, -0.016]$), and the half-set grid search gains +0.017 and +0.021. Over all four tasks the predictor ties majority (+0.0006 [$-$0.0085, +0.0105]). Across all 55 cells, aggregation raises $F_1$ and precision in every cell (+0.052 $F_1$, +0.140 precision, $-0.016$ recall; means). Table 16 and the table below give the learned predictor's results on BC5CDR, OA-Mine, CUAD and PII; intervals in both are 95\% bootstraps over cells.

\begin{table}[H]
\caption{BC5CDR, OA-Mine, CUAD and PII: frozen learned predictor and triage rule applied unchanged, $k = 20$, $\tau = 0.7$, 14 checkpoints per task (one CUAD cell is below the $\Fone$ floor). Gains are over majority voting, with 95\% intervals over cells; aggregation is majority voting over 20 samples against one sample.}
\centering
\footnotesize
\resizebox{\textwidth}{!}{\begin{tabular}{lccccc}
\toprule
Task & $\theta^* < \frac{1}{2}$ & Predictor gain & Share of oracle & Half-set grid & Aggregation $\Delta\Fone$ / $\Delta$P / $\Delta$R \\
\midrule
BC5CDR & 12/14 & +0.0264 [+0.0126, +0.0417] & 84\% & +0.028 & +0.027 / +0.138 / $-$0.018 \\
OA-Mine & 13/14 & +0.0145 [+0.0063, +0.0238] & 80\% & +0.017 & +0.028 / +0.102 / $-$0.013 \\
CUAD & 4/13 & $-$0.0316 [$-$0.0483, $-$0.0163] & -- & +0.017 & +0.069 / +0.113 / $-$0.023 \\
PII & 7/14 & $-$0.0090 [$-$0.0259, +0.0117] & -- & +0.021 & +0.086 / +0.203 / $-$0.011 \\
\midrule
All & 36/55 & +0.0006 [$-$0.0085, +0.0105] & 3\% & +0.021 & +0.052 / +0.140 / $-$0.016 \\
\bottomrule
\end{tabular}}
\end{table}

\begin{table}[H]
\centering
\scriptsize
\resizebox{\textwidth}{!}{\begin{tabular}{lccccccc}
\toprule
Task & Cells & Mean $\theta^*$ & Predictor & $\theta = 0.25$ & Oracle & Pred.\ $-$ 10-label grid & Half-set grid \\
\midrule
BC5CDR & 14 & 0.364 & +0.0264 & +0.0241 & +0.0313 & +0.0059 & +0.0276 [+0.0131, +0.0438] \\
OA-Mine & 14 & 0.350 & +0.0145 & +0.0160 & +0.0183 & +0.0062 & +0.0167 [+0.0083, +0.0265] \\
CUAD (overlap gold) & 13 & 0.671 & $-$0.0316 & $-$0.0326 & +0.0229 & $-$0.0138 & +0.0174 [+0.0044, +0.0326] \\
CUAD (start gold) & 13 & 0.706 & $-$0.0338 & $-$0.0349 & +0.0229 & $-$0.0145 & -- \\
PII & 14 & 0.582 & $-$0.0090 & $-$0.0158 & +0.0269 & $-$0.0149 & +0.0214 [+0.0107, +0.0360] \\
All (overlap gold) & 55 & 0.489 & +0.0006 & $-$0.0015 & +0.0249 & $-$0.0040 & +0.0209 [+0.0145, +0.0277] \\
\bottomrule
\end{tabular}}
\end{table}

CUAD's original gold counted a clause only if its span starts in the excerpt, while the prompt asks which clauses are present in it; 16 of 444 gold items only continue into an excerpt. The main text uses the overlap gold; the start gold gives the same conclusions (row above). \emph{PII labels.} The PII data are synthetic with machine-made labels. In a seeded sample of 60 false positives emitted at $f > 1/2$ by at least 3 of 13 models, 41 look like PII that the labels missed (95\% CI 0.56--0.79); across all $f > 1/2$ false positives we estimate about 37\% (30--43\%). This raises $\theta^*$ by itself, and we report it as a property of the data without relabelling. The same check gives about 13--22\% for CUAD, 8--14\% for BC5CDR and under 1\% for OA-Mine.

On BC5CDR and OA-Mine the predictor is below majority in 4 of 28 cells, by 0.0001 to 0.0026, within 0.005. The constant $\theta = 0.25$ recovers 77\% (BC5CDR) and 87\% (OA-Mine) of the oracle gain; on OA-Mine it is ahead of the predictor (+0.0160 against +0.0145). By the triage split the oracle gain is larger on the 20 high-disagreement cells (+0.032 against +0.021 on the 35 low ones), but the predictor's is not ($-0.0011$ against +0.0016).

\subsection{Industrial case study}

An extractor developed for a production query-understanding system for document and photo search (34 filter types): a 2B-class open instruction model fine-tuned to emit typed filters, run on local GPUs only. A set item is one extracted filter (token span, type, and a role for two types). Held-out queries are synthetic, from the system's internal test split, which was never used for training or selection and is generated by the same process as its training data, so absolute $F_1$ is high; 2,000 document and 2,000 photo queries, $k = 20$, top-$p$ 0.95, plus one greedy decode. Only aggregate metrics are reported. Brackets are paired example-level bootstrap 95\% intervals.

\begin{table}[H]
\centering
\scriptsize
\setlength{\tabcolsep}{4pt}
\resizebox{\textwidth}{!}{\begin{tabular}{lccccccccccc}
\toprule
Cell & Mass $f{=}1$ & Disagr. & $\theta^*$ & $\hat{\theta}$ & Majority & Greedy & 1 sample & $\theta = 0.25$ & Predictor & Oracle & Majority $-$ greedy \\
\midrule
doc $\tau = 0.7$ & .800 & .108 & .575 & .838 & .9529 & .9532 & .9453 & .9481 & .9464 & .9534 & $-$.0003 [$-$.0022, +.0015] \\
doc $\tau = 1.0$ & .697 & .166 & .525 & .776 & .9526 & .9532 & .9383 & .9457 & .9406 & .9526 & $-$.0006 [$-$.0028, +.0014] \\
doc $\tau = 1.3$ & .565 & .242 & .425 & .697 & .9520 & .9532 & .9274 & .9446 & .9431 & .9526 & $-$.0012 [$-$.0037, +.0013] \\
photo $\tau = 0.7$ & .874 & .066 & .725 & .882 & .9698 & .9695 & .9661 & .9672 & .9645 & .9705 & +.0003 [$-$.0009, +.0016] \\
photo $\tau = 1.0$ & .785 & .112 & .575 & .830 & .9699 & .9695 & .9607 & .9660 & .9597 & .9702 & +.0004 [$-$.0012, +.0019] \\
photo $\tau = 1.3$ & .646 & .187 & .475 & .747 & .9692 & .9695 & .9528 & .9648 & .9613 & .9695 & $-$.0003 [$-$.0022, +.0015] \\
\bottomrule
\end{tabular}}
\end{table}

Every cell is low-disagreement (0.066--0.242 against the cut of 0.817), so the triage recipe keeps majority vote without moving $\theta$; majority vote is within 0.0007 of the oracle, and greedy decoding ties it (within 0.0010 of the oracle), so one output per query is as good. The $\tau = 0.7$ and 1.0 cells lie outside the predictor's training range (leverage up to 6$\times$ the training maximum) and the $\tau = 1.3$ cells at its edge. Applied anyway, the frozen predictor is below majority in all six held-out cells (by 0.005 to 0.012, every interval excluding zero) and below $\theta = 0.25$ in all six (by 0.0015 to 0.0064), which we attribute to the cells lying at or beyond the edge of its training range. That is why the recipe does not move $\theta$ on low-disagreement cells.

$\tself$ is 0.475 in every cell (keep at least 10 of 20 samples, against majority's 11). Its held-out $F_1$ is .9519, .9523, .9522, .9695, .9698 and .9695 in the order of the table: within 0.0011 of majority in every cell, and significantly below it only on doc $\tau = 0.7$, by 0.0011. $\trho(10)$ also ties majority ($-0.0001$ on average over the held-out cells; Appendix Q.4). Both were scored on the held-out set after the results above.

\subsection{Newer and hosted models}

The frozen 246-cell predictor, with no refit, on 117 held-out cells from 13 checkpoints: 12 newer checkpoints in six families (Claude counted once: Haiku 4.5 and Sonnet 5), plus Qwen2.5-72B, a 2024 model; no cell is excluded. As checks, the earlier 75-cell subset gives +0.0095 and the six cells of Table 15 give +0.0031. The Claude models were prompted with the same completion-style prompt as a single user turn; about 4\% of Haiku samples reply that the input is missing, and these are scored as empty samples per the paper's protocol. Claude Sonnet 5 samples at its default temperature. About 25\% of Mistral-Small's samples (64\% on CoNLL04) contain no answer, because the paper's stop string ends its preamble before the answer; these too are scored as empty samples, and its cells pass the paper's exclusions. Brackets are checkpoint-clustered bootstrap intervals (for the single Qwen2.5-72B checkpoint, cell bootstrap, marked \ddag); with a cell bootstrap the new-family intervals are [+0.0026, +0.0124] for the predictor and [+0.0007, +0.0111] for $\theta = 0.25$. ``Below majority'' counts cells below majority, with significantly below in parentheses.

\begin{table}[H]
\centering
\footnotesize
\resizebox{\textwidth}{!}{\begin{tabular}{lcccc}
\toprule
 & New families & Qwen2.5-72B\ddag & All & New, no Mistral-Small \\
\midrule
Checkpoints / cells & 12 / 108 & 1 / 9 & 13 / 117 & 11 / 99 \\
Predictor $-$ majority & +0.0068 & +0.0003 & +0.0063 & +0.0021 \\
 & [+0.0012, +0.0169] & [$-$0.0016, +0.0021] & [+0.0010, +0.0156] & [+0.0008, +0.0034] \\
$\theta = 0.25$ $-$ majority & +0.0054 & $-$0.0058 & +0.0045 & $-$0.0001 \\
 & [$-$0.0024, +0.0178] & [$-$0.0106, $-$0.0003] & [$-$0.0028, +0.0159] & [$-$0.0031, +0.0034] \\
Oracle $-$ majority & +0.0175 [+0.0081, +0.0334] & +0.0049 & +0.0166 & +0.0105 \\
Predictor $-$ 0.25 & +0.0014 & +0.0061 & +0.0018 & +0.0022 \\
 & [$-$0.0027, +0.0053] & [+0.0013, +0.0109] & [$-$0.0021, +0.0056] & [$-$0.0019, +0.0060] \\
Below maj., pred.\ / 0.25 & 43 (2) / 58 (17) & 4 (0) / 7 (3) & 47 (2) / 65 (20) & 43 (2) / 58 (17) \\
\bottomrule
\end{tabular}}
\end{table}

The oracle is never below majority; it ties majority in 7 cells. Per family (gain over majority):

\begin{table}[H]
\centering
\footnotesize
\begin{tabular}{lcccc}
\toprule
Family (checkpoints) & Predictor & $\theta = 0.25$ & Oracle & Below majority, pred.\ / 0.25 \\
\midrule
Qwen3 (4) & +0.0035 & $-$0.0000 & +0.0151 & 10 / 21 \\
Qwen3.5 (2) & +0.0042 & $-$0.0020 & +0.0094 & 11 / 13 \\
Gemma-4 (2) & +0.0004 & +0.0005 & +0.0045 & 9 / 10 \\
Mistral-Small (1) & +0.0591 & +0.0660 & +0.0955 & 0 / 0 \\
OLMo-3.1 (1) & $-$0.0019 & +0.0042 & +0.0110 & 4 / 3 \\
Claude Haiku 4.5 (1) & +0.0010 & +0.0002 & +0.0106 & 5 / 5 \\
Claude Sonnet 5, default $\tau$ (1) & +0.0007 & $-$0.0028 & +0.0054 & 4 / 6 \\
Qwen2.5-72B (1) & +0.0003 & $-$0.0058 & +0.0049 & 4 / 7 \\
\bottomrule
\end{tabular}
\end{table}

On the new families the disagreement--gain correlation is 0.51 (Spearman 0.34). At the frozen triage cut (0.817), 4 cells are high-disagreement, 3 of them Mistral-Small (oracle +0.143, predictor +0.110), and 104 are low-disagreement (oracle +0.0127, predictor +0.0029); without Mistral-Small the new-family gain is +0.0021 [+0.0008, +0.0034] against +0.0068 [+0.0012, +0.0169] with it; all the sharp new models fall on the low side. The predictor's edge over $\theta = 0.25$ on the new families is +0.0014 [$-$0.0027, +0.0053], and on OLMo-3.1 the constant does better.

$\tself$ \emph{and} $\trho$\emph{.} On the 108 new-family cells $\tself$ gains +0.0064 and is significantly below majority in 4 cells, against +0.0068 (2) for the predictor and +0.0054 (17) for $\theta = 0.25$ (full cells; Appendix Q.6); on Qwen2.5-72B it gains $-0.0011$ with no cell significantly below. Under the ten-label protocol on all 117 held-out cells (the 108 newer-family cells plus Qwen2.5-72B), $\trho(10)$ gains +0.0077 and leads the ten-label grid by +0.0064 [+0.0036, +0.0095] and $\tself$ by +0.0019 [+0.0003, +0.0046] (Appendix Q.4). Without Mistral-Small (99 new-family cells), $\tself$ gains +0.0016 [$-$0.0001, +0.0037] (4 cells significantly below majority), $\theta = 0.25$ $-0.0001$ (17), the predictor +0.0021 [+0.0002, +0.0041] (2) and $\trho(10)$ +0.0023 [+0.0005, +0.0047] (4), against an oracle gain of +0.0105; the counts of cells significantly below majority are unchanged from the 108-cell results.

\section{Further Related Work and Discussion}

\textbf{F-optimal decisions beyond classification.} F-optimal decisions are also studied for sequence labelling \citep{jansche2007meu} and ranked-list truncation \citep{arampatzis2009stop}.

\textbf{Single-answer thresholds.} Calibrating a whole answer from sample agreement \citep{lyu2025calibrating} has no inclusion threshold, and atomic self-consistency \citep{thirukovalluru2024atomic} applies a support threshold to units of long-form text but treats it as a setting to tune. Methods that predict or stop sampling \citep{aggarwal2023adaptive,li2024escape} also concern a single answer.

\textbf{Intersection and union.} That intersection-like combination raises precision and union-like raises recall is long established \citep{marquez1998voting,florian2003ner,verma2023comparing}.

\textbf{Agreement-based scores.} \citet{huang2024calibrating} calibrate long-form generations from self-consistency. SelfCheckGPT \citep{manakul2023selfcheckgpt} and semantic entropy \citep{kuhn2023semantic,farquhar2024semantic} score answers by agreement across samples. Like the methods of \S8, they target one confidence score per answer.

\textbf{Tuning and confidence.} \citeauthor{lyu2025calibrating}'s \citeyearpar{lyu2025calibrating} tuning observation is consistent with ours; \citet{sanzguerrero2026overconfident} report that tuning harms the calibration of elicited confidence, a different score from ours. Concurrently, \citet{sumit2026temperature} find that self-training shifts confidence temperature rather than knowledge.

\textbf{Thresholds in self-annotation; selecting one sample.} Entity-level self-consistency scores are also thresholded when LLMs self-annotate data for NER, with the threshold treated as a tuned hyperparameter \citep{xie2024selfimproving}. Universal self-consistency \citep{chen2023universal} and ThinkTwice \citep{zubillaga2026greedy} instead select one whole sample by consensus; Appendix H compares such selectors with thresholding.

\textbf{Conformal sets.} Conformal sets built from sampled answers \citep{quach2024conformal,su2024api} concern coverage of a single correct answer.

\textbf{Label-free estimation.} Estimating accuracy without labels from agreement goes back to \citet{dawid1979em} and \citet{platanios2014unlabeled}. Under distribution shift, accuracy is predicted from confidence or agreement statistics fit on labelled source data \citep{guillory2021predicting,deng2021labels,garg2022leveraging,baek2022agreement}. For LLMs, it is predicted from confidence features across tasks \citep{fu2023estimating}, and a calibration temperature for an unseen task can be predicted without its labels \citep{shen2024thermometer}. Our learned predictor (Appendix Q.2) follows the same recipe, fit on labelled cells and applied to an unlabelled one, for a different target: the $\Fone$-optimal inclusion threshold, with features chosen by the mechanism of \S4. $\tself$ and $\trho$ need no such fit, because the overconfidence scale cancels from the optimal threshold (Proposition 1).

\textbf{Why sample frequency and not likelihood.} Token probabilities or verbalized confidence could score each candidate instead. We study frequency because it is the score self-consistency already computes, it needs no access to logits, and it applies unchanged to any model that can be sampled. Token probabilities and verbalized confidence are themselves miscalibrated, especially after instruction tuning \citep{kadavath2022know,tian2023just,xiong2024express}, so they would need the same correction rather than remove the need for it.

\textbf{Which rule to use.} With a working extractor (disagreement at or below the median, 0.817), majority voting without moving $\theta$ is enough, and for a sharp model a single output is as good; the disagreement statistic identifies these cases without labels. With a struggling extractor and no labels, $\tself$ sets $\theta$ with no parameter; the learned predictor and the constant $\theta = 0.25$ are close to it on average in our setup, but $\tself$ follows changes of temperature and sample count that leave a constant stale (Appendix Q.6). With gold counts for about ten inputs, use $\trho$, especially when the model over-produces. With twenty-five or more labelled examples a grid search is a simple alternative; on our grid $\trho(25)$ still leads it (+0.0077 [+0.0051, +0.0099]), and on BC5CDR, OA-Mine, CUAD and PII the two tie (Appendix Q.4).

\clearpage\setcounter{table}{3}

\begin{table}[p]
\caption{Reliability of sample frequency as a predictor of correctness, pooled over models within each task family. ``gap'' is \% correct minus mean $f$; negative means overconfident.}
\centering\small
\begin{tabular}{lrrrrr}
\toprule
Family & bin & candidates & mean $f$ & \% correct & gap \\
\midrule
Multi-label & 0.0--0.1 & 18578 & 0.050 & 0.057 & +0.007 \\
 & 0.1--0.2 & 13067 & 0.119 & 0.083 & -0.036 \\
 & 0.2--0.3 & 6129 & 0.222 & 0.114 & -0.108 \\
 & 0.3--0.4 & 3987 & 0.323 & 0.137 & -0.186 \\
 & 0.4--0.5 & 2978 & 0.423 & 0.144 & -0.279 \\
 & 0.5--0.6 & 2321 & 0.523 & 0.166 & -0.357 \\
 & 0.6--0.7 & 1951 & 0.624 & 0.183 & -0.441 \\
 & 0.7--0.8 & 1736 & 0.725 & 0.202 & -0.523 \\
 & 0.8--0.9 & 1722 & 0.825 & 0.233 & -0.592 \\
 & 0.9--1.0 & 5668 & 0.976 & 0.379 & -0.597 \\
\textit{ECE 0.169} & & & & & \\
\midrule
NER (English) & 0.0--0.1 & 191106 & 0.050 & 0.020 & -0.030 \\
 & 0.1--0.2 & 74397 & 0.117 & 0.064 & -0.053 \\
 & 0.2--0.3 & 27737 & 0.221 & 0.114 & -0.107 \\
 & 0.3--0.4 & 15813 & 0.322 & 0.166 & -0.156 \\
 & 0.4--0.5 & 10644 & 0.423 & 0.205 & -0.218 \\
 & 0.5--0.6 & 7967 & 0.523 & 0.252 & -0.271 \\
 & 0.6--0.7 & 6234 & 0.624 & 0.309 & -0.315 \\
 & 0.7--0.8 & 5434 & 0.724 & 0.370 & -0.354 \\
 & 0.8--0.9 & 5028 & 0.824 & 0.409 & -0.415 \\
 & 0.9--1.0 & 15276 & 0.976 & 0.593 & -0.383 \\
\textit{ECE 0.087} & & & & & \\
\midrule
NER (4 languages) & 0.0--0.1 & 77764 & 0.050 & 0.036 & -0.014 \\
 & 0.1--0.2 & 36587 & 0.118 & 0.101 & -0.017 \\
 & 0.2--0.3 & 15635 & 0.222 & 0.169 & -0.053 \\
 & 0.3--0.4 & 9757 & 0.323 & 0.219 & -0.103 \\
 & 0.4--0.5 & 7276 & 0.423 & 0.277 & -0.146 \\
 & 0.5--0.6 & 5901 & 0.524 & 0.313 & -0.211 \\
 & 0.6--0.7 & 5089 & 0.624 & 0.375 & -0.249 \\
 & 0.7--0.8 & 4773 & 0.725 & 0.418 & -0.307 \\
 & 0.8--0.9 & 4972 & 0.826 & 0.476 & -0.349 \\
 & 0.9--1.0 & 21620 & 0.982 & 0.703 & -0.279 \\
\textit{ECE 0.086} & & & & & \\
\midrule
Relation triples & 0.0--0.1 & 34120 & 0.050 & 0.025 & -0.025 \\
 & 0.1--0.2 & 13148 & 0.116 & 0.065 & -0.051 \\
 & 0.2--0.3 & 4321 & 0.220 & 0.114 & -0.106 \\
 & 0.3--0.4 & 2139 & 0.322 & 0.149 & -0.173 \\
 & 0.4--0.5 & 1376 & 0.421 & 0.182 & -0.239 \\
 & 0.5--0.6 & 971 & 0.522 & 0.237 & -0.286 \\
 & 0.6--0.7 & 717 & 0.626 & 0.305 & -0.320 \\
 & 0.7--0.8 & 524 & 0.724 & 0.323 & -0.401 \\
 & 0.8--0.9 & 438 & 0.823 & 0.393 & -0.430 \\
 & 0.9--1.0 & 1104 & 0.970 & 0.418 & -0.552 \\
\textit{ECE 0.071} & & & & & \\
\midrule
Keyphrase & 0.0--0.1 & 199291 & 0.050 & 0.042 & -0.008 \\
 & 0.1--0.2 & 91001 & 0.118 & 0.120 & +0.002 \\
 & 0.2--0.3 & 39039 & 0.222 & 0.199 & -0.022 \\
 & 0.3--0.4 & 24622 & 0.323 & 0.269 & -0.053 \\
 & 0.4--0.5 & 17596 & 0.423 & 0.325 & -0.099 \\
 & 0.5--0.6 & 13693 & 0.523 & 0.367 & -0.157 \\
 & 0.6--0.7 & 11362 & 0.625 & 0.407 & -0.217 \\
 & 0.7--0.8 & 9979 & 0.725 & 0.450 & -0.275 \\
 & 0.8--0.9 & 9291 & 0.825 & 0.495 & -0.330 \\
 & 0.9--1.0 & 23898 & 0.969 & 0.608 & -0.360 \\
\textit{ECE 0.056} & & & & & \\
\bottomrule
\end{tabular}
\label{tab:t4}
\end{table}
\clearpage

\begin{table}[p]
\caption{Compute-matched comparison: a model at $k = 20$ against the next size up at $k = 1$, with FLOPs counted from measured token lengths.}
\centering\small
\begin{tabular}{llrrrrl}
\toprule
Dataset & Smaller model & \multicolumn{2}{c}{smaller, $k{=}20$} & \multicolumn{2}{c}{next size, $k{=}1$} & Cheaper \\
\cmidrule(lr){3-4}\cmidrule(lr){5-6}
 & & $F_1$ & TFLOPs & $F_1$ & TFLOPs & \& better \\
\midrule
CoNLL & 0.5b & 0.371 & 1.1 & 0.386 & 0.8 & scale \\
Few-NERD & 0.5b & 0.036 & 0.9 & 0.156 & 0.9 & scale \\
CoNLL & 1.5b & 0.434 & 2.4 & 0.540 & 1.6 & scale \\
Few-NERD & 1.5b & 0.178 & 3.2 & 0.214 & 1.7 & scale \\
CoNLL & 3b & 0.554 & 4.6 & 0.649 & 3.8 & scale \\
Few-NERD & 3b & 0.204 & 5.4 & 0.370 & 4.1 & scale \\
CoNLL & 7b & 0.670 & 11.8 & 0.744 & 8.1 & scale \\
Few-NERD & 7b & 0.364 & 14.4 & 0.336 & 8.3 & sample \\
\bottomrule
\end{tabular}
\label{tab:t5}
\end{table}

\begin{table}[p]
\caption{How many labelled examples it takes to choose $\theta$. Mean held-out $F_1$ over NER cells, 40 resamples per budget.}
\centering\small
\begin{tabular}{rrrr}
\toprule
Labelled examples & $\theta = \frac{1}{2}$ & grid search & Eq.~(1) \\
\midrule
10 & 0.397 & 0.416 & 0.402 \\
25 & 0.397 & 0.426 & 0.416 \\
50 & 0.397 & 0.432 & 0.426 \\
100 & 0.398 & 0.435 & 0.433 \\
200 & 0.399 & 0.438 & 0.436 \\
400 & 0.396 & 0.436 & 0.433 \\
\bottomrule
\end{tabular}
\label{tab:t6}
\end{table}

\begin{table}[p]
\caption{Equation (1) broken down by kind of set-valued output. ``naive MAE'' is the error of the simpler rule $\theta^* = F_1^*/2$, which assumes a sample frequency is a calibrated probability of correctness.}
\centering\small
\begin{tabular}{lrrrrrrr}
\toprule
Task family & $n$ & corr & MAE & slope & naive MAE & $\theta^* < \frac{1}{2}$ & median gain \\
\midrule
NER (English) & 54 & 0.970 & 0.020 & 1.109 & 0.175 & 42/54 & +0.029 \\
NER (4 languages) & 111 & 0.869 & 0.047 & 1.176 & 0.177 & 81/111 & +0.019 \\
Relation triples & 26 & 0.751 & 0.028 & 1.227 & 0.141 & 23/26 & +0.080 \\
Multi-label & 26 & 0.832 & 0.024 & 1.300 & 0.275 & 17/26 & +0.011 \\
Keyphrase & 29 & 0.676 & 0.020 & 0.943 & 0.054 & 29/29 & +0.065 \\
\midrule
All & 246 & 0.913 & 0.034 & & 0.169 & & \\
\bottomrule
\end{tabular}
\label{tab:t7}
\end{table}
\clearpage

\begin{table}[p]
\caption{Constrained against unconstrained decoding, same examples and seeds. FC is format compliance. The JSON-50 rows showing FC $= 0.00$ beside $F_1 = 1.000$ are not a contradiction: a 50-field object does not fit the token budget, so no individual sample parses to completion and FC --- which requires every aggregated sample to parse --- is zero, while the field-wise majority still reassembles every gold field from the partial samples. It is a measurement of the token cap, not of the model, and it is the clearest illustration of why we separate format compliance from accuracy.}
\centering
\small
\begin{tabular}{llrrrrrr}
\toprule
Dataset & Model & $k$ & FC uncon. & FC con. & uncon. & con. & $\Delta$ (95\% CI) \\
\midrule
CoNLL & 0.5B & 1 & 1.00 & 1.00 & 0.237 & 0.226 & -0.011 [-0.031, 0.008] \\
CoNLL & 0.5B & 5 & 1.00 & 1.00 & 0.347 & 0.342 & -0.005 [-0.028, 0.014] \\
CoNLL & 0.5B & 20 & 1.00 & 1.00 & 0.371 & 0.371 & +0.001 [-0.026, 0.032] \\
CoNLL & 1.5B & 1 & 0.93 & 1.00 & 0.386 & 0.382 & -0.004 [-0.042, 0.035] \\
CoNLL & 1.5B & 5 & 0.79 & 1.00 & 0.414 & 0.431 & +0.017 [-0.012, 0.046] \\
CoNLL & 1.5B & 20 & 0.57 & 1.00 & 0.434 & 0.464 & +0.030 [-0.001, 0.069] \\
CoNLL & 3B & 1 & 1.00 & 1.00 & 0.540 & 0.506 & -0.034 [-0.064, -0.004] \\
CoNLL & 3B & 5 & 1.00 & 1.00 & 0.557 & 0.531 & -0.026 [-0.051, -0.001] \\
CoNLL & 3B & 20 & 1.00 & 1.00 & 0.554 & 0.546 & -0.008 [-0.036, 0.021] \\
CoNLL & 7B & 1 & 1.00 & 1.00 & 0.649 & 0.650 & +0.001 [-0.014, 0.016] \\
CoNLL & 7B & 5 & 1.00 & 1.00 & 0.671 & 0.657 & -0.014 [-0.028, -0.000] \\
CoNLL & 7B & 20 & 1.00 & 1.00 & 0.670 & 0.666 & -0.004 [-0.015, 0.007] \\
CoNLL & 14B & 1 & 1.00 & 1.00 & 0.744 & 0.732 & -0.012 [-0.030, 0.004] \\
CoNLL & 14B & 5 & 1.00 & 1.00 & 0.743 & 0.735 & -0.008 [-0.024, 0.006] \\
CoNLL & 14B & 20 & 1.00 & 1.00 & 0.747 & 0.738 & -0.009 [-0.023, 0.004] \\
Few-NERD & 0.5B & 1 & 1.00 & 1.00 & 0.058 & 0.073 & +0.015 [-0.003, 0.032] \\
Few-NERD & 0.5B & 5 & 1.00 & 0.99 & 0.047 & 0.049 & +0.002 [-0.015, 0.022] \\
Few-NERD & 0.5B & 20 & 0.99 & 0.99 & 0.036 & 0.026 & -0.011 [-0.020, -0.003] \\
Few-NERD & 1.5B & 1 & 1.00 & 1.00 & 0.156 & 0.163 & +0.007 [-0.004, 0.018] \\
Few-NERD & 1.5B & 5 & 0.99 & 1.00 & 0.169 & 0.173 & +0.004 [-0.005, 0.013] \\
Few-NERD & 1.5B & 20 & 0.97 & 1.00 & 0.178 & 0.176 & -0.002 [-0.013, 0.008] \\
Few-NERD & 3B & 1 & 1.00 & 1.00 & 0.214 & 0.219 & +0.005 [-0.021, 0.034] \\
Few-NERD & 3B & 5 & 1.00 & 1.00 & 0.212 & 0.227 & +0.015 [-0.012, 0.041] \\
Few-NERD & 3B & 20 & 0.99 & 1.00 & 0.204 & 0.216 & +0.013 [-0.009, 0.035] \\
Few-NERD & 7B & 1 & 1.00 & 1.00 & 0.370 & 0.368 & -0.002 [-0.012, 0.007] \\
Few-NERD & 7B & 5 & 1.00 & 1.00 & 0.375 & 0.371 & -0.003 [-0.013, 0.006] \\
Few-NERD & 7B & 20 & 1.00 & 1.00 & 0.364 & 0.368 & +0.004 [-0.004, 0.012] \\
Few-NERD & 14B & 1 & 1.00 & 1.00 & 0.336 & 0.295 & -0.041 [-0.065, -0.020] \\
Few-NERD & 14B & 5 & 1.00 & 1.00 & 0.323 & 0.301 & -0.022 [-0.042, -0.004] \\
Few-NERD & 14B & 20 & 1.00 & 1.00 & 0.320 & 0.292 & -0.028 [-0.045, -0.012] \\
\bottomrule
\end{tabular}
\label{tab:t8}
\end{table}
\clearpage

\begin{table}[p]
\centering
Table~\ref{tab:t8} (continued)\par\vspace{4pt}
\small
\begin{tabular}{llrrrrrr}
\toprule
Dataset & Model & $k$ & FC uncon. & FC con. & uncon. & con. & $\Delta$ (95\% CI) \\
\midrule
JSON-10 & 0.5B & 1 & 1.00 & 1.00 & 0.995 & 0.994 & -0.000 [-0.001, 0.000] \\
JSON-10 & 0.5B & 5 & 1.00 & 1.00 & 0.999 & 0.999 & -0.000 [-0.001, 0.000] \\
JSON-10 & 0.5B & 20 & 1.00 & 1.00 & 1.000 & 1.000 & -0.000 [-0.001, 0.000] \\
JSON-10 & 1.5B & 1 & 1.00 & 1.00 & 1.000 & 1.000 & +0.000 [0.000, 0.000] \\
JSON-10 & 1.5B & 5 & 1.00 & 1.00 & 1.000 & 1.000 & +0.000 [0.000, 0.000] \\
JSON-10 & 1.5B & 20 & 1.00 & 1.00 & 1.000 & 1.000 & +0.000 [0.000, 0.000] \\
JSON-10 & 3B & 1 & 1.00 & 1.00 & 1.000 & 1.000 & +0.000 [0.000, 0.000] \\
JSON-10 & 3B & 5 & 1.00 & 1.00 & 1.000 & 1.000 & +0.000 [0.000, 0.000] \\
JSON-10 & 3B & 20 & 1.00 & 1.00 & 1.000 & 1.000 & +0.000 [0.000, 0.000] \\
JSON-10 & 7B & 1 & 1.00 & 1.00 & 1.000 & 1.000 & +0.000 [0.000, 0.000] \\
JSON-10 & 7B & 5 & 1.00 & 1.00 & 1.000 & 1.000 & +0.000 [0.000, 0.000] \\
JSON-10 & 7B & 20 & 1.00 & 1.00 & 1.000 & 1.000 & +0.000 [0.000, 0.000] \\
JSON-10 & 14B & 1 & 1.00 & 1.00 & 1.000 & 1.000 & +0.000 [0.000, 0.000] \\
JSON-10 & 14B & 5 & 1.00 & 1.00 & 1.000 & 1.000 & +0.000 [0.000, 0.000] \\
JSON-10 & 14B & 20 & 1.00 & 1.00 & 1.000 & 1.000 & +0.000 [0.000, 0.000] \\
JSON-50 & 0.5B & 1 & 0.00 & 0.00 & 0.000 & 0.000 & +0.000 [0.000, 0.000] \\
JSON-50 & 0.5B & 5 & 0.00 & 0.00 & 0.000 & 0.000 & +0.000 [0.000, 0.000] \\
JSON-50 & 0.5B & 20 & 0.00 & 0.00 & 0.000 & 0.000 & +0.000 [0.000, 0.000] \\
JSON-50 & 1.5B & 1 & 0.31 & 0.33 & 0.473 & 0.498 & +0.034 [0.015, 0.058] \\
JSON-50 & 1.5B & 5 & 0.00 & 0.00 & 1.000 & 1.000 & +0.000 [0.000, 0.000] \\
JSON-50 & 1.5B & 20 & 0.00 & 0.00 & 1.000 & 1.000 & +0.000 [0.000, 0.000] \\
JSON-50 & 3B & 1 & 1.00 & 1.00 & 1.000 & 1.000 & +0.000 [0.000, 0.000] \\
JSON-50 & 3B & 5 & 1.00 & 1.00 & 1.000 & 1.000 & +0.000 [0.000, 0.000] \\
JSON-50 & 3B & 20 & 1.00 & 1.00 & 1.000 & 1.000 & +0.000 [0.000, 0.000] \\
JSON-50 & 7B & 1 & 1.00 & 1.00 & 1.000 & 1.000 & +0.000 [0.000, 0.000] \\
JSON-50 & 7B & 5 & 1.00 & 1.00 & 1.000 & 1.000 & +0.000 [0.000, 0.000] \\
JSON-50 & 7B & 20 & 1.00 & 1.00 & 1.000 & 1.000 & +0.000 [0.000, 0.000] \\
JSON-50 & 14B & 1 & 1.00 & 1.00 & 1.000 & 1.000 & +0.000 [0.000, 0.000] \\
JSON-50 & 14B & 5 & 0.98 & 0.97 & 1.000 & 1.000 & +0.000 [0.000, 0.000] \\
JSON-50 & 14B & 20 & 0.66 & 0.64 & 1.000 & 1.000 & +0.000 [0.000, 0.000] \\
\bottomrule
\end{tabular}
\label{tab:t8c}
\end{table}
\clearpage

\begin{table}[p]
\caption{Held-out threshold transfer.}
\centering
\small
\begin{tabular}{llrrrrr}
\toprule
Dataset & Model & $\theta{=}\frac{1}{2}$ & dev-chosen & theory & oracle & $\Delta$ (theory) \\
\midrule
CoNLL & Qwen2.5-0.5B it & 0.351 & 0.377 & 0.371 & 0.385 & +0.021 \\
CoNLL & Qwen2.5-1.5B it & 0.434 & 0.450 & 0.453 & 0.458 & +0.019 \\
CoNLL & Qwen2.5-3B it & 0.556 & 0.551 & 0.537 & 0.560 & -0.018 \\
CoNLL & Qwen2.5-7B it & 0.668 & 0.668 & 0.671 & 0.676 & +0.002 \\
CoNLL & Qwen2.5-14B it & 0.743 & 0.740 & 0.744 & 0.748 & +0.001 \\
CoNLL & Qwen2.5-0.5B base & 0.364 & 0.356 & 0.291 & 0.367 & -0.073 \\
CoNLL & Qwen2.5-7B base & 0.645 & 0.652 & 0.645 & 0.661 & -0.000 \\
CoNLL & Qwen2.5-14B base & 0.656 & 0.720 & 0.711 & 0.720 & +0.055 \\
CoNLL & OLMo-2-7B base & 0.462 & 0.492 & 0.498 & 0.508 & +0.036 \\
CoNLL & OLMo-2-7B it & 0.508 & 0.566 & 0.562 & 0.577 & +0.054 \\
CoNLL & Phi-3.5-mini it & 0.452 & 0.515 & 0.498 & 0.515 & +0.046 \\
CoNLL & Mistral-7B it & 0.463 & 0.487 & 0.483 & 0.490 & +0.020 \\
CoNLL & Falcon3-3B base & 0.345 & 0.340 & 0.332 & 0.357 & -0.013 \\
CoNLL & Falcon3-3B it & 0.333 & 0.348 & 0.344 & 0.350 & +0.012 \\
CoNLL & Falcon3-7B base & 0.446 & 0.444 & 0.441 & 0.462 & -0.005 \\
CoNLL & Falcon3-7B it & 0.588 & 0.595 & 0.605 & 0.608 & +0.017 \\
CoNLL & Granite-3.1-2B base & 0.334 & 0.328 & 0.326 & 0.341 & -0.007 \\
CoNLL & Granite-3.1-2B it & 0.539 & 0.561 & 0.548 & 0.568 & +0.009 \\
CoNLL & Granite-3.1-8B base & 0.544 & 0.532 & 0.542 & 0.550 & -0.002 \\
CoNLL & Granite-3.1-8B it & 0.673 & 0.674 & 0.675 & 0.679 & +0.002 \\
CoNLL & Mistral-7B base & 0.465 & 0.459 & 0.459 & 0.470 & -0.005 \\
CoNLL & OLMo-2-13B base & 0.645 & 0.657 & 0.645 & 0.657 & +0.000 \\
CoNLL & Qwen2.5-1.5B base & 0.488 & 0.497 & 0.495 & 0.502 & +0.008 \\
CoNLL & Qwen2.5-3B base & 0.585 & 0.604 & 0.601 & 0.605 & +0.017 \\
CoNLL & SmolLM2-1.7B base & 0.252 & 0.243 & 0.244 & 0.253 & -0.008 \\
CoNLL & SmolLM2-1.7B it & 0.106 & 0.153 & 0.134 & 0.156 & +0.028 \\
CoNLL & SmolLM2-360M base & 0.178 & 0.188 & 0.186 & 0.194 & +0.008 \\
CoNLL & SmolLM2-360M it & 0.039 & 0.102 & 0.060 & 0.105 & +0.021 \\
Few-NERD & Qwen2.5-0.5B it & 0.039 & 0.111 & 0.076 & 0.113 & +0.038 \\
Few-NERD & Qwen2.5-1.5B it & 0.179 & 0.201 & 0.190 & 0.208 & +0.011 \\
Few-NERD & Qwen2.5-3B it & 0.204 & 0.255 & 0.248 & 0.261 & +0.044 \\
Few-NERD & Qwen2.5-7B it & 0.364 & 0.386 & 0.390 & 0.397 & +0.026 \\
Few-NERD & Qwen2.5-14B it & 0.327 & 0.390 & 0.393 & 0.394 & +0.066 \\
Few-NERD & Qwen2.5-0.5B base & 0.050 & 0.101 & 0.077 & 0.103 & +0.027 \\
Few-NERD & Qwen2.5-7B base & 0.313 & 0.409 & 0.412 & 0.415 & +0.099 \\
Few-NERD & Qwen2.5-14B base & 0.401 & 0.459 & 0.451 & 0.460 & +0.051 \\
Few-NERD & OLMo-2-7B base & 0.149 & 0.204 & 0.204 & 0.211 & +0.055 \\
Few-NERD & Phi-3.5-mini it & 0.351 & 0.348 & 0.348 & 0.357 & -0.003 \\
Few-NERD & Mistral-7B it & 0.364 & 0.359 & 0.363 & 0.372 & -0.001 \\
Few-NERD & Falcon3-3B base & 0.188 & 0.265 & 0.265 & 0.269 & +0.077 \\
Few-NERD & Falcon3-3B it & 0.200 & 0.205 & 0.201 & 0.215 & +0.001 \\
Few-NERD & Falcon3-7B base & 0.279 & 0.368 & 0.368 & 0.374 & +0.089 \\
Few-NERD & Falcon3-7B it & 0.338 & 0.401 & 0.404 & 0.408 & +0.066 \\
Few-NERD & Granite-3.1-2B base & 0.148 & 0.286 & 0.283 & 0.287 & +0.135 \\
Few-NERD & Granite-3.1-2B it & 0.286 & 0.301 & 0.294 & 0.308 & +0.008 \\
Few-NERD & Granite-3.1-8B base & 0.297 & 0.360 & 0.362 & 0.371 & +0.065 \\
Few-NERD & Granite-3.1-8B it & 0.404 & 0.404 & 0.406 & 0.410 & +0.003 \\
Few-NERD & Mistral-7B base & 0.237 & 0.351 & 0.355 & 0.361 & +0.118 \\
Few-NERD & OLMo-2-13B base & 0.256 & 0.337 & 0.333 & 0.339 & +0.077 \\
Few-NERD & Qwen2.5-1.5B base & 0.123 & 0.170 & 0.165 & 0.178 & +0.043 \\
\bottomrule
\end{tabular}
\label{tab:t9}
\end{table}
\clearpage

\begin{table}[p]
\centering
Table~\ref{tab:t9} (continued)\par\vspace{4pt}
\small
\begin{tabular}{llrrrrr}
\toprule
Dataset & Model & $\theta{=}\frac{1}{2}$ & dev-chosen & theory & oracle & $\Delta$ (theory) \\
\midrule
Few-NERD & Qwen2.5-3B base & 0.198 & 0.284 & 0.281 & 0.288 & +0.083 \\
Few-NERD & SmolLM2-1.7B base & 0.156 & 0.242 & 0.240 & 0.246 & +0.084 \\
Few-NERD & SmolLM2-1.7B it & 0.207 & 0.247 & 0.253 & 0.256 & +0.046 \\
Few-NERD & SmolLM2-360M base & 0.051 & 0.112 & 0.055 & 0.118 & +0.004 \\
CoNLL04 & Qwen2.5-0.5B it & 0.051 & 0.136 & 0.140 & 0.148 & +0.090 \\
GoEmotions & Qwen2.5-0.5B it & 0.120 & 0.115 & 0.102 & 0.122 & -0.018 \\
Inspec & Qwen2.5-0.5B it & 0.147 & 0.365 & 0.354 & 0.365 & +0.208 \\
WikiANN-ar & Qwen2.5-0.5B it & 0.099 & 0.225 & 0.239 & 0.247 & +0.141 \\
WikiANN-de & Qwen2.5-0.5B it & 0.389 & 0.451 & 0.458 & 0.460 & +0.069 \\
WikiANN-es & Qwen2.5-0.5B it & 0.418 & 0.450 & 0.459 & 0.466 & +0.041 \\
WikiANN-zh & Qwen2.5-0.5B it & 0.203 & 0.290 & 0.300 & 0.307 & +0.097 \\
CoNLL04 & Qwen2.5-1.5B it & 0.153 & 0.202 & 0.193 & 0.214 & +0.040 \\
GoEmotions & Qwen2.5-1.5B it & 0.185 & 0.230 & 0.220 & 0.231 & +0.035 \\
Inspec & Qwen2.5-1.5B it & 0.398 & 0.433 & 0.431 & 0.436 & +0.033 \\
WikiANN-ar & Qwen2.5-1.5B it & 0.255 & 0.331 & 0.336 & 0.341 & +0.081 \\
WikiANN-de & Qwen2.5-1.5B it & 0.364 & 0.462 & 0.462 & 0.467 & +0.098 \\
WikiANN-es & Qwen2.5-1.5B it & 0.330 & 0.491 & 0.472 & 0.504 & +0.142 \\
WikiANN-zh & Qwen2.5-1.5B it & 0.210 & 0.368 & 0.359 & 0.374 & +0.148 \\
CoNLL04 & Qwen2.5-3B it & 0.114 & 0.160 & 0.152 & 0.183 & +0.038 \\
GoEmotions & Qwen2.5-3B it & 0.295 & 0.286 & 0.285 & 0.305 & -0.010 \\
Inspec & Qwen2.5-3B it & 0.442 & 0.446 & 0.446 & 0.448 & +0.004 \\
WikiANN-ar & Qwen2.5-3B it & 0.487 & 0.476 & 0.474 & 0.492 & -0.013 \\
WikiANN-de & Qwen2.5-3B it & 0.607 & 0.597 & 0.601 & 0.609 & -0.006 \\
WikiANN-es & Qwen2.5-3B it & 0.649 & 0.653 & 0.645 & 0.657 & -0.004 \\
WikiANN-zh & Qwen2.5-3B it & 0.543 & 0.543 & 0.543 & 0.554 & +0.000 \\
CoNLL04 & Qwen2.5-7B it & 0.204 & 0.218 & 0.204 & 0.227 & +0.001 \\
GoEmotions & Qwen2.5-7B it & 0.340 & 0.349 & 0.335 & 0.352 & -0.005 \\
Inspec & Qwen2.5-7B it & 0.438 & 0.444 & 0.438 & 0.445 & -0.000 \\
WikiANN-ar & Qwen2.5-7B it & 0.490 & 0.486 & 0.484 & 0.495 & -0.006 \\
WikiANN-de & Qwen2.5-7B it & 0.619 & 0.622 & 0.629 & 0.640 & +0.010 \\
WikiANN-es & Qwen2.5-7B it & 0.704 & 0.701 & 0.699 & 0.708 & -0.005 \\
WikiANN-zh & Qwen2.5-7B it & 0.487 & 0.479 & 0.481 & 0.494 & -0.006 \\
CoNLL04 & Qwen2.5-14B it & 0.125 & 0.182 & 0.183 & 0.195 & +0.057 \\
GoEmotions & Qwen2.5-14B it & 0.353 & 0.350 & 0.352 & 0.358 & -0.001 \\
Inspec & Qwen2.5-14B it & 0.437 & 0.442 & 0.444 & 0.447 & +0.007 \\
WikiANN-ar & Qwen2.5-14B it & 0.587 & 0.604 & 0.605 & 0.610 & +0.018 \\
WikiANN-de & Qwen2.5-14B it & 0.686 & 0.696 & 0.697 & 0.702 & +0.011 \\
WikiANN-es & Qwen2.5-14B it & 0.674 & 0.681 & 0.679 & 0.685 & +0.005 \\
WikiANN-zh & Qwen2.5-14B it & 0.527 & 0.519 & 0.524 & 0.531 & -0.003 \\
GoEmotions & Qwen2.5-0.5B base & 0.063 & 0.126 & 0.140 & 0.150 & +0.078 \\
Inspec & Qwen2.5-0.5B base & 0.159 & 0.344 & 0.329 & 0.349 & +0.171 \\
WikiANN-ar & Qwen2.5-0.5B base & 0.294 & 0.381 & 0.377 & 0.388 & +0.083 \\
WikiANN-de & Qwen2.5-0.5B base & 0.232 & 0.366 & 0.362 & 0.368 & +0.130 \\
WikiANN-es & Qwen2.5-0.5B base & 0.355 & 0.398 & 0.400 & 0.414 & +0.045 \\
WikiANN-zh & Qwen2.5-0.5B base & 0.317 & 0.354 & 0.349 & 0.374 & +0.033 \\
CoNLL04 & Qwen2.5-7B base & 0.195 & 0.278 & 0.280 & 0.295 & +0.085 \\
GoEmotions & Qwen2.5-7B base & 0.343 & 0.341 & 0.340 & 0.350 & -0.003 \\
Inspec & Qwen2.5-7B base & 0.441 & 0.480 & 0.480 & 0.481 & +0.039 \\
WikiANN-ar & Qwen2.5-7B base & 0.649 & 0.658 & 0.657 & 0.667 & +0.008 \\
WikiANN-de & Qwen2.5-7B base & 0.711 & 0.726 & 0.713 & 0.726 & +0.002 \\
\bottomrule
\end{tabular}
\label{tab:t9c1}
\end{table}
\clearpage

\begin{table}[p]
\centering
Table~\ref{tab:t9} (continued)\par\vspace{4pt}
\small
\begin{tabular}{llrrrrr}
\toprule
Dataset & Model & $\theta{=}\frac{1}{2}$ & dev-chosen & theory & oracle & $\Delta$ (theory) \\
\midrule
WikiANN-es & Qwen2.5-7B base & 0.740 & 0.733 & 0.735 & 0.744 & -0.005 \\
WikiANN-zh & Qwen2.5-7B base & 0.571 & 0.567 & 0.554 & 0.588 & -0.017 \\
CoNLL04 & Qwen2.5-14B base & 0.218 & 0.325 & 0.321 & 0.340 & +0.103 \\
GoEmotions & Qwen2.5-14B base & 0.361 & 0.350 & 0.357 & 0.368 & -0.004 \\
Inspec & Qwen2.5-14B base & 0.463 & 0.488 & 0.488 & 0.491 & +0.025 \\
WikiANN-ar & Qwen2.5-14B base & 0.567 & 0.569 & 0.572 & 0.586 & +0.005 \\
WikiANN-de & Qwen2.5-14B base & 0.687 & 0.688 & 0.696 & 0.701 & +0.009 \\
WikiANN-es & Qwen2.5-14B base & 0.744 & 0.754 & 0.754 & 0.761 & +0.010 \\
WikiANN-zh & Qwen2.5-14B base & 0.565 & 0.558 & 0.561 & 0.570 & -0.004 \\
CoNLL04 & OLMo-2-7B base & 0.107 & 0.180 & 0.187 & 0.220 & +0.080 \\
GoEmotions & OLMo-2-7B base & 0.329 & 0.363 & 0.360 & 0.363 & +0.032 \\
Inspec & OLMo-2-7B base & 0.222 & 0.334 & 0.304 & 0.336 & +0.082 \\
WikiANN-ar & OLMo-2-7B base & 0.232 & 0.375 & 0.375 & 0.376 & +0.143 \\
WikiANN-de & OLMo-2-7B base & 0.582 & 0.613 & 0.606 & 0.623 & +0.023 \\
WikiANN-es & OLMo-2-7B base & 0.550 & 0.623 & 0.625 & 0.643 & +0.075 \\
WikiANN-zh & OLMo-2-7B base & 0.452 & 0.459 & 0.465 & 0.474 & +0.013 \\
CoNLL04 & OLMo-2-7B it & 0.022 & 0.140 & 0.156 & 0.156 & +0.135 \\
GoEmotions & OLMo-2-7B it & 0.341 & 0.338 & 0.338 & 0.350 & -0.003 \\
Inspec & OLMo-2-7B it & 0.463 & 0.461 & 0.461 & 0.465 & -0.002 \\
WikiANN-de & OLMo-2-7B it & 0.303 & 0.450 & 0.462 & 0.462 & +0.159 \\
WikiANN-es & OLMo-2-7B it & 0.299 & 0.449 & 0.448 & 0.461 & +0.149 \\
WikiANN-zh & OLMo-2-7B it & 0.096 & 0.220 & 0.212 & 0.235 & +0.115 \\
CoNLL04 & Phi-3.5-mini it & 0.252 & 0.240 & 0.251 & 0.261 & -0.001 \\
GoEmotions & Phi-3.5-mini it & 0.336 & 0.342 & 0.326 & 0.344 & -0.010 \\
Inspec & Phi-3.5-mini it & 0.443 & 0.447 & 0.448 & 0.450 & +0.005 \\
WikiANN-ar & Phi-3.5-mini it & 0.525 & 0.548 & 0.535 & 0.553 & +0.010 \\
WikiANN-de & Phi-3.5-mini it & 0.631 & 0.684 & 0.668 & 0.684 & +0.037 \\
WikiANN-es & Phi-3.5-mini it & 0.664 & 0.682 & 0.675 & 0.690 & +0.010 \\
WikiANN-zh & Phi-3.5-mini it & 0.526 & 0.530 & 0.536 & 0.544 & +0.010 \\
CoNLL04 & Mistral-7B it & 0.258 & 0.253 & 0.251 & 0.265 & -0.008 \\
GoEmotions & Mistral-7B it & 0.283 & 0.302 & 0.301 & 0.308 & +0.018 \\
Inspec & Mistral-7B it & 0.426 & 0.431 & 0.429 & 0.434 & +0.003 \\
WikiANN-ar & Mistral-7B it & 0.484 & 0.481 & 0.485 & 0.491 & +0.002 \\
WikiANN-de & Mistral-7B it & 0.632 & 0.662 & 0.660 & 0.676 & +0.028 \\
WikiANN-es & Mistral-7B it & 0.696 & 0.700 & 0.701 & 0.706 & +0.005 \\
WikiANN-zh & Mistral-7B it & 0.429 & 0.430 & 0.430 & 0.445 & +0.001 \\
CoNLL04 & Falcon3-3B base & 0.095 & 0.161 & 0.164 & 0.169 & +0.069 \\
GoEmotions & Falcon3-3B base & 0.213 & 0.237 & 0.231 & 0.245 & +0.017 \\
Inspec & Falcon3-3B base & 0.336 & 0.395 & 0.392 & 0.397 & +0.055 \\
WikiANN-ar & Falcon3-3B base & 0.092 & 0.198 & 0.179 & 0.208 & +0.087 \\
WikiANN-de & Falcon3-3B base & 0.535 & 0.548 & 0.545 & 0.564 & +0.010 \\
WikiANN-es & Falcon3-3B base & 0.366 & 0.436 & 0.446 & 0.448 & +0.080 \\
WikiANN-zh & Falcon3-3B base & 0.336 & 0.329 & 0.328 & 0.351 & -0.008 \\
CoNLL04 & Falcon3-3B it & 0.158 & 0.168 & 0.166 & 0.175 & +0.008 \\
GoEmotions & Falcon3-3B it & 0.245 & 0.247 & 0.255 & 0.260 & +0.010 \\
Inspec & Falcon3-3B it & 0.335 & 0.373 & 0.371 & 0.373 & +0.036 \\
WikiANN-ar & Falcon3-3B it & 0.163 & 0.167 & 0.166 & 0.184 & +0.004 \\
WikiANN-de & Falcon3-3B it & 0.460 & 0.462 & 0.463 & 0.473 & +0.002 \\
WikiANN-es & Falcon3-3B it & 0.476 & 0.480 & 0.477 & 0.493 & +0.001 \\
WikiANN-zh & Falcon3-3B it & 0.355 & 0.341 & 0.343 & 0.363 & -0.013 \\
\bottomrule
\end{tabular}
\label{tab:t9c2}
\end{table}
\clearpage

\begin{table}[p]
\centering
Table~\ref{tab:t9} (continued)\par\vspace{4pt}
\small
\begin{tabular}{llrrrrr}
\toprule
Dataset & Model & $\theta{=}\frac{1}{2}$ & dev-chosen & theory & oracle & $\Delta$ (theory) \\
\midrule
CoNLL04 & Falcon3-7B base & 0.171 & 0.267 & 0.251 & 0.267 & +0.080 \\
GoEmotions & Falcon3-7B base & 0.358 & 0.349 & 0.357 & 0.366 & -0.001 \\
Inspec & Falcon3-7B base & 0.315 & 0.408 & 0.399 & 0.410 & +0.084 \\
WikiANN-ar & Falcon3-7B base & 0.401 & 0.421 & 0.422 & 0.436 & +0.021 \\
WikiANN-de & Falcon3-7B base & 0.633 & 0.634 & 0.632 & 0.644 & -0.001 \\
WikiANN-es & Falcon3-7B base & 0.641 & 0.675 & 0.680 & 0.682 & +0.039 \\
WikiANN-zh & Falcon3-7B base & 0.505 & 0.499 & 0.497 & 0.507 & -0.008 \\
CoNLL04 & Falcon3-7B it & 0.246 & 0.322 & 0.317 & 0.336 & +0.071 \\
GoEmotions & Falcon3-7B it & 0.360 & 0.375 & 0.375 & 0.385 & +0.015 \\
Inspec & Falcon3-7B it & 0.334 & 0.403 & 0.398 & 0.404 & +0.064 \\
WikiANN-ar & Falcon3-7B it & 0.323 & 0.332 & 0.328 & 0.347 & +0.005 \\
WikiANN-de & Falcon3-7B it & 0.650 & 0.654 & 0.650 & 0.659 & +0.001 \\
WikiANN-es & Falcon3-7B it & 0.611 & 0.605 & 0.611 & 0.615 & +0.000 \\
WikiANN-zh & Falcon3-7B it & 0.507 & 0.514 & 0.516 & 0.527 & +0.009 \\
CoNLL04 & Granite-3.1-2B base & 0.000 & 0.223 & 0.183 & 0.223 & +0.183 \\
GoEmotions & Granite-3.1-2B base & 0.186 & 0.249 & 0.253 & 0.262 & +0.067 \\
Inspec & Granite-3.1-2B base & 0.324 & 0.430 & 0.430 & 0.430 & +0.105 \\
WikiANN-ar & Granite-3.1-2B base & 0.413 & 0.448 & 0.449 & 0.472 & +0.036 \\
WikiANN-de & Granite-3.1-2B base & 0.625 & 0.646 & 0.655 & 0.663 & +0.030 \\
WikiANN-es & Granite-3.1-2B base & 0.508 & 0.566 & 0.560 & 0.569 & +0.052 \\
WikiANN-zh & Granite-3.1-2B base & 0.303 & 0.463 & 0.455 & 0.468 & +0.152 \\
CoNLL04 & Granite-3.1-2B it & 0.307 & 0.307 & 0.273 & 0.307 & -0.034 \\
GoEmotions & Granite-3.1-2B it & 0.338 & 0.329 & 0.329 & 0.343 & -0.009 \\
Inspec & Granite-3.1-2B it & 0.431 & 0.441 & 0.439 & 0.442 & +0.008 \\
WikiANN-ar & Granite-3.1-2B it & 0.501 & 0.509 & 0.487 & 0.509 & -0.014 \\
WikiANN-de & Granite-3.1-2B it & 0.679 & 0.698 & 0.694 & 0.704 & +0.015 \\
WikiANN-es & Granite-3.1-2B it & 0.686 & 0.688 & 0.685 & 0.695 & -0.002 \\
WikiANN-zh & Granite-3.1-2B it & 0.484 & 0.487 & 0.488 & 0.500 & +0.004 \\
CoNLL04 & Granite-3.1-8B base & 0.248 & 0.301 & 0.299 & 0.316 & +0.051 \\
GoEmotions & Granite-3.1-8B base & 0.326 & 0.344 & 0.346 & 0.365 & +0.020 \\
Inspec & Granite-3.1-8B base & 0.343 & 0.446 & 0.445 & 0.449 & +0.102 \\
WikiANN-ar & Granite-3.1-8B base & 0.557 & 0.556 & 0.548 & 0.562 & -0.009 \\
WikiANN-de & Granite-3.1-8B base & 0.719 & 0.720 & 0.718 & 0.728 & -0.001 \\
WikiANN-es & Granite-3.1-8B base & 0.682 & 0.667 & 0.664 & 0.688 & -0.018 \\
WikiANN-zh & Granite-3.1-8B base & 0.551 & 0.542 & 0.541 & 0.553 & -0.010 \\
CoNLL04 & Granite-3.1-8B it & 0.275 & 0.266 & 0.271 & 0.283 & -0.004 \\
GoEmotions & Granite-3.1-8B it & 0.319 & 0.314 & 0.303 & 0.326 & -0.016 \\
Inspec & Granite-3.1-8B it & 0.439 & 0.446 & 0.446 & 0.449 & +0.006 \\
WikiANN-ar & Granite-3.1-8B it & 0.496 & 0.486 & 0.495 & 0.501 & -0.001 \\
WikiANN-de & Granite-3.1-8B it & 0.709 & 0.715 & 0.712 & 0.720 & +0.002 \\
WikiANN-es & Granite-3.1-8B it & 0.744 & 0.739 & 0.745 & 0.750 & +0.001 \\
WikiANN-zh & Granite-3.1-8B it & 0.547 & 0.543 & 0.550 & 0.561 & +0.004 \\
CoNLL04 & Mistral-7B base & 0.110 & 0.209 & 0.214 & 0.224 & +0.104 \\
GoEmotions & Mistral-7B base & 0.290 & 0.280 & 0.275 & 0.297 & -0.015 \\
Inspec & Mistral-7B base & 0.346 & 0.415 & 0.417 & 0.421 & +0.071 \\
WikiANN-ar & Mistral-7B base & 0.578 & 0.604 & 0.608 & 0.614 & +0.030 \\
WikiANN-de & Mistral-7B base & 0.707 & 0.705 & 0.700 & 0.709 & -0.007 \\
WikiANN-es & Mistral-7B base & 0.613 & 0.665 & 0.671 & 0.676 & +0.058 \\
WikiANN-zh & Mistral-7B base & 0.513 & 0.515 & 0.529 & 0.535 & +0.015 \\
CoNLL04 & OLMo-2-13B base & 0.101 & 0.184 & 0.180 & 0.203 & +0.079 \\
\bottomrule
\end{tabular}
\label{tab:t9c3}
\end{table}
\clearpage

\begin{table}[p]
\centering
Table~\ref{tab:t9} (continued)\par\vspace{4pt}
\small
\begin{tabular}{llrrrrr}
\toprule
Dataset & Model & $\theta{=}\frac{1}{2}$ & dev-chosen & theory & oracle & $\Delta$ (theory) \\
\midrule
GoEmotions & OLMo-2-13B base & 0.300 & 0.323 & 0.327 & 0.327 & +0.026 \\
Inspec & OLMo-2-13B base & 0.307 & 0.406 & 0.406 & 0.407 & +0.098 \\
WikiANN-ar & OLMo-2-13B base & 0.462 & 0.496 & 0.498 & 0.501 & +0.036 \\
WikiANN-de & OLMo-2-13B base & 0.593 & 0.618 & 0.610 & 0.627 & +0.017 \\
WikiANN-es & OLMo-2-13B base & 0.585 & 0.607 & 0.624 & 0.627 & +0.039 \\
WikiANN-zh & OLMo-2-13B base & 0.515 & 0.511 & 0.516 & 0.526 & +0.001 \\
CoNLL04 & OLMo-2-13B it & 0.027 & 0.163 & 0.178 & 0.178 & +0.151 \\
GoEmotions & OLMo-2-13B it & 0.285 & 0.282 & 0.288 & 0.295 & +0.002 \\
Inspec & OLMo-2-13B it & 0.450 & 0.467 & 0.468 & 0.472 & +0.018 \\
CoNLL04 & Qwen2.5-1.5B base & 0.096 & 0.152 & 0.150 & 0.168 & +0.054 \\
GoEmotions & Qwen2.5-1.5B base & 0.229 & 0.223 & 0.213 & 0.236 & -0.015 \\
Inspec & Qwen2.5-1.5B base & 0.311 & 0.422 & 0.419 & 0.422 & +0.108 \\
WikiANN-ar & Qwen2.5-1.5B base & 0.493 & 0.486 & 0.475 & 0.495 & -0.018 \\
WikiANN-de & Qwen2.5-1.5B base & 0.634 & 0.634 & 0.637 & 0.649 & +0.003 \\
WikiANN-es & Qwen2.5-1.5B base & 0.547 & 0.581 & 0.577 & 0.593 & +0.029 \\
WikiANN-zh & Qwen2.5-1.5B base & 0.487 & 0.530 & 0.530 & 0.542 & +0.043 \\
CoNLL04 & Qwen2.5-3B base & 0.139 & 0.243 & 0.237 & 0.243 & +0.098 \\
GoEmotions & Qwen2.5-3B base & 0.295 & 0.269 & 0.293 & 0.302 & -0.002 \\
Inspec & Qwen2.5-3B base & 0.401 & 0.451 & 0.449 & 0.454 & +0.047 \\
WikiANN-ar & Qwen2.5-3B base & 0.510 & 0.500 & 0.494 & 0.518 & -0.017 \\
WikiANN-de & Qwen2.5-3B base & 0.653 & 0.676 & 0.679 & 0.684 & +0.027 \\
WikiANN-es & Qwen2.5-3B base & 0.651 & 0.672 & 0.669 & 0.681 & +0.018 \\
WikiANN-zh & Qwen2.5-3B base & 0.545 & 0.536 & 0.539 & 0.551 & -0.006 \\
CoNLL04 & SmolLM2-1.7B base & 0.040 & 0.134 & 0.122 & 0.142 & +0.082 \\
GoEmotions & SmolLM2-1.7B base & 0.197 & 0.266 & 0.255 & 0.267 & +0.058 \\
Inspec & SmolLM2-1.7B base & 0.201 & 0.349 & 0.344 & 0.349 & +0.143 \\
WikiANN-ar & SmolLM2-1.7B base & 0.277 & 0.348 & 0.345 & 0.360 & +0.069 \\
WikiANN-de & SmolLM2-1.7B base & 0.466 & 0.494 & 0.501 & 0.515 & +0.035 \\
WikiANN-es & SmolLM2-1.7B base & 0.376 & 0.578 & 0.571 & 0.583 & +0.195 \\
WikiANN-zh & SmolLM2-1.7B base & 0.228 & 0.320 & 0.312 & 0.331 & +0.084 \\
CoNLL04 & SmolLM2-1.7B it & 0.028 & 0.103 & 0.105 & 0.115 & +0.077 \\
Inspec & SmolLM2-1.7B it & 0.192 & 0.382 & 0.380 & 0.382 & +0.188 \\
WikiANN-ar & SmolLM2-1.7B it & 0.126 & 0.172 & 0.173 & 0.178 & +0.047 \\
WikiANN-de & SmolLM2-1.7B it & 0.094 & 0.225 & 0.225 & 0.231 & +0.131 \\
WikiANN-es & SmolLM2-1.7B it & 0.274 & 0.314 & 0.314 & 0.314 & +0.040 \\
WikiANN-zh & SmolLM2-1.7B it & 0.157 & 0.176 & 0.176 & 0.181 & +0.020 \\
Inspec & SmolLM2-360M base & 0.110 & 0.298 & 0.258 & 0.298 & +0.148 \\
WikiANN-ar & SmolLM2-360M base & 0.147 & 0.198 & 0.195 & 0.208 & +0.048 \\
WikiANN-de & SmolLM2-360M base & 0.210 & 0.231 & 0.226 & 0.237 & +0.016 \\
WikiANN-es & SmolLM2-360M base & 0.295 & 0.304 & 0.306 & 0.309 & +0.011 \\
WikiANN-zh & SmolLM2-360M base & 0.237 & 0.257 & 0.248 & 0.264 & +0.011 \\
Inspec & SmolLM2-360M it & 0.110 & 0.307 & 0.287 & 0.307 & +0.176 \\
WikiANN-ar & SmolLM2-360M it & 0.157 & 0.158 & 0.148 & 0.165 & -0.010 \\
WikiANN-de & SmolLM2-360M it & 0.166 & 0.169 & 0.178 & 0.197 & +0.012 \\
WikiANN-es & SmolLM2-360M it & 0.057 & 0.149 & 0.152 & 0.157 & +0.096 \\
WikiANN-zh & SmolLM2-360M it & 0.103 & 0.172 & 0.162 & 0.172 & +0.059 \\
\bottomrule
\end{tabular}
\label{tab:t9c4}
\end{table}
\clearpage

\begin{table}[p]
\caption{Threshold stability in the sample budget.}
\centering\small
\setlength{\tabcolsep}{4pt}
\begin{tabular}{llrrrrrrrr}
\toprule
Dataset & Model & \multicolumn{5}{c}{$\theta^*$ measured at $k$} & \multicolumn{3}{c}{$F_1$ at $k{=}60$} \\
\cmidrule(lr){3-7}\cmidrule(lr){8-10}
 & & 5 & 10 & 20 & 40 & 60 & $\theta{=}\frac{1}{2}$ & $\theta$ from $k{=}10$ & oracle \\
\midrule
CoNLL & 1.5B & 0.30 & 0.25 & 0.12 & 0.11 & 0.14 & 0.414 & 0.416 & 0.451 \\
CoNLL & 7B & 0.50 & 0.55 & 0.68 & 0.66 & 0.71 & 0.636 & 0.639 & 0.646 \\
CoNLL & 14B & 0.30 & 0.45 & 0.53 & 0.59 & 0.46 & 0.731 & 0.735 & 0.735 \\
CoNLL & OLMo-2 7B it & 0.30 & 0.25 & 0.23 & 0.29 & 0.28 & 0.431 & 0.547 & 0.552 \\
Few-NERD & 1.5B & 0.30 & 0.25 & 0.28 & 0.14 & 0.17 & 0.164 & 0.194 & 0.212 \\
Few-NERD & 7B & 0.10 & 0.35 & 0.12 & 0.14 & 0.09 & 0.355 & 0.368 & 0.391 \\
Few-NERD & 14B & 0.10 & 0.15 & 0.12 & 0.04 & 0.04 & 0.319 & 0.356 & 0.367 \\
Few-NERD & OLMo-2 7B it & 0.10 & 0.05 & 0.03 & 0.01 & 0.01 & 0.008 & 0.156 & 0.194 \\
CoNLL04 & 7B & 0.30 & 0.25 & 0.23 & 0.14 & 0.11 & 0.210 & 0.224 & 0.229 \\
GoEmotions & 7B & 0.90 & 0.65 & 0.82 & 0.89 & 0.97 & 0.318 & 0.317 & 0.328 \\
Inspec & 7B & 0.30 & 0.45 & 0.42 & 0.39 & 0.38 & 0.436 & 0.439 & 0.443 \\
WikiANN-de & 7B & 0.10 & 0.35 & 0.42 & 0.44 & 0.11 & 0.613 & 0.621 & 0.628 \\
CoNLL04 & 14B & 0.10 & 0.05 & 0.03 & 0.01 & 0.01 & 0.131 & 0.197 & 0.212 \\
GoEmotions & 14B & 0.90 & 0.85 & 0.53 & 0.84 & 0.86 & 0.335 & 0.343 & 0.343 \\
Inspec & 14B & 0.30 & 0.45 & 0.33 & 0.29 & 0.39 & 0.450 & 0.453 & 0.453 \\
WikiANN-de & 14B & 0.10 & 0.25 & 0.23 & 0.21 & 0.23 & 0.693 & 0.705 & 0.711 \\
\bottomrule
\end{tabular}
\label{tab:t10}
\end{table}

\begin{table}[p]
\caption{Precision, recall and $F_1$ at $k = 20$ relative to $k = 1$ under majority voting, with the union arm for contrast. Intervals are paired example bootstraps; significance is after Benjamini--Hochberg correction. Qwen2.5-Instruct shown; all families in Section F.5 of the supplement.}
\centering\small
\setlength{\tabcolsep}{3.5pt}
\begin{tabular}{llrrrrrrrrr}
\toprule
 & & \multicolumn{3}{c}{$k{=}1$} & \multicolumn{3}{c}{majority $k{=}20$} & \multicolumn{3}{c}{union $k{=}20$} \\
\cmidrule(lr){3-5}\cmidrule(lr){6-8}\cmidrule(lr){9-11}
Dataset & Model & P & R & F1 & $\Delta$P & $\Delta$R & $\Delta$F1 & $\Delta$P & $\Delta$R & $\Delta$F1 \\
\midrule
CoNLL & 0.5B & 0.183 & 0.337 & 0.237 & +0.266 & -0.021 & +0.134 & -0.130 & +0.313 & -0.140 \\
CoNLL & 1.5B & 0.482 & 0.322 & 0.386 & +0.195 & -0.003 & +0.048 & -0.268 & +0.322 & -0.064 \\
CoNLL & 3B & 0.548 & 0.532 & 0.540 & +0.045 & -0.012 & +0.014 & -0.195 & +0.163 & -0.071 \\
CoNLL & 7B & 0.657 & 0.641 & 0.649 & +0.034 & +0.010 & +0.021 & -0.165 & +0.123 & -0.051 \\
CoNLL & 14B & 0.797 & 0.697 & 0.744 & +0.019 & -0.009 & +0.003 & -0.139 & +0.070 & -0.035 \\
Few-NERD & 0.5B & 0.074 & 0.047 & 0.058 & +0.091 & -0.027 & -0.021 & -0.038 & +0.185 & +0.005 \\
Few-NERD & 1.5B & 0.180 & 0.138 & 0.156 & +0.134 & -0.013 & +0.022 & -0.097 & +0.226 & -0.021 \\
Few-NERD & 3B & 0.291 & 0.169 & 0.214 & +0.086 & -0.030 & -0.011 & -0.119 & +0.190 & +0.019 \\
Few-NERD & 7B & 0.419 & 0.332 & 0.370 & +0.027 & -0.024 & -0.006 & -0.116 & +0.148 & +0.001 \\
Few-NERD & 14B & 0.482 & 0.258 & 0.336 & +0.016 & -0.022 & -0.016 & -0.083 & +0.120 & +0.052 \\
WikiANN-ar & 0.5B & 0.210 & 0.145 & 0.171 & +0.214 & -0.087 & -0.070 & -0.117 & +0.267 & -0.019 \\
WikiANN-de & 0.5B & 0.301 & 0.349 & 0.323 & +0.184 & -0.061 & +0.038 & -0.217 & +0.381 & -0.172 \\
WikiANN-es & 0.5B & 0.412 & 0.282 & 0.335 & +0.221 & +0.063 & +0.112 & -0.204 & +0.469 & -0.009 \\
WikiANN-zh & 0.5B & 0.227 & 0.225 & 0.226 & +0.189 & -0.076 & -0.006 & -0.120 & +0.330 & -0.046 \\
WikiANN-ar & 1.5B & 0.270 & 0.276 & 0.273 & +0.110 & -0.074 & -0.009 & -0.137 & +0.269 & -0.059 \\
WikiANN-de & 1.5B & 0.500 & 0.306 & 0.380 & +0.126 & -0.050 & -0.016 & -0.246 & +0.305 & -0.021 \\
WikiANN-es & 1.5B & 0.454 & 0.271 & 0.340 & +0.218 & -0.033 & +0.013 & -0.190 & +0.382 & +0.036 \\
WikiANN-zh & 1.5B & 0.318 & 0.198 & 0.243 & +0.072 & -0.046 & -0.026 & -0.105 & +0.349 & +0.062 \\
WikiANN-ar & 3B & 0.424 & 0.432 & 0.428 & +0.068 & +0.011 & +0.038 & -0.162 & +0.172 & -0.063 \\
WikiANN-de & 3B & 0.630 & 0.563 & 0.595 & +0.029 & +0.006 & +0.016 & -0.147 & +0.113 & -0.032 \\
WikiANN-es & 3B & 0.686 & 0.647 & 0.666 & +0.010 & -0.012 & -0.002 & -0.159 & +0.071 & -0.058 \\
WikiANN-zh & 3B & 0.494 & 0.565 & 0.527 & +0.001 & -0.004 & -0.001 & -0.171 & +0.076 & -0.098 \\
WikiANN-ar & 7B & 0.477 & 0.446 & 0.461 & +0.045 & -0.002 & +0.019 & -0.183 & +0.115 & -0.075 \\
WikiANN-de & 7B & 0.695 & 0.546 & 0.612 & +0.021 & +0.013 & +0.016 & -0.087 & +0.090 & +0.010 \\
WikiANN-es & 7B & 0.744 & 0.682 & 0.711 & +0.026 & +0.002 & +0.013 & -0.106 & +0.065 & -0.023 \\
WikiANN-zh & 7B & 0.490 & 0.450 & 0.469 & +0.025 & +0.004 & +0.013 & -0.108 & +0.071 & -0.028 \\
WikiANN-ar & 14B & 0.643 & 0.497 & 0.560 & +0.067 & -0.002 & +0.022 & -0.140 & +0.138 & +0.001 \\
WikiANN-de & 14B & 0.722 & 0.638 & 0.677 & +0.017 & -0.002 & +0.006 & -0.045 & +0.077 & +0.018 \\
WikiANN-es & 14B & 0.779 & 0.576 & 0.662 & +0.029 & +0.018 & +0.023 & -0.069 & +0.075 & +0.018 \\
WikiANN-zh & 14B & 0.523 & 0.508 & 0.515 & +0.012 & +0.011 & +0.011 & -0.076 & +0.080 & -0.008 \\
\bottomrule
\end{tabular}
\label{tab:t11}
\end{table}
\clearpage

\begin{table}[p]
\caption{Calibration error, sharpness and the optimal threshold against sampling temperature, for base and instruction-tuned checkpoints.}
\centering\small
\begin{tabular}{llrrrrr}
\toprule
quantity & arm & $\tau = 0.3$ & $\tau = 0.5$ & $\tau = 0.7$ & $\tau = 1.0$ & $\tau = 1.3$ \\
\midrule
calibration error & base & 0.182 & 0.110 & 0.069 & 0.042 & 0.044 \\
 & tuned & 0.286 & 0.221 & 0.173 & 0.123 & 0.089 \\
\midrule
mass at $f = 1$ & base & 0.156 & 0.076 & 0.037 & 0.009 & 0.001 \\
 & tuned & 0.337 & 0.231 & 0.161 & 0.100 & 0.060 \\
\midrule
$\theta^*$ & base & 0.394 & 0.343 & 0.307 & 0.229 & 0.131 \\
 & tuned & 0.411 & 0.392 & 0.344 & 0.314 & 0.268 \\
\bottomrule
\end{tabular}
\label{tab:t12}
\end{table}

\begin{table}[p]
\caption{The same effect per checkpoint pair. Calibration error falls as the sampling distribution is widened in every pair we ran, across six model families, and the optimal threshold falls with it.}
\centering\small
\begin{tabular}{lrrrr}
\toprule
checkpoint pair & ECE at $\tau = 0.3$ & ECE at $\tau = 1.3$ & ratio & $\theta^*$ shift \\
\midrule
falcon3-3b & 0.269 & 0.059 & 4.5$\times$ & 0.308 $\to$ 0.167 \\
falcon3-7b & 0.216 & 0.039 & 5.6$\times$ & 0.288 $\to$ 0.179 \\
granite3.1-2b & 0.254 & 0.067 & 3.8$\times$ & 0.617 $\to$ 0.308 \\
granite3.1-8b & 0.255 & 0.062 & 4.1$\times$ & 0.496 $\to$ 0.263 \\
mistral-7b & 0.302 & 0.094 & 3.2$\times$ & 0.583 $\to$ 0.358 \\
olmo2-13b & 0.180 & 0.121 & 1.5$\times$ & 0.375 $\to$ 0.108 \\
olmo2-7b & 0.191 & 0.059 & 3.2$\times$ & 0.233 $\to$ 0.150 \\
qwen2.5-0.5b & 0.171 & 0.045 & 3.8$\times$ & 0.367 $\to$ 0.117 \\
qwen2.5-1.5b & 0.204 & 0.047 & 4.3$\times$ & 0.317 $\to$ 0.125 \\
qwen2.5-14b & 0.207 & 0.101 & 2.0$\times$ & 0.325 $\to$ 0.183 \\
qwen2.5-3b & 0.238 & 0.065 & 3.7$\times$ & 0.350 $\to$ 0.208 \\
qwen2.5-7b & 0.277 & 0.084 & 3.3$\times$ & 0.400 $\to$ 0.250 \\
smollm2-1.7b & 0.218 & 0.046 & 4.8$\times$ & 0.475 $\to$ 0.100 \\
smollm2-360m & 0.187 & 0.038 & 4.9$\times$ & 0.508 $\to$ 0.075 \\
\bottomrule
\end{tabular}
\label{tab:t13}
\end{table}

\begin{table}[p]
\caption{Modern instruction-tuned models: sharpness, optimal threshold, and the gain the optimal threshold buys over majority voting.}
\centering\small
\begin{tabular}{llrrr}
\toprule
Model & Dataset & mass@$f{=}1$ & $\theta^*$ & gain over $\frac{1}{2}$ \\
\midrule
Qwen3-8B & CoNLL & 0.666 & 0.775 & +0.006 \\
Qwen3-8B & Few-NERD & 0.352 & 0.075 & +0.030 \\
Qwen3-8B & GoEmotions & 0.386 & 0.875 & +0.013 \\
Qwen3-32B & CoNLL & 0.641 & 0.975 & +0.009 \\
Qwen3-32B & Few-NERD & 0.347 & 0.175 & +0.010 \\
Qwen3-32B & GoEmotions & 0.354 & 0.925 & +0.009 \\
\bottomrule
\end{tabular}
\label{tab:t14}
\end{table}
\clearpage

\end{document}